\documentclass[10pt,twocolumn,letterpaper]{article}

\usepackage[pagenumbers]{cvpr} %

\usepackage{cuted} %

\usepackage{currfile} %

\usepackage{caption} %

\usepackage{multirow}
\usepackage{pgfplots}
\pgfplotsset{compat=1.16,
  select group/.style={unbounded coords=discard, x filter/.append code={%
    \edef\selectedgroup{\thisrow{group}}\edef\wantedgroup{#1}%
    \ifx\selectedgroup\wantedgroup\else\fi}}}
\usepackage{tikz}
\usetikzlibrary{arrows.meta,positioning,fit,backgrounds,calc}

\newcommand{\numCocoN}{100\xspace}
\newcommand{\numBestOfN}{8\xspace}
\newcommand{\numCityIndepMIoUImages}{500\xspace}
\newcommand{\numCityN}{100\xspace}
\newcommand{\numFailCityN}{40\xspace}
\newcommand{\numFailCityScanned}{500\xspace}
\newcommand{\numFailMaxPerPair}{12\xspace}
\newcommand{\numFailMinArea}{4000\xspace}
\newcommand{\numFailMinWrong}{20\xspace}
\newcommand{\numTabCityMainCov}{\underline{76.8}\xspace}
\newcommand{\numTabCityMainFull}{56.9\xspace}
\newcommand{\numTabCityMainKdd}{4.13\xspace}
\newcommand{\numTabCityMainLpips}{0.37\xspace}
\newcommand{\numTabCityMainRobust}{\underline{74.3}\xspace}
\newcommand{\numTabCityMainSsim}{0.57\xspace}
\newcommand{\numTabCityMainStrict}{67.3\xspace}
\newcommand{\numTabCityMainTrCov}{\underline{46.3}\xspace}
\newcommand{\numTabCityPromptCov}{14.0\xspace}
\newcommand{\numTabCityPromptFull}{11.8\xspace}
\newcommand{\numTabCityPromptKdd}{\underline{3.38}\xspace}
\newcommand{\numTabCityPromptLpips}{\underline{0.32}\xspace}
\newcommand{\numTabCityPromptRobust}{14.7\xspace}
\newcommand{\numTabCityPromptSsim}{\underline{0.60}\xspace}
\newcommand{\numTabCityPromptStrict}{13.1\xspace}
\newcommand{\numTabCityPromptTrCov}{15.4\xspace}
\newcommand{\numTabCityTgtPCov}{\textbf{79.8}\xspace}
\newcommand{\numTabCityTgtPFull}{\underline{57.4}\xspace}
\newcommand{\numTabCityTgtPKdd}{4.69\xspace}
\newcommand{\numTabCityTgtPLpips}{0.38\xspace}
\newcommand{\numTabCityTgtPRobust}{\textbf{78.9}\xspace}
\newcommand{\numTabCityTgtPSsim}{0.56\xspace}
\newcommand{\numTabCityTgtPStrict}{\textbf{68.8}\xspace}
\newcommand{\numTabCityTgtPTrCov}{\textbf{54.8}\xspace}
\newcommand{\numTabCocoMainCov}{\underline{70.1}\xspace}
\newcommand{\numTabCocoMainFull}{56.7\xspace}
\newcommand{\numTabCocoMainKdd}{5.54\xspace}
\newcommand{\numTabCocoMainLpips}{0.45\xspace}
\newcommand{\numTabCocoMainRobust}{\underline{68.6}\xspace}
\newcommand{\numTabCocoMainSsim}{0.38\xspace}
\newcommand{\numTabCocoMainStrict}{\underline{63.1}\xspace}
\newcommand{\numTabCocoMainTrCov}{\underline{43.9}\xspace}
\newcommand{\numTabCocoPromptCov}{15.8\xspace}
\newcommand{\numTabCocoPromptFull}{15.1\xspace}
\newcommand{\numTabCocoPromptKdd}{1.01\xspace}
\newcommand{\numTabCocoPromptLpips}{\underline{0.37}\xspace}
\newcommand{\numTabCocoPromptRobust}{16.5\xspace}
\newcommand{\numTabCocoPromptSsim}{\underline{0.39}\xspace}
\newcommand{\numTabCocoPromptStrict}{15.4\xspace}
\newcommand{\numTabCocoPromptTrCov}{18.9\xspace}
\newcommand{\numTabCocoTgtPCov}{\textbf{77.1}\xspace}
\newcommand{\numTabCocoTgtPFull}{\textbf{60.7}\xspace}
\newcommand{\numTabCocoTgtPKdd}{4.07\xspace}
\newcommand{\numTabCocoTgtPLpips}{0.47\xspace}
\newcommand{\numTabCocoTgtPRobust}{\textbf{75.1}\xspace}
\newcommand{\numTabCocoTgtPSsim}{0.37\xspace}
\newcommand{\numTabCocoTgtPStrict}{\textbf{68.4}\xspace}
\newcommand{\numTabCocoTgtPTrCov}{\textbf{58.8}\xspace}
\newcommand{\numCityIndepMIoU}{83.3\xspace}
\newcommand{\numCocoIndepSharedMIoU}{58.7\xspace}
\newcommand{\numCocoIndepSharedCount}{116\xspace}
\newcommand{\numCocoIndepMappedMIoU}{39.8\xspace}
\newcommand{\numCocoIndepMappedCount}{171\xspace}
\newcommand{\numCocoIndepNativeMIoU}{64.3\xspace}
\newcommand{\numCocoIndepImages}{5000\xspace}
\newcommand{\numCityNMotoBike}{17\xspace}
\newcommand{\numCityNTruckCar}{17\xspace}
\newcommand{\numCityNCarTruck}{17\xspace}
\newcommand{\numCityNRiderPed}{16\xspace}
\newcommand{\numCityNPedRider}{16\xspace}
\newcommand{\numCityNBikeMoto}{17\xspace}
\newcommand{\numCocoNPerPairMin}{10\xspace}
\newcommand{\numTabCityBoNPTime}{95\xspace}
\newcommand{\numTabCocoBoNPTime}{91\xspace}
\newcommand{\numTabIsicBoNPTime}{140\xspace}
\newcommand{\numIsicSegMIoU}{48.1\xspace}
\newcommand{\numIsicN}{64\xspace}
\newcommand{\numIsicOrigTrCov}{8.3\xspace}
\newcommand{\numIsicTrSegMIoU}{47.2\xspace}
\newcommand{\numIsicTrNevusIoU}{47.0\xspace}
\newcommand{\numIsicTrMelanomaIoU}{35.4\xspace}
\newcommand{\numCityRecNCov}{4.7\xspace}
\newcommand{\numCityRecMCov}{4.2\xspace}
\newcommand{\numOctInvSteps}{400\xspace}
\newcommand{\numOctCfSteps}{100\xspace}
\newcommand{\numOctResH}{256\xspace}
\newcommand{\numOctResW}{512\xspace}
\newcommand{\numMtfKddN}{98\xspace}
\newcommand{\numTabCityPromptTime}{11\xspace}
\newcommand{\numTabCityMainTime}{88\xspace}
\newcommand{\numTabCityTgtPTime}{88\xspace}
\newcommand{\numTabCityMACETime}{350\xspace}
\newcommand{\numTabCocoPromptTime}{11\xspace}
\newcommand{\numTabCocoMainTime}{84\xspace}
\newcommand{\numTabCocoTgtPTime}{85\xspace}
\newcommand{\numTabCocoMACETime}{379\xspace}
\newcommand{\numTabIsicPromptTime}{11\xspace}
\newcommand{\numTabIsicMainTime}{86\xspace}
\newcommand{\numTabIsicTgtPTime}{86\xspace}
\newcommand{\numTabIsicMACETime}{405\xspace}
\newcommand{\numTabCityOctNTime}{216\xspace}
\newcommand{\numTabCityOctMTime}{216\xspace}
\newcommand{\numPgdFigCityPGDeCov}{\textbf{96.2}\xspace}
\newcommand{\numPgdFigCityTgtPCov}{79.8\xspace}
\newcommand{\numPgdFigCityPGDeSsim}{\textbf{0.85}\xspace}
\newcommand{\numPgdFigCityTgtPSsim}{0.56\xspace}
\newcommand{\numPgdFigCityPGDeTrCov}{7.8\xspace}
\newcommand{\numPgdFigCityTgtPTrCov}{\textbf{54.8}\xspace}
\newcommand{\numPgdFigCityPGDeRobust}{61.5\xspace}
\newcommand{\numPgdFigCityTgtPRobust}{\textbf{78.9}\xspace}
\newcommand{\numPgdFigCocoPGDeCov}{\textbf{89.6}\xspace}
\newcommand{\numPgdFigCocoTgtPCov}{77.1\xspace}
\newcommand{\numPgdFigCocoPGDeSsim}{\textbf{0.90}\xspace}
\newcommand{\numPgdFigCocoTgtPSsim}{0.37\xspace}
\newcommand{\numPgdFigCocoPGDeTrCov}{4.9\xspace}
\newcommand{\numPgdFigCocoTgtPTrCov}{\textbf{58.8}\xspace}
\newcommand{\numPgdFigCocoPGDeRobust}{18.9\xspace}
\newcommand{\numPgdFigCocoTgtPRobust}{\textbf{75.1}\xspace}
\newcommand{\numPgdFigIsicPGDeCov}{\textbf{99.6}\xspace}
\newcommand{\numPgdFigIsicTgtPCov}{89.5\xspace}
\newcommand{\numPgdFigIsicPGDeSsim}{0.77\xspace}
\newcommand{\numPgdFigIsicTgtPSsim}{\textbf{0.81}\xspace}
\newcommand{\numPgdFigIsicPGDeTrCov}{8.3\xspace}
\newcommand{\numPgdFigIsicTgtPTrCov}{\textbf{25.1}\xspace}
\newcommand{\numPgdFigIsicPGDeRobust}{\textbf{97.4}\xspace}
\newcommand{\numPgdFigIsicTgtPRobust}{89.4\xspace}
\newcommand{\numTabCityBoNPCov}{24.5\xspace}
\newcommand{\numTabCityOctNCov}{67.2\xspace}
\newcommand{\numTabCityOctMCov}{61.0\xspace}
\newcommand{\numTabCityMACECov}{72.4\xspace}
\newcommand{\numTabCityBoNPStrict}{23.0\xspace}
\newcommand{\numTabCityOctNStrict}{55.1\xspace}
\newcommand{\numTabCityOctMStrict}{54.4\xspace}
\newcommand{\numTabCityMACEStrict}{\underline{67.8}\xspace}
\newcommand{\numTabCityBoNPFull}{20.3\xspace}
\newcommand{\numTabCityOctNFull}{17.4\xspace}
\newcommand{\numTabCityOctMFull}{48.9\xspace}
\newcommand{\numTabCityMACEFull}{\textbf{60.6}\xspace}
\newcommand{\numTabCityBoNPTrCov}{22.5\xspace}
\newcommand{\numTabCityOctNTrCov}{19.8\xspace}
\newcommand{\numTabCityOctMTrCov}{21.1\xspace}
\newcommand{\numTabCityMACETrCov}{19.8\xspace}
\newcommand{\numTabCityBoNPRobust}{24.7\xspace}
\newcommand{\numTabCityOctNRobust}{66.7\xspace}
\newcommand{\numTabCityOctMRobust}{58.9\xspace}
\newcommand{\numTabCityMACERobust}{66.6\xspace}
\newcommand{\numTabCityBoNPSsim}{\underline{0.60}\xspace}
\newcommand{\numTabCityOctNSsim}{0.36\xspace}
\newcommand{\numTabCityOctMSsim}{0.41\xspace}
\newcommand{\numTabCityMACESsim}{\textbf{0.75}\xspace}
\newcommand{\numTabCityBoNPLpips}{\underline{0.32}\xspace}
\newcommand{\numTabCityOctNLpips}{0.74\xspace}
\newcommand{\numTabCityOctMLpips}{0.58\xspace}
\newcommand{\numTabCityMACELpips}{\textbf{0.22}\xspace}
\newcommand{\numTabCityBoNPKdd}{\textbf{3.16}\xspace}
\newcommand{\numTabCityOctNKdd}{89.27\xspace}
\newcommand{\numTabCityOctMKdd}{16.01\xspace}
\newcommand{\numTabCityMACEKdd}{3.65\xspace}
\newcommand{\numTabCocoBoNPCov}{31.7\xspace}
\newcommand{\numTabCocoMACECov}{64.2\xspace}
\newcommand{\numTabCocoBoNPStrict}{31.0\xspace}
\newcommand{\numTabCocoMACEStrict}{62.8\xspace}
\newcommand{\numTabCocoBoNPFull}{29.6\xspace}
\newcommand{\numTabCocoMACEFull}{\underline{58.5}\xspace}
\newcommand{\numTabCocoBoNPTrCov}{33.5\xspace}
\newcommand{\numTabCocoMACETrCov}{20.8\xspace}
\newcommand{\numTabCocoBoNPRobust}{31.2\xspace}
\newcommand{\numTabCocoMACERobust}{51.6\xspace}
\newcommand{\numTabCocoBoNPSsim}{0.38\xspace}
\newcommand{\numTabCocoMACESsim}{\textbf{0.63}\xspace}
\newcommand{\numTabCocoBoNPLpips}{0.39\xspace}
\newcommand{\numTabCocoMACELpips}{\textbf{0.27}\xspace}
\newcommand{\numTabCocoBoNPKdd}{\textbf{0.71}\xspace}
\newcommand{\numTabCocoMACEKdd}{\underline{0.91}\xspace}
\newcommand{\numTabIsicPromptCov}{15.5\xspace}
\newcommand{\numTabIsicBoNPCov}{28.5\xspace}
\newcommand{\numTabIsicMACECov}{70.0\xspace}
\newcommand{\numTabIsicMainCov}{\underline{84.9}\xspace}
\newcommand{\numTabIsicTgtPCov}{\textbf{89.5}\xspace}
\newcommand{\numTabIsicPromptStrict}{16.5\xspace}
\newcommand{\numTabIsicBoNPStrict}{30.4\xspace}
\newcommand{\numTabIsicMACEStrict}{65.3\xspace}
\newcommand{\numTabIsicMainStrict}{\textbf{79.0}\xspace}
\newcommand{\numTabIsicTgtPStrict}{\underline{78.9}\xspace}
\newcommand{\numTabIsicPromptFull}{16.4\xspace}
\newcommand{\numTabIsicBoNPFull}{29.9\xspace}
\newcommand{\numTabIsicMACEFull}{63.9\xspace}
\newcommand{\numTabIsicMainFull}{\textbf{75.9}\xspace}
\newcommand{\numTabIsicTgtPFull}{\underline{75.3}\xspace}
\newcommand{\numTabIsicPromptTrCov}{\underline{25.0}\xspace}
\newcommand{\numTabIsicBoNPTrCov}{21.0\xspace}
\newcommand{\numTabIsicMACETrCov}{17.0\xspace}
\newcommand{\numTabIsicMainTrCov}{21.3\xspace}
\newcommand{\numTabIsicTgtPTrCov}{\textbf{25.1}\xspace}
\newcommand{\numTabIsicPromptRobust}{15.6\xspace}
\newcommand{\numTabIsicBoNPRobust}{28.1\xspace}
\newcommand{\numTabIsicMACERobust}{68.6\xspace}
\newcommand{\numTabIsicMainRobust}{\underline{84.9}\xspace}
\newcommand{\numTabIsicTgtPRobust}{\textbf{89.4}\xspace}
\newcommand{\numTabIsicPromptSsim}{0.84\xspace}
\newcommand{\numTabIsicBoNPSsim}{\underline{0.85}\xspace}
\newcommand{\numTabIsicMACESsim}{\textbf{0.86}\xspace}
\newcommand{\numTabIsicMainSsim}{0.80\xspace}
\newcommand{\numTabIsicTgtPSsim}{0.81\xspace}
\newcommand{\numTabIsicPromptLpips}{\underline{0.45}\xspace}
\newcommand{\numTabIsicBoNPLpips}{\underline{0.45}\xspace}
\newcommand{\numTabIsicMACELpips}{\textbf{0.44}\xspace}
\newcommand{\numTabIsicMainLpips}{0.54\xspace}
\newcommand{\numTabIsicTgtPLpips}{0.51\xspace}
\newcommand{\numTabIsicPromptKdd}{46.12\xspace}
\newcommand{\numTabIsicBoNPKdd}{\underline{43.55}\xspace}
\newcommand{\numTabIsicMACEKdd}{\textbf{19.10}\xspace}
\newcommand{\numTabIsicMainKdd}{69.77\xspace}
\newcommand{\numTabIsicTgtPKdd}{57.35\xspace}
\newcommand{\numAttCityTop}{4.7\xspace}
\newcommand{\numAttCityCtrl}{2.1\xspace}
\newcommand{\numAttSegments}{30\xspace}
\newcommand{\numAttIntervals}{64\xspace}
\newcommand{\numAttRandomOrders}{10\xspace}
\newcommand{\numAttBootstrap}{1000\xspace}
\newcommand{\numAttFeather}{2\xspace}
\newcommand{\numAttControlTol}{25\xspace}
\newcommand{\numAttInsertK}{3\xspace}
\newcommand{\numSupStepsActual}{20\xspace}
\newcommand{\numSupStepsGuided}{19\xspace}
\newcommand{\numSupStepsNominal}{24\xspace}
\newcommand{\numSupSigmaMin}{0.938\xspace}
\newcommand{\numSupSigmaMax}{0.940\xspace}
\newcommand{\numSupStrength}{0.8\xspace}
\newcommand{\numSupSim}{0.1\xspace}
\newcommand{\numSupGuidance}{10\xspace}
\newcommand{\numSupPool}{50\xspace}
\newcommand{\numSupFeather}{6\xspace}
\newcommand{\numSupGuideHigh}{1\xspace}
\newcommand{\numSupGuideLow}{0.15\xspace}
\newcommand{\numSupPGDIters}{100\xspace}
\newcommand{\numSupPGDStepDiv}{4\xspace}
\newcommand{\numSupBootstrap}{10{,}000\xspace}
\newcommand{\numSupKddRefs}{3000\xspace}
\newcommand{\numSupKddBootstrap}{1000\xspace}
\newcommand{\numSwapN}{60\xspace}
\newcommand{\numSwapStep}{6750\xspace}
\newcommand{\numSwapPerDirection}{30\xspace}
\newcommand{\numSwapMinSource}{60\xspace}
\newcommand{\numSwapTrainImages}{2975\xspace}

\newcommand{\valloss}{\mathrm{val}}
\newcommand{\sce}{SCE}
\newcommand{\x}{\mathbf{x}}
\newcommand{\xcf}{\mathbf{x}'}
\newcommand{\z}{\mathbf{z}}
\newcommand{\vel}{\mathbf{v}}
\newcommand{\seg}{f}
\newcommand{\pred}{y}
\newcommand{\src}{s}
\newcommand{\tgt}{t}
\newcommand{\core}{O}
\newcommand{\supp}{D}

\newcommand{\dom}{\Omega}

\newcommand{\rms}{\operatorname{RMS}}

\newcommand{\iouS}{\mathrm{IoU}_{\text{lcf}}}
\newcommand{\iouF}{\mathrm{IoU}_{\text{cf}}}

\definecolor{ours}{HTML}{1F6FB5}
\definecolor{baseline}{HTML}{8C8C8C}
\definecolor{attack}{HTML}{C8322D}

\usepackage{array}
\usepackage{adjustbox}
\newenvironment{compactlist}{\setlength{\leftmargini}{1em}\begin{itemize}\setlength{\itemsep}{1pt}\setlength{\parskip}{0pt}\setlength{\parsep}{0pt}\setlength{\topsep}{2pt}}{\end{itemize}}

\newcommand{\ablcell}[2]{\begin{tabular}{@{}c@{}}#1\\[-3pt]{\tiny #2}\end{tabular}}

\xspaceaddexceptions{\% \,}

\definecolor{cvprblue}{rgb}{0.21,0.49,0.74}
\usepackage[pagebackref,breaklinks,colorlinks,allcolors=cvprblue]{hyperref}

\def\confName{CVPR}
\def\confYear{2027}

\title{SegFactuals: Formalising and Generating Counterfactual Explanations for Semantic Segmentation}

\author{
\normalsize
Nikolai R\"ohrich$^{1,2}$\enspace Bastian Wei{\ss}m\"uller$^{1}$\enspace Andreas Wiedholz$^{1}$\enspace Lei Wan$^{1}$\enspace Silvan Mertes$^{3}$\enspace Tobias Huber$^{1,4}$\\[1pt]
{\footnotesize $^{1}$XITASO GmbH\enspace $^{2}$Zuse School of Excellence in Reliable AI}\\[-2pt]
{\footnotesize $^{3}$Technical University of Applied Sciences Augsburg\enspace $^{4}$Technische Hochschule Ingolstadt}\vspace*{-14pt}
}
\makeatletter
\patchcmd{\@maketitle}{\vskip .375in}{\vskip .15in}{}{}
\patchcmd{\@maketitle}{\vspace*{24pt}}{\vspace*{14pt}}{}{}
\makeatother

\begin{document}
\maketitle
\begin{strip}
\centering
\includegraphics[width=.95\linewidth]{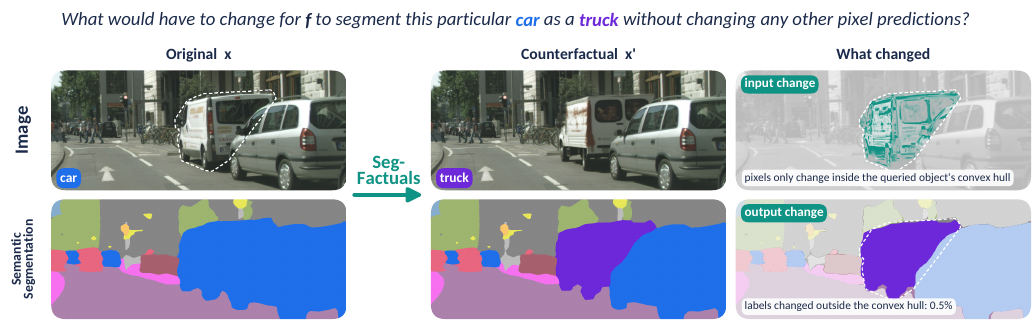}
\captionsetup{hypcap=false}
\captionof{figure}{\textbf{SegFactuals.} We formalise object-level counterfactuals for 2D segmentation and provide explanations with a frozen off-the-shelf inpainter, guided by the segmenter's gradients. \emph{E.g.}, for a car to be segmented as a truck, it is given square corners and a ribbed cargo side.}
\captionsetup{hypcap=true}
\label{fig:teaser}
\end{strip}

\begin{abstract}
Counterfactual explanations, \emph{i.e.}, visualisations of the closest possible world in which a model would have decided differently, are intuitive and actionable.
Yet, counterfactual explanations for 2D segmentation are under-specified, as it is unclear which pixel-level predictions a counterfactual should change.
Segmenters make safety-critical decisions, \emph{e.g.}, in driving or healthcare, and when they mislabel an object, users need an explanation for that object, not for the whole image.
Thus, we formalise Segmentation Counterfactual Explanations (SCEs) at the object level: with the rest of the scene fixed, what small and plausible change to this object (\emph{e.g.}, a car) makes the segmenter label it differently (\emph{e.g.}, a truck)?
We introduce SegFactuals, to our knowledge the first method targeting SCEs.
It is model-agnostic and training-free: an off-the-shelf inpainter repaints only the queried object, steered by the segmenter's gradients.
We further translate established properties of counterfactuals into evaluation metrics for SCEs, and adapt existing methods to SCEs as baselines.
On Cityscapes, COCO and ISIC, SegFactuals flip 7.4, 12.9 and 19.5 percentage points more pixels than the best generative baseline and change the object semantically rather than adversarially.
Code: \href{https://github.com/XITASO/SegFactuals}{github.com/XITASO/SegFactuals}.

\end{abstract}

\section{Introduction}
\label{sec:intro}

Counterfactual explanations~\cite{lewis1973counterfactuals,wachter2017counterfactual,goyal2019counterfactual,verma2024counterfactual,guidotti2024counterfactual} answer a simple question: what is the closest possible world in which a model makes a different decision?
Unlike attribution maps~\cite{selvaraju2017gradcam,sundararajan2017axiomatic,hoyer2019grid,vinogradova2020seggradcam}, which show \emph{where} the evidence lies, a counterfactual shows \emph{what the evidence would have to look like}, and thus exposes the semantics the model relies on.
This matters most in safety-critical settings,  for instance in automated driving or healthcare, where semantic segmentation models are frequently employed~\cite{feng2021deep,garg2020semantics}. Yet, what a counterfactual explanation for semantic segmentation should be is not obvious.
Image classification makes one decision per image, so a counterfactual has exactly one label to flip~\cite{jeanneret2022dime,augustin2022dvce,farid2023ldce,jeanneret2023ace}.
A segmenter, in contrast, makes one decision per pixel. It is unclear which of these pixel-level decisions a counterfactual should change.

When a segmenter fails, it typically fails on one object: a cyclist labelled as a pedestrian, or a melanoma labelled as a harmless nevus, while the rest of the scene is segmented correctly.
An explanation should therefore concern that object in its context, not the whole image.
We thus formalise \emph{Segmentation Counterfactual Explanations} (\sce{}) as object-level queries in a fixed context by asking: \emph{with the rest of the scene held fixed, what small and plausible change to this object makes the segmenter label it as the target class?}

\begin{figure}[t]
  \centering
  \includegraphics[width=\linewidth]{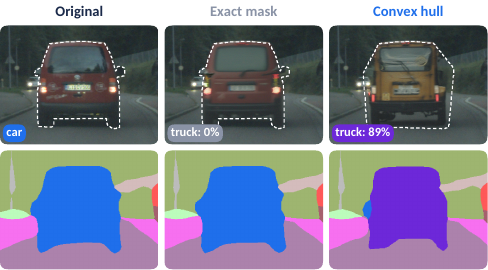}
  \caption{\textbf{Exact mask vs.\ convex hull.}
    With the exact object mask as editable region, the inpainter redraws the car from its silhouette, and the segmenter keeps predicting car.
    The convex hull hides the silhouette, and the object is segmented as a truck (Supp.~H).}
  \label{fig:hull}
\end{figure}

Existing methods cannot answer or evaluate such \sce{} queries. To the best of our knowledge, OCTET~\cite{zemni2023octet} is the only prior work that contains counterfactual explanations for a 2D segmenter. However, the method's primary focus is classification, it relies on a GAN and encoder trained on the target domain, it does not give full control over the editable objects, and alters the scene around the object.
Pretrained inpainters~\cite{rombach2022ldm,bfl2024fluxfill} offer a domain-independent alternative with more control over which area the counterfactuals should edit.
Yet, choosing their editable region is a trade-off: the exact object mask reveals the silhouette, so the inpainter tends to reconstruct the original (\cref{fig:hull}), while larger regions let the edit spill into the scene.
Moreover, no metrics exist that check whether a counterfactual changes precisely the queried object without affecting its context.

We address this with \emph{SegFactuals} (Segmentation Counterfactuals).
A frozen foundation inpainting model~\cite{bfl2024fluxfill} provides the semantic prior for a plausible counterfactual and is steered by the gradients of the explained segmenter.
It repaints the convex hull of the queried object, hiding its silhouette, while neighbouring objects and the rest of the scene stay fixed, and an image-similarity term keeps the edit close to the original.
\Cref{fig:teaser} shows such a counterfactual: to be segmented as a truck, the car becomes a boxy delivery truck, while every pixel outside the convex hull and almost every other label stays unchanged, so the explanation is concentrated where the user is already looking.
For evaluation, we introduce an IoU-based metric that penalises label changes outside the queried object, and we test that flips survive mild image transformations and transfer to an independent model, to separate semantic from adversarial edits. In summary, our contributions are:
\begin{itemize}
  \item A formalisation of 2D \emph{Segmentation Counterfactual Explanations (SCEs)} at the object level, and \emph{SegFactuals}, to our knowledge the first method to generate such \sce{}s.
  \item Transferring counterfactual \emph{evaluation metrics} for validity, proximity, and plausibility to \sce{}s, including metrics that penalise label changes outside the object and checks that separate semantic from adversarial edits.
  \item An \emph{analysis} showing that SegFactuals work with and without a prompt, produce more valid, minimal and plausible explanations than OCTET~\cite{zemni2023octet}, flipping 12.6 percentage points more of the object's pixels on Cityscapes, and flip 7.4, 12.9 and 19.5 points more than a region-based classification explainer~\cite{nguyen2026mace} we port to segmentation, at $1/4$ of its compute and with semantic rather than adversarial edits that transfer 1.5--2.8x as often. 
\end{itemize}

\section{Related Work}
\label{sec:related}

\paragraph{Counterfactuals and semantic segmentation.}
Counterfactuals and segmentation co-occur often, but rarely to provide explanations of semantic segmenters.
First, counterfactuals are used \emph{for} segmentation, \eg to synthesise disease-free versions of medical images~\cite{mehta2025cfseg} or to create masks for weak supervision~\cite{shvetsov2024coin, fontanella2024diffusion}. Second, segmentation is used \emph{for} counterfactual explanations of classifiers, either by conditioning the generator on a semantic layout~\cite{jacob2022steex} or by restricting the edit to object regions~\cite{sobieski2025rcsb,zhang2025semantic}. In both settings, the explained model, if any, is a classifier. 
Generative counterfactual benchmarks are a third, adjacent line: they create benchmark datasets where objects and attributes are removed or edited to measure the performance of a segmenter under perturbations~\cite{li2026hallusegbench,yin2026gen4seg,yang2026coinco}. Counterfactuals here do not explain a specific segmenter but are pre-generated. 
Counterfactual explanations \emph{of} segmenters are scarce. 
For 3D segmenters, they have been obtained by traversing the latent space of autoencoders trained on point clouds~\cite{rozajac2025explaining} or CT volumes~\cite{salahuddin2024counterfactuals,cohen2025explaining}, or by adversarial point perturbations~\cite{ciprian2025explaining}.
To our knowledge, OCTET~\cite{zemni2023octet} is the only prior method that contains counterfactual explanations for  individual decisions of a 2D segmenter. 
Yet, it focuses on classification and only qualitatively shows segmentation counterfactuals with manually edited target masks.
It optimises the latents of a BlobGAN~\cite{epstein2022blobgan} until the decision flips. Thus, it provides restricted control over the targeted objects, changes the full scene instead of individual objects, and requires training a GAN on the target domain.

\paragraph{Visual counterfactual explanations.}
Visual counterfactual explanations have primarily been developed for image classifiers, where early methods relied on GANs trained on the explained model~\cite{mertes2022ganterfactual,singla2019explanation,lang2021explaining}. 
More recently, counterfactual visual explanations are tackled with diffusion models~\cite{jeanneret2022dime,augustin2022dvce,farid2023ldce,jeanneret2023ace}, and 
edits are increasingly confined to a specific region of interest chosen by attribution or by the user~\cite{jeanneret2023ace,sobieski2025rcsb,guo2026maskdime}. Dataset-specific generators are being replaced by foundation models trained on web-scale data~\cite{jeanneret2024time,zeid2026scelitehq,spanos2025vcece,nguyen2026mace}, several of which supply the target as a text prompt~\cite{jeanneret2024time,spanos2025vcece,nguyen2026mace}.
Amongst counterfactual explainers of classification, MACE~\cite{nguyen2026mace} is closest to our approach. It explains CLIP zero-shot predictions by inpainting an attribution mask with a frozen inpainter, iteratively growing the mask until the decision is flipped.
SegFactuals differ in problem and mechanism:
our query fixes a region tailored to explaining the segmenter, and validity is assessed per pixel on the target object while other labels should remain unchanged.

\begin{figure*}[t]
  \centering
  \includegraphics[width=0.95\textwidth]{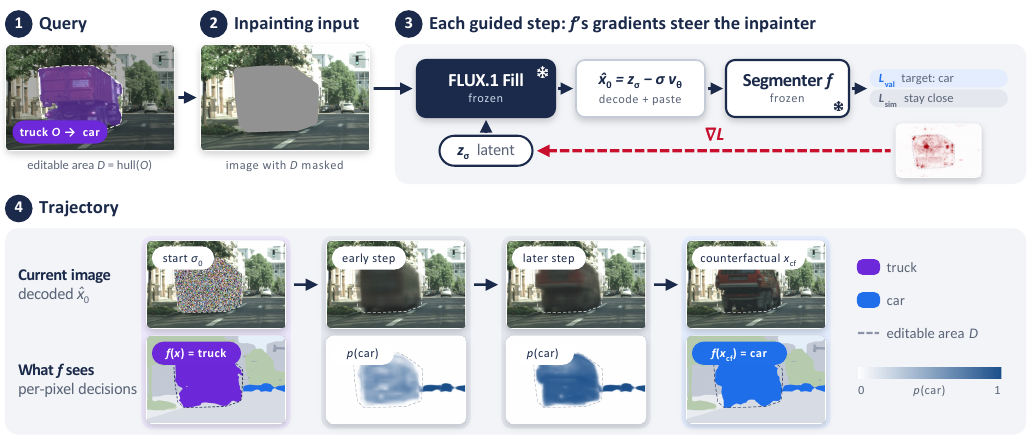}
  \caption{\textbf{Guided inpainting.}
    At each guided step, the clean estimate is decoded, composited
    into the full scene, and evaluated by the explained segmenter.
    Gradients of the prediction and similarity losses steer the sampler
    within the hull $\supp$.}
  \label{fig:pipeline}
\end{figure*}

\paragraph{Model-guided generation and adversarial examples.}
Training-free guidance steers a diffusion model with the gradients of an external loss~\cite{bansal2024universal,ye2024tfg,patel2025flowchef}. These gradients can become adversarial~\cite{shen2024understanding}, changing the decision through non-semantic patterns.
This has been used to attack LiDAR segmenters~\cite{bouras2026lidar} and to find failure modes of object detectors~\cite{zarei2025authentication}. Classical attacks change predictions with imperceptible perturbations~\cite{madry2018pgd,metzen2017universal,nakka2020indirect,gu2022segpgd}, while GAN-based attacks edit segmenter inputs semantically~\cite{qiu2020semanticadv,shen2019advspade}. UMO~\cite{wang2024umo} learns such semantic edit directions to diagnose model-level failure modes, including those of a segmenter.
Counterfactuals and adversarial examples optimise closely related targets, and how to tell them apart remains debated~\cite{freiesleben2022intriguing}.
We use model guidance for explanation rather than for adversarial attacks: SegFactuals produce visible semantic changes, and their flips, unlike adversarial attacks, persist under image perturbations and transfer to an independent segmenter.

\section{Formalising Segmentation Counterfactuals}
\label{sec:problem}

\subsection{Segmentation Counterfactual Requirements}
\label{sec:requirements}
Let $\seg$ be a semantic segmentation model that maps an image $\x\in\mathbb{R}^{H\times W\times 3}$ to class probabilities $p_c(\x)_u$ and predictions $\pred(\x)_u=\arg\max_c p_c(\x)_u$ for every pixel $u \in \dom =\{1,\dots,H\}\times\{1,\dots,W\}$.
For a classifier, a counterfactual explanation should satisfy three core requirements~\cite{wachter2017counterfactual,verma2024counterfactual,guidotti2024counterfactual}: \emph{validity} (\emph{i.e.}, change the decision to the correct class), \emph{minimality} (\emph{i.e.}, change the input as little as possible) and \emph{plausibility} (\emph{i.e.}, the change should fit the training data distribution and should be semantic rather than adversarial). Because a segmenter $\seg$ makes one decision per pixel, each requirement has to be restated for \sce{}s.
\emph{Validity} is only defined relative to a query that states which pixels should change and to which class. Further, validity is no longer binary: some queried pixels may already carry the target label and a counterfactual might only flip part of the requested pixels.
\emph{Minimality} concerns not only the input but also the output: pixel predictions that the query does not ask about should remain unchanged. 
Finally, the counterfactual has to be \emph{plausible} within the fixed context given by pixels that must stay unchanged to preserve their predictions.

\subsection{Object-Level Counterfactual Queries}
\label{sec:query}

Segmentation failures typically concern a single object, \emph{e.g.}\ a cyclist labelled as a pedestrian, in an otherwise correctly segmented scene.
We therefore define \sce{} per object, with the rest of the scene as fixed context.
An object-level query $(\x,\core,\src,\tgt, \supp)$ specifies a target object instance $\core \subseteq \dom$ of source class $\src$, a target class $\tgt$, and an editable area $\supp\supseteq\core$ around $\core$.
We seek a plausible counterfactual $\xcf$ that stays close to $\x$ on $\supp$ and satisfies
\begin{equation}
  \pred(\xcf)_u=\tgt
  \quad\text{for }u\in\core,
  \qquad
  \xcf_u=\x_u
  \quad\text{for }u\notin\supp.
  \label{eq:query}
\end{equation}
This makes the three requirements concrete:
\emph{Validity} refers to the pixels of $\core$.
\emph{Minimality} splits into \emph{sparsity}, \emph{i.e.}\ no pixel edits outside $\supp$ and ideally no label changes in $\supp \setminus \core$, and \emph{proximity}, \emph{i.e.}\ the editable area $\supp{}$ stays close to its original appearance.
\emph{Plausibility} further requires the area $\supp{}$ to stay realistic and coherent within the remaining fixed image while still changing visibly rather than adversarially.

\section{SegFactuals}
\label{sec:method}

SegFactuals answer an object-level query $(\x,\core,\src,\tgt)$ by taking the convex hull of $\core$ as editable area $\supp{}$ and inpainting it with a frozen generator that is steered by the explained segmenter $\seg$ (\cref{fig:pipeline}).
Following the training-free guidance paradigm of Universal Guidance~\cite{bansal2024universal} and TFG~\cite{ye2024tfg}, we start from a partially noised version of the original image, repeatedly estimate the clean image, composite it into the original scene and evaluate it with $\seg$.
Gradients of a validity loss and a similarity loss then correct the sampling direction.
Each requirement of \cref{sec:query} is addressed by one component: sparsity by the editable region and compositing (\cref{sec:hull,sec:clean-estimate}), plausibility by the generative prior (\cref{sec:prior}), and validity and proximity by the guidance losses (\cref{sec:objective}).

\subsection{The Convex Hull as Editable Region}
\label{sec:hull}
The editable area should contain the object but may extend beyond it, since the object's shape is itself part of the segmentation output and a target class may require a different silhouette. At the same time, it should exclude neighbouring objects, which the query does not concern.
Thus, we compute $\supp$ from the pixel coordinates of $\core$: we fill the convex hull polygon of $\core$ and remove all pixels within the hull that $\seg$ originally assigns to another object class (Supp.~A), \eg a pedestrian in front of a queried car. For an object split by occlusion, the hull also covers the gap between its parts.
The hull removes fine contour details while keeping the editable region compact, balancing freedom to change the object with preservation of the surrounding scene.
For inpainting it has a further benefit: the exact mask reveals the object's silhouette, from which the inpainter tends to reconstruct the original object (\cref{fig:hull,sec:ablations}).

\subsection{Generative Prior and Initialisation}
\label{sec:prior}

We use FLUX.1 Fill [dev]~\cite{bfl2024fluxfill}, a pretrained rectified-flow inpainting model~\cite{liu2023rectified,esser2024sd3}.
The generator remains frozen and receives the image with $\supp$ masked out as its native inpainting condition, so its learned image prior supports plausible completions that fit the surrounding scene.
In the prompted variant of SegFactuals, it also receives the target class as a prompt (``a photo of a car'').
SegFactuals also work with an empty prompt, so that the target enters only through the segmenter, which matters when prompt and model disagree (\cref{sec:res-swap}). Following SDEdit~\cite{meng2021sdedit}, sampling starts from an interpolation between the original image and noise, rather than full noise.
This favours small changes to the original object that reveal the cues the model responds to, rather than generating an entirely new object in its place.

\subsection{Guidance through the Clean Estimate}
\label{sec:clean-estimate}

Let $\z_\sigma$ be the image's current latent representation at noise level $\sigma$.
The generator predicts a velocity $\vel=\vel_\theta(\z_\sigma,\sigma)$, giving the one-step clean latent estimate
\begin{equation}
  \hat{\z}_0=\z_\sigma-\sigma\vel.
  \label{eq:clean-estimate}
\end{equation}
We decode $\hat{\z}_0$ to an image $\tilde{\x}$ and composite it into the full original scene to obtain $\hat{\x}$: inside $\supp$, a narrow blending band (feather) along the boundary smooths the transition, and pixels outside $\supp$ are copied from $\x$.
The explained segmenter evaluates $\hat{\x}$ in its full context, and the gradients of the loss in the next section guide the subsequent sampling.
The final output is composited in the same way, so sparsity holds by construction.

\subsection{Guidance Loss and Update}
\label{sec:objective}

We propose two losses that encourage validity and proximity, while plausibility is supplied by the generative prior:
\begin{equation}
  \mathcal{L}
  =
  \mathcal{L}_{\valloss}
  +\lambda_{\mathrm{sim}}\mathcal{L}_{\mathrm{sim}},
  \label{eq:objective}
\end{equation}
where $\mathcal{L}_{\valloss}$ pushes the object towards the target class $\tgt$ and $\mathcal{L}_{\mathrm{sim}}$ keeps the inpainted region close to the original:
\begin{align}
  \mathcal{L}_{\valloss}
  &=
  -\log\left(
    \frac{1}{|\mathcal{K}|}
    \sum_{u\in\mathcal{K}}p_{\tgt}(\hat{\x})_u
  \right),
  \label{eq:target} \\
  \mathcal{L}_{\mathrm{sim}}
  &=
  \frac{1}{3|\supp|}
  \sum_{u\in\supp}\sum_{c=1}^{3}
  \sqrt{
    \big(\tilde{\x}_{u,c}-\x_{u,c}\big)^2+\epsilon^2
  }.
  \label{eq:similarity}
\end{align}
In $\mathcal{L}_{\valloss}$, $\mathcal{K}$ contains the half of $\core$ with the highest target-class probability $p_{\tgt}(\hat{\x})_u$.
This pooling concentrates guidance on the most responsive pixels without requiring uniformly high target probability.
$\mathcal{L}_{\mathrm{sim}}$ is the Charbonnier loss~\cite{charbonnier1994}, a smooth approximation to the absolute pixel difference, computed on the decoded clean estimate $\tilde{\x}$. $c$ indexes RGB channels, and $\epsilon>0$ controls smoothing.

\paragraph{Update.}
We differentiate both terms w.r.t. the latent at $\sigma$:
\begin{equation}
  \mathbf{g}_{\valloss}
  =
  \nabla_{\z_\sigma}\mathcal{L}_{\valloss},
  \qquad
  \mathbf{g}_{\mathrm{sim}}
  =
  \nabla_{\z_\sigma}\mathcal{L}_{\mathrm{sim}}.
  \label{eq:gradients}
\end{equation}
Gradients are backpropagated through the clean estimate of \cref{eq:clean-estimate}, including the denoiser and the decoder. $\mathbf{g}_{\valloss}$ also passes through compositing and the segmenter.
Since the gradients have no natural scale, we normalise each to the velocity magnitude on the convex hull and add them to $\vel$:
\begin{equation}
  \tilde{\vel}
  =
  \vel
  +
  \eta
  \sum_{k\in\{\valloss,\mathrm{sim}\}}
  w_k
  \frac{\rms_M(\vel)}{\rms_M(\mathbf{g}_k)}
  M\odot\mathbf{g}_k,
  \label{eq:correction}
\end{equation}
where $\eta$ is the correction strength, $M$ is the convex hull $\supp$ at latent resolution, $\rms_M$ is the root mean square over $M$, $w_{\valloss}=1$, and $w_{\mathrm{sim}}=\lambda_{\mathrm{sim}}$, so that $\lambda_{\mathrm{sim}}$ in \cref{eq:objective} acts as the relative weight of the \emph{normalised} similarity gradient.
Guidance is applied within a fixed noise interval. All settings are given in Supp.~A.
\section{Evaluating Segmentation Counterfactuals}
\label{sec:evaluation}

\subsection{Evaluating Validity}
For classification, validity measures the share of counterfactual explanations that correctly change the classifier's decision. 
For pixel-wise segmentation, evaluating validity is not as simple, and the only previous related work on 2D-SCEs merely provided qualitative evaluation \cite{zemni2023octet}. 
Borrowing from research on adversarial attacks on segmentation models~\cite{metzen2017universal,nakka2020indirect}, we 
use \emph{Coverage}: the fraction of the object $\core$ that the segmenter assigns to $\tgt$, \emph{i.e.}\ how much of the targeted area is classified as the targeted class in the counterfactual.
However, Coverage does not consider the original predictions of the segmenter. 
A perfectly valid counterfactual would change all of the source class $\src$ pixels in $\core$ to the target class $\tgt$ without adding additional $\tgt$ pixels.
Thus, we propose to measure the Intersection over Union between the targeted pixels in $\x$ and the flipped pixels in $\xcf$. 
Let $S_{\x}\subseteq\core$ be the pixels predicted as $\src$ in the original $\x$, and let $T_{\x}$ and $T_{\xcf}$ be the pixels predicted as $\tgt$ in the original $\x$ and in the counterfactual $\xcf$, respectively.
We define the \emph{Counterfactual IoU} to be 
\begin{equation}
    \iouF=\frac{|S_{\x}\cap (T_{\xcf}\setminus T_{\x})|}
    {|S_{\x}\cup(T_{\xcf}\setminus T_{\x})|}.
\end{equation}
Here, $T_{\xcf}\setminus T_{\x}$ penalises unrequested label flips without penalising target labels that were already there.

Since object-level \sce{}s are meant to act on the editable area $\supp$, we also take a closer look at it with a \emph{Local Counterfactual IoU} that restricts the evaluation to $\supp$:
\begin{equation}
    \iouS=\frac{|S_{\x}\cap \bigl((T_{\xcf}\setminus T_{\x})\cap\supp\bigr)|}
    {|S_{\x}\cup \bigl((T_{\xcf}\setminus T_{\x})\cap\supp\bigr)|}.
\end{equation}
It measures whether the edit flips the targeted source pixels without creating new $\tgt$ pixels elsewhere in $\supp$.

\subsection{Evaluating Minimality}
\label{sec:eval-close}

Counterfactuals should stay close to the original input~\cite{wachter2017counterfactual,verma2024counterfactual}, which comprises proximity, \emph{i.e.}\ how similar the edited input remains, and sparsity, \emph{i.e.}\ how few parts of it change~\cite{mothilal2020dice,keane2021ifonly}.
Sparsity is built into the query: only the convex hull $\supp$ may change, and all pixels outside it remain bit-identical to the original.
We therefore measure proximity only on the editable area $\supp$, with SSIM~\cite{wang2004ssim} for structural and LPIPS~\cite{zhang2018lpips} for perceptual similarity (Supp.~C).

\begin{figure}[t]
  \centering
  \includegraphics[width=0.95\linewidth]{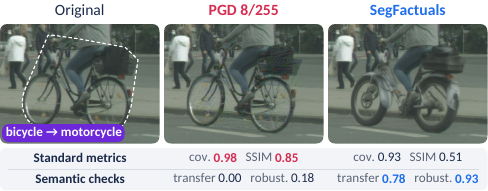}\\[3pt]
  {\scriptsize\setlength{\tabcolsep}{2.4pt}%
  \begin{tabular}{@{}ll*{4}{c}@{}}
    & & Cov.\,$\uparrow$ & SSIM\,$\uparrow$ & Transf.\,$\uparrow$ & Robust.\,$\uparrow$ \\
    \midrule
    \multirow{2}{*}{Cityscapes} & PGD 8/255 & \numPgdFigCityPGDeCov & \numPgdFigCityPGDeSsim & \numPgdFigCityPGDeTrCov & \numPgdFigCityPGDeRobust \\
     & SegFactuals (prompted) & \numPgdFigCityTgtPCov & \numPgdFigCityTgtPSsim & \numPgdFigCityTgtPTrCov & \numPgdFigCityTgtPRobust \\
    \midrule
    \multirow{2}{*}{COCO-Stuff} & PGD 8/255 & \numPgdFigCocoPGDeCov & \numPgdFigCocoPGDeSsim & \numPgdFigCocoPGDeTrCov & \numPgdFigCocoPGDeRobust \\
     & SegFactuals (prompted) & \numPgdFigCocoTgtPCov & \numPgdFigCocoTgtPSsim & \numPgdFigCocoTgtPTrCov & \numPgdFigCocoTgtPRobust \\
    \midrule
    \multirow{2}{*}{ISIC 2017} & PGD 8/255 & \numPgdFigIsicPGDeCov & \numPgdFigIsicPGDeSsim & \numPgdFigIsicPGDeTrCov & \numPgdFigIsicPGDeRobust \\
     & SegFactuals (prompted) & \numPgdFigIsicTgtPCov & \numPgdFigIsicTgtPSsim & \numPgdFigIsicTgtPTrCov & \numPgdFigIsicTgtPRobust \\
  \end{tabular}}
  \caption{\textbf{Standard metrics prefer the attack.} Top: Adversarial attacks (PGD) flip the object with higher Coverage and SSIM but no visible change. Bottom: over all samples, PGD rarely transfers to an independent segmenter and is less robust to transformations.
  }
  \label{fig:pgd}
\end{figure}

\begin{figure*}[t]
  \centering
  \includegraphics[width=0.95\textwidth]{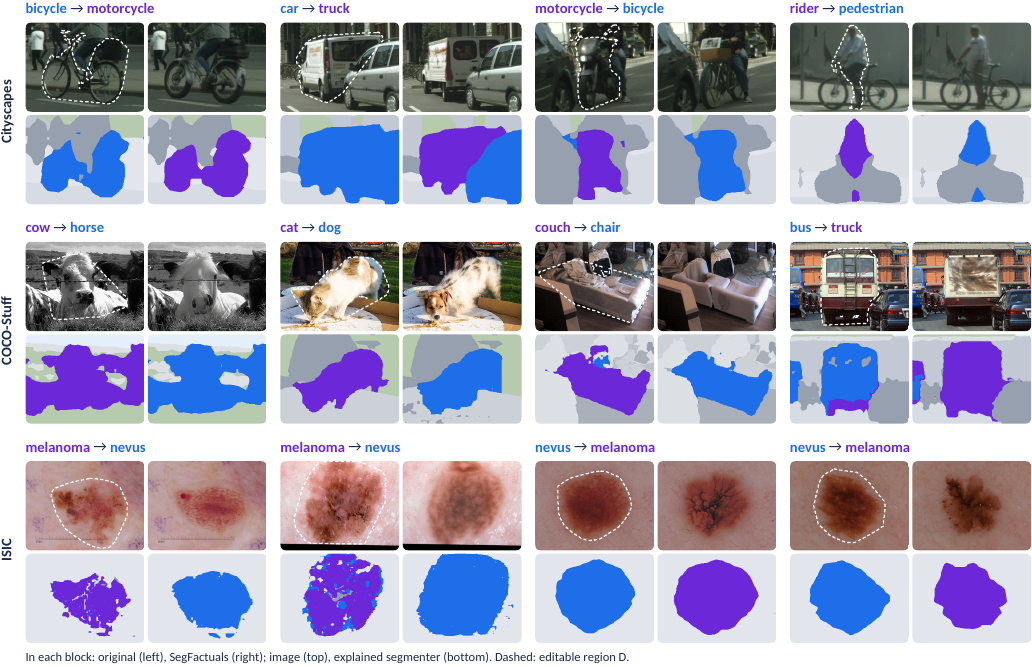}
  \caption{\textbf{Qualitative examples of SegFactuals}. 
     For instance, a bike with thicker tires and frame gets segmented as a motorcycle, a cow with more hair and oval nostrils gets segmented as a horse, and a melanoma with a smooth, rounded border gets segmented as a nevus. }
  \label{fig:qualitative}
\end{figure*}

\subsection{Evaluating Plausibility}

To measure wether the counterfactual distribution aligns with the training data distribution, we sample sets of crops around real and counterfactual objects of the same class and compute the kernel distance between DINOv2 features of these two sets (KDD, Supp.~C)~\cite{oquab2024dinov2,stein2023exposing}. 
We choose KDD over FID, since KDD is biased for small samples~\cite{binkowski2018demystifying}.

\paragraph{Semantic change.}
For counterfactuals to be interpretable, they should change the prediction \emph{through a visible, semantic change} of the object.
Validity and minimality metrics do not capture this: in \cref{fig:pgd}, a region-restricted adversarial attack reaches higher Coverage and SSIM than SegFactuals while leaving the object visibly unchanged. Over all objects, it transfers to an independent segmenter in at most \numPgdFigIsicPGDeTrCov\% of the queries.
We therefore add two checks that adversarial patterns tend to fail.
Transfer recomputes Coverage under an independent segmenter with a different architecture and pretraining~\cite{vaeth2023diffusion,bender2025desiderata}, as a proxy for human interpretation.
A semantic edit should transfer at least partly, whereas an adversarial pattern usually does not. Cues specific to the explained model need not transfer, so we read Transfer relative to the baselines, not as a pass/fail criterion.
Robustness is the mean Coverage after JPEG compression, blur, rescaling and VAE re-encoding (Supp.~G). Adversarial perturbations are fragile under such transformations~\cite{guo2018countering}, whereas a semantic edit should survive them.

\section{Experiments}
\label{sec:experiments}

\subsection{Experimental setup}
\label{sec:setup}

\paragraph{Setting.} We explain a DINOv2-B~\cite{oquab2024dinov2} segmenter with a linear head, trained on each of the three datasets below.
The independent segmenter for Transfer is a Mask2Former~\cite{cheng2022mask2former} with different pretraining (Supp.~A and F). To test generalisation, we also explain this Mask2Former directly (Supp.~J).
For each dataset, we define pairs of similar classes, which the \sce{}s should flip. We sample images for each pair and explain only that query in each image (Supp.~B).
\begin{compactlist}
  \item \textbf{Cityscapes}~\cite{cordts2016cityscapes}: driving scenes. Flips: car$\leftrightarrow$truck, bicycle$\leftrightarrow$motorcycle, rider$\leftrightarrow$pedestrian (\numCityN queries).
  \item \textbf{COCO-Stuff}~\cite{caesar2018cocostuff}: general scenes with 171 classes. Flips: dog$\leftrightarrow$cat, horse$\leftrightarrow$cow, zebra$\leftrightarrow$horse, bus$\leftrightarrow$truck, couch$\leftrightarrow$chair (\numCocoN queries).
  \item \textbf{ISIC 2017}~\cite{codella2018skin}: dermoscopy images of skin lesions. Flips: melanoma$\leftrightarrow$nevus (\numIsicN queries).
\end{compactlist}
Hyperparameter selection is in Supp.~A, 95\% bootstrap intervals for all results are in Supp.~D. We compare with the following \textbf{baselines} that share our convex hull, context crops (see Supp.~A) and seeds.
\begin{compactlist}
  \item \textbf{Prompt-only}: a target-class prompt, without guidance.
  \item \textbf{Prompted Best-of-\numBestOfN}: the Prompt-only sample with the highest Coverage among \numBestOfN seeds.
  \item \textbf{OCTET}~\cite{zemni2023octet}: See related work. For Cityscapes, we use the released model, trained on BDD100K~\cite{yu2020bdd100k} driving scenes. Our added \emph{convex hull} variant composites the output into the original on $\supp$ for a fair comparison (Supp.~A). 
  \item \textbf{MACE}~\cite{nguyen2026mace}, adapted: The region-specific classification explainer closest to ours. We port it to segmentation with gradient guidance and supply it with a better inpainter \cite{bfl2024fluxfill} for a fair comparison (Supp.~A).
\end{compactlist}
We report \emph{prompted} SegFactuals, following MACE~\cite{nguyen2026mace}, and additionally evaluate a \emph{prompt-free} variant (\cref{sec:res-swap}).

\subsection{Main results}
\label{sec:res-guidance}
\label{sec:res-semantic}
\label{sec:res-octet}

\paragraph{Experiment.}
First, we compare SegFactuals with all baselines on the queries of each dataset, using the metrics defined in \cref{sec:evaluation}.
Results are shown in \cref{tab:main,tab:main-coco,tab:main-isic}, and \cref{fig:qualitative} provides qualitative samples of SegFactuals.

\paragraph{Strong object-level counterfactuals for semantic segmentation.}
We find that a state-of-the-art inpainter alone cannot create valid object-level SCEs, even with a target prompt and the best of eight samples: \textit{Prompt-only} and \textit{Prompted Best-of-8} reach at most 31.7\% Coverage, compared to at least 77.1\% Coverage for \textit{SegFactuals} and 70.1\% for prompt-free SegFactuals over all evaluated datasets. The pattern holds for the Mask2Former (Supp.~J): SegFactuals reach 70.4--75.7\% Coverage against at most 40.0\% for generative baselines.
\begin{table}[!t]
\begingroup
  \centering
  \scriptsize
  \setlength{\tabcolsep}{1.6pt}
  \resizebox{\linewidth}{!}{%
  \begin{tabular}{@{}l*{9}{c}@{}}
    & Cov. & $\iouS$ & $\iouF$ & Transf. & Robust. & SSIM & LPIPS & KDD & Time \\
    Method & $\uparrow$ & $\uparrow$ & $\uparrow$ & $\uparrow$ & $\uparrow$ & $\uparrow$ & $\downarrow$ & $\downarrow$ & s \\
    \midrule
    Prompt-only & \numTabCityPromptCov & \numTabCityPromptStrict & \numTabCityPromptFull & \numTabCityPromptTrCov & \numTabCityPromptRobust & \numTabCityPromptSsim & \numTabCityPromptLpips & \numTabCityPromptKdd & \numTabCityPromptTime \\
    Prompted Best-of-\numBestOfN & \numTabCityBoNPCov & \numTabCityBoNPStrict & \numTabCityBoNPFull & \numTabCityBoNPTrCov & \numTabCityBoNPRobust & \numTabCityBoNPSsim & \numTabCityBoNPLpips & \numTabCityBoNPKdd & \numTabCityBoNPTime \\
    OCTET \cite{zemni2023octet} & \numTabCityOctNCov & \numTabCityOctNStrict & \numTabCityOctNFull & \numTabCityOctNTrCov & \numTabCityOctNRobust & \numTabCityOctNSsim & \numTabCityOctNLpips & \numTabCityOctNKdd & \numTabCityOctNTime \\
    OCTET \cite{zemni2023octet} (hull) & \numTabCityOctMCov & \numTabCityOctMStrict & \numTabCityOctMFull & \numTabCityOctMTrCov & \numTabCityOctMRobust & \numTabCityOctMSsim & \numTabCityOctMLpips & \numTabCityOctMKdd & \numTabCityOctMTime \\
    MACE~\cite{nguyen2026mace} (adapted) & \numTabCityMACECov & \numTabCityMACEStrict & \numTabCityMACEFull & \numTabCityMACETrCov & \numTabCityMACERobust & \numTabCityMACESsim & \numTabCityMACELpips & \numTabCityMACEKdd & \numTabCityMACETime \\
    SegFactuals (prompt-free) & \numTabCityMainCov & \numTabCityMainStrict & \numTabCityMainFull & \numTabCityMainTrCov & \numTabCityMainRobust & \numTabCityMainSsim & \numTabCityMainLpips & \numTabCityMainKdd & \numTabCityMainTime \\
    SegFactuals (prompted) & \numTabCityTgtPCov & \numTabCityTgtPStrict & \numTabCityTgtPFull & \numTabCityTgtPTrCov & \numTabCityTgtPRobust & \numTabCityTgtPSsim & \numTabCityTgtPLpips & \numTabCityTgtPKdd & \numTabCityTgtPTime \\
  \end{tabular}}
  \caption{\textbf{Results on Cityscapes.}}
  \label{tab:main}
\endgroup
  \vspace{2pt}
\begingroup
  \centering
  \scriptsize
  \setlength{\tabcolsep}{1.6pt}
  \resizebox{\linewidth}{!}{%
  \begin{tabular}{@{}l*{9}{c}@{}}
    & Cov. & $\iouS$ & $\iouF$ & Transf. & Robust. & SSIM & LPIPS & KDD & Time \\
    Method & $\uparrow$ & $\uparrow$ & $\uparrow$ & $\uparrow$ & $\uparrow$ & $\uparrow$ & $\downarrow$ & $\downarrow$ & s \\
    \midrule
    Prompt-only & \numTabCocoPromptCov & \numTabCocoPromptStrict & \numTabCocoPromptFull & \numTabCocoPromptTrCov & \numTabCocoPromptRobust & \numTabCocoPromptSsim & \numTabCocoPromptLpips & \numTabCocoPromptKdd & \numTabCocoPromptTime \\
    Prompted Best-of-\numBestOfN & \numTabCocoBoNPCov & \numTabCocoBoNPStrict & \numTabCocoBoNPFull & \numTabCocoBoNPTrCov & \numTabCocoBoNPRobust & \numTabCocoBoNPSsim & \numTabCocoBoNPLpips & \numTabCocoBoNPKdd & \numTabCocoBoNPTime \\
    MACE~\cite{nguyen2026mace} (adapted) & \numTabCocoMACECov & \numTabCocoMACEStrict & \numTabCocoMACEFull & \numTabCocoMACETrCov & \numTabCocoMACERobust & \numTabCocoMACESsim & \numTabCocoMACELpips & \numTabCocoMACEKdd & \numTabCocoMACETime \\
    SegFactuals (prompt-free) & \numTabCocoMainCov & \numTabCocoMainStrict & \numTabCocoMainFull & \numTabCocoMainTrCov & \numTabCocoMainRobust & \numTabCocoMainSsim & \numTabCocoMainLpips & \numTabCocoMainKdd & \numTabCocoMainTime \\
    SegFactuals (prompted) & \numTabCocoTgtPCov & \numTabCocoTgtPStrict & \numTabCocoTgtPFull & \numTabCocoTgtPTrCov & \numTabCocoTgtPRobust & \numTabCocoTgtPSsim & \numTabCocoTgtPLpips & \numTabCocoTgtPKdd & \numTabCocoTgtPTime \\
  \end{tabular}}
  \caption{\textbf{Results on COCO-Stuff.}}
  \label{tab:main-coco}
\endgroup
  \vspace{2pt}
\begingroup
  \centering
  \scriptsize
  \setlength{\tabcolsep}{1.6pt}
  \resizebox{\linewidth}{!}{%
  \begin{tabular}{@{}l*{9}{c}@{}}
    & Cov. & $\iouS$ & $\iouF$ & Transf. & Robust. & SSIM & LPIPS & KDD & Time \\
    Method & $\uparrow$ & $\uparrow$ & $\uparrow$ & $\uparrow$ & $\uparrow$ & $\uparrow$ & $\downarrow$ & $\downarrow$ & s \\
    \midrule
    Prompt-only & \numTabIsicPromptCov & \numTabIsicPromptStrict & \numTabIsicPromptFull & \numTabIsicPromptTrCov & \numTabIsicPromptRobust & \numTabIsicPromptSsim & \numTabIsicPromptLpips & \numTabIsicPromptKdd & \numTabIsicPromptTime \\
    Prompted Best-of-\numBestOfN & \numTabIsicBoNPCov & \numTabIsicBoNPStrict & \numTabIsicBoNPFull & \numTabIsicBoNPTrCov & \numTabIsicBoNPRobust & \numTabIsicBoNPSsim & \numTabIsicBoNPLpips & \numTabIsicBoNPKdd & \numTabIsicBoNPTime \\
    MACE~\cite{nguyen2026mace} (adapted) & \numTabIsicMACECov & \numTabIsicMACEStrict & \numTabIsicMACEFull & \numTabIsicMACETrCov & \numTabIsicMACERobust & \numTabIsicMACESsim & \numTabIsicMACELpips & \numTabIsicMACEKdd & \numTabIsicMACETime \\
    SegFactuals (prompt-free) & \numTabIsicMainCov & \numTabIsicMainStrict & \numTabIsicMainFull & \numTabIsicMainTrCov & \numTabIsicMainRobust & \numTabIsicMainSsim & \numTabIsicMainLpips & \numTabIsicMainKdd & \numTabIsicMainTime \\
    SegFactuals (prompted) & \numTabIsicTgtPCov & \numTabIsicTgtPStrict & \numTabIsicTgtPFull & \numTabIsicTgtPTrCov & \numTabIsicTgtPRobust & \numTabIsicTgtPSsim & \numTabIsicTgtPLpips & \numTabIsicTgtPKdd & \numTabIsicTgtPTime \\
  \end{tabular}}
  \caption{\textbf{Results on ISIC 2017.}}
  \label{tab:main-isic}
\endgroup
\end{table}

\textbf{SegFactuals vs. an adapted MACE.}
SegFactuals raise Coverage over MACE (adapted to segmentation by us and equipped with a better inpainter \cite{bfl2024fluxfill}) by 7.4, 12.9 and 19.5 points on Cityscapes, COCO-Stuff and ISIC, and our counterfactuals transfer to the independent segmenter 1.5x to 2.8x as often, and survive transformations better.
MACE stays closer to the original, with higher $\iouF$ on Cityscapes and lower KDD on all three datasets, because it repaints only the most attributed part, but it needs 4--5x the compute.

\textbf{SegFactuals vs. OCTET.}
Both with and without a prompt, SegFactuals outperform OCTET \cite{zemni2023octet}, the only other method that explains individual decisions of a 2D segmenter, on almost every metric. Our method achieves better Coverage, IoU, similarity, realism, Transfer, and Robustness. Notably, SegFactuals require $2.5$ times less compute with an off-the-shelf generator, while OCTET relies on a driving-specific model (hence Cityscapes only).

\begin{figure}[t]
  \centering
  \includegraphics[width=\linewidth]{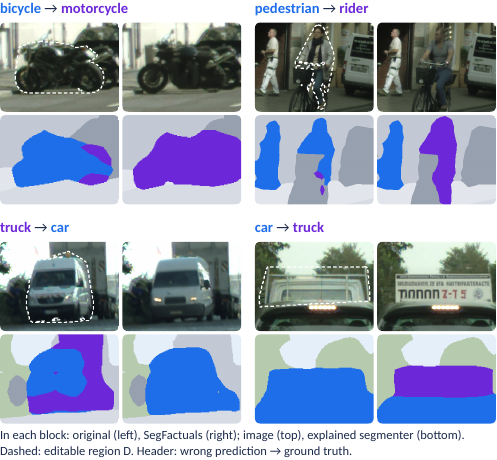}
  \caption{\textbf{Diagnosing real failures.}  
  SegFactuals for misclassified objects yield testable hypotheses about failure modes.
    }
  \label{fig:failures}
\end{figure}

\subsection{Counterfactuals for real failures}
\label{sec:res-failures}

\paragraph{Experiment.}
Explanations matter most where a model is wrong.
For a misclassified object, a counterfactual towards the correct class can help to understand the segmenter's mistake.
We mine the Cityscapes validation set for large objects of which the segmenter assigns at least 20\% of pixels to an incorrect class (Supp.~B) and run prompt-free SegFactuals on them (\cref{fig:failures}).

\paragraph{SegFactuals yield concrete hypotheses about failures.}
Analysing failures with SegFactuals visualises the semantic cues a model relies on and how those can lead to failures. \emph{E.g.}, a motorcycle from which SegFactuals remove chrome-bar elements similar to a bicycle's frame gets correctly segmented (\cref{fig:failures}, top left). \Cref{fig:failures}, top right, shows an example where a woman riding a bike is incorrectly segmented as a pedestrian rather than a rider, a potentially dangerous failure in driving. Here, the counterfactual changes the person's appearance, including their apparent gender, while the pose stays the same, and the segmenter then correctly predicts a rider. Examples cannot establish a social bias, but they yield a testable hypothesis.

\subsection{Feature Attribution Experiments}
\label{sec:res-attribution}

\begin{figure}[t]
  \centering
  \includegraphics[width=0.95\linewidth]{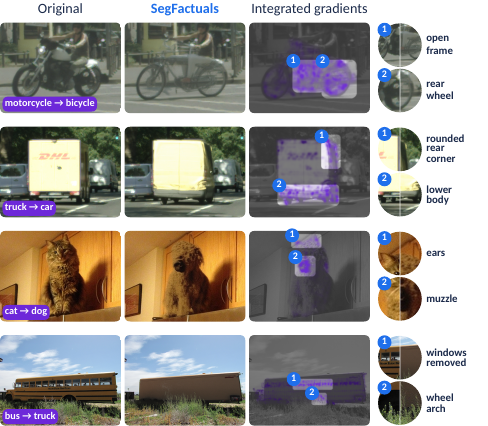}
  \caption{\textbf{Where the attribution lies.} 
    Integrated gradients show that the segmenter relies on the semantic changes. 
    }
  \label{fig:attribution}
\end{figure}

\paragraph{Experiment.}
Label flips could stem from a few changed pixels while the visible changes merely accompany them.
Thus, we investigate \emph{which pixels} changed the prediction. Integrated gradients (IG)~\cite{sundararajan2017axiomatic} from the original to the counterfactual show where the gain in target score comes from (\cref{fig:attribution}).
Further, we test \emph{how much} different pixel regions matter. Inspired by deletion tests~\cite{petsiuk2018rise}, we split the convex hull into SLIC regions~\cite{achanta2012slic} and paste the original image back region by region to see segmentation changes (Supp.~K).

\paragraph{Visible semantic edits actually drive the prediction.}
We find that IG concentrates on parts a user can name, such as the frame and rear wheel of a motorcycle or the muzzle of a cat (\cref{fig:attribution}).
Undoing these parts undoes the change: restoring only the top IG region costs \numAttCityTop points of target probability on Cityscapes (prompt-free), against \numAttCityCtrl for a random region of similar area, and restoring in IG order lowers the target probability earlier than by pixel change or at random.

\subsection{Prompt-free SegFactuals}
\label{sec:res-swap}

\begin{figure}[t]
  \centering

    \includegraphics[width=0.9\linewidth]{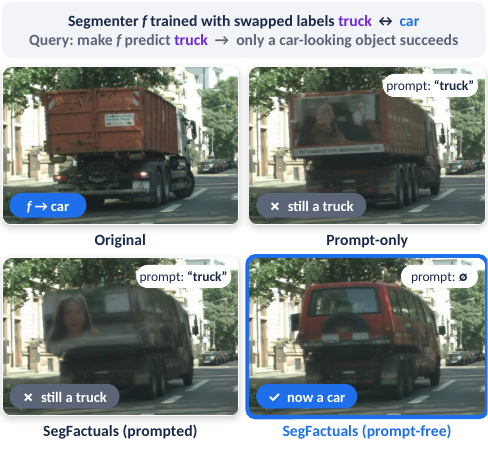}%
  
  \caption{\textbf{Prompting can hurt explanations.}
  Prompts can conflict with the segmenter's decision criteria.}
  \label{fig:labelswap}
\end{figure}

\paragraph{Experiment.}
For classification, several counterfactual methods use prompting~\cite{jeanneret2024time,spanos2025vcece,nguyen2026mace}, but explanations should follow the explained model, even where the model disagrees with language.
We test if this is the case with a proxy failure that no prompt can anticipate: two linear heads on DINOv2-B, trained identically except that for one, the car and truck labels are swapped (Supp.~I).
Under the swapped head, a truck is labelled car, so the query ``a truck'' can only succeed and uncover the model's failure with something that looks like a car.
We evaluate Coverage under the swapped head.
As a proxy for semantic change \cite{vaeth2023diffusion}, we additionally verify whether an independent Mask2Former \cite{cheng2022mask2former} segments the counterfactuals as intended (\emph{e.g.}, with swapped labels for the swapped head). Results for \textit{Prompt-only}, \textit{SegFactuals} and its prompt-free variant are in Supp.~I, and \cref{fig:labelswap} visualises how prompting can confound counterfactual explanations.

\paragraph{Model gradients and prompts sometimes disagree.}

Under the swapped head, \textit{Prompt-only} reaches only 4.9\% Coverage, while both SegFactuals variants reach high Coverage (83.9\% prompt-free, 82.6\% prompted), since the gradient carries the model's semantics.
For prompt-free \textit{SegFactuals}, which never see the label's name, the independent segmenter recognises 59.8\% of the edited object pixels as the swapped label, so their target semantics come from the swapped-label segmenter.
\textit{SegFactuals} with prompt are pulled towards the un-swapped label by the inpainter's language prior, and the independent segmenter recognises the swapped label only in 49.4\% (Supp.~I).
This toy example shows how prompts can confound the model's signal with language priors, which the prompt-free variant avoids by design. Users may weigh the gains of prompting against prompt-free SegFactuals' ability to uncover unexpected behaviour.

\subsection{Ablations}
\label{sec:ablations}

Ablations (Supp.~H) show that the validity loss drives Coverage, while similarity and partial noising keep the edit close. Using the exact mask would raise SSIM but lower Coverage, as it reveals the silhouette (\cref{fig:hull}).

\section{Conclusion}
\label{sec:conclusion}

Semantic segmenters fail on objects, so their explanations should concern objects.
We formalised object-level counterfactual queries in a fixed scene, translated validity, minimality and plausibility into metrics for them, and introduced SegFactuals, which answer these queries with an off-the-shelf inpainter steered by the segmenter's gradients.

\emph{Are the flips valid?} SegFactuals flip 7.4--19.5 percentage points more of the object than the strongest generative baseline. 
The trend remains for a different segmenter.

\emph{Are they semantic?} Unlike adversarial attacks, SegFactuals edits transfer to an independent segmenter up to 2.8x as often as MACE, survive image transformations, and the explained segmenter focuses on visible, nameable parts.

\emph{Are they useful?} On real failures, SegFactuals turn misclassifications into testable hypotheses, and without a prompt they expose a model that disagrees with language, where prompted edits follow the prompt instead.

\paragraph{Limitations.}
We do not run a user study. The convex hull bounds shape changes, and edits seem less realistic where the inpainting prior is weak.

\paragraph{Acknowledgements.}
This work was supported by the Bavarian Ministry of Economic Affairs, Regional Development and Energy (StMWi) within the project SasKKIA (grant no. DIE-2603-0002).
This paper is also supported by the DAAD programme Konrad Zuse Schools of Excellence in Artificial Intelligence, sponsored by the Federal Ministry of Research, Technology and Space.

{
    \small
    \bibliographystyle{ieeenat_fullname}
    \bibliography{main}

\begin{thebibliography}{75}
\providecommand{\natexlab}[1]{#1}
\providecommand{\url}[1]{\texttt{#1}}
\expandafter\ifx\csname urlstyle\endcsname\relax
  \providecommand{\doi}[1]{doi: #1}\else
  \providecommand{\doi}{doi: \begingroup \urlstyle{rm}\Url}\fi

\bibitem[Achanta et~al.(2012)Achanta, Shaji, Smith, Lucchi, Fua, and
  Süsstrunk]{achanta2012slic}
Radhakrishna Achanta, Appu Shaji, Kevin Smith, Aurelien Lucchi, Pascal Fua, and
  Sabine Süsstrunk.
\newblock Slic superpixels compared to state-of-the-art superpixel methods.
\newblock \emph{IEEE Transactions on Pattern Analysis and Machine
  Intelligence}, 34\penalty0 (11):\penalty0 2274--2282, 2012.

\bibitem[Augustin et~al.(2022)Augustin, Boreiko, Croce, and
  Hein]{augustin2022dvce}
Maximilian Augustin, Valentyn Boreiko, Francesco Croce, and Matthias Hein.
\newblock Diffusion visual counterfactual explanations.
\newblock In \emph{Advances in Neural Information Processing Systems}, pages
  364--377. Curran Associates, Inc., 2022.

\bibitem[Bansal et~al.(2024)Bansal, Chu, Schwarzschild, Sengupta, Goldblum,
  Geiping, and Goldstein]{bansal2024universal}
Arpit Bansal, Hong-Min Chu, Avi Schwarzschild, Roni Sengupta, Micah Goldblum,
  Jonas Geiping, and Tom Goldstein.
\newblock Universal guidance for diffusion models.
\newblock In \emph{International Conference on Learning Representations}, pages
  51304--51323, 2024.

\bibitem[Bender et~al.(2026)Bender, Herrmann, Müller, and
  Montavon]{bender2025desiderata}
Sidney Bender, Jan Herrmann, Klaus-Robert Müller, and Grégoire Montavon.
\newblock Towards desiderata-driven design of visual counterfactual explainers.
\newblock \emph{Pattern Recognition}, 174:\penalty0 112811, 2026.

\bibitem[Bi{\'n}kowski et~al.(2018)Bi{\'n}kowski, Sutherland, Arbel, and
  Gretton]{binkowski2018demystifying}
Miko{\l}aj Bi{\'n}kowski, Danica~J. Sutherland, Michael Arbel, and Arthur
  Gretton.
\newblock Demystifying {MMD} {GAN}s.
\newblock In \emph{International Conference on Learning Representations
  (ICLR)}, 2018.

\bibitem[{Black Forest Labs}(2024)]{bfl2024fluxfill}
{Black Forest Labs}.
\newblock {FLUX.1 Fill [dev]}.
\newblock \url{https://huggingface.co/black-forest-labs/FLUX.1-Fill-dev}, 2024.

\bibitem[Bouras et~al.(2026)Bouras, Makris, Gkillas, Lalos, and
  Tserpes]{bouras2026lidar}
Stavros Bouras, Antonios Makris, Alexandros Gkillas, Aris~S. Lalos, and
  Konstantinos Tserpes.
\newblock Adversarially guided diffusion for lidar range image synthesis.
\newblock \emph{CoRR}, abs/2607.09787, 2026.

\bibitem[Caesar et~al.(2018)Caesar, Uijlings, and Ferrari]{caesar2018cocostuff}
Holger Caesar, Jasper Uijlings, and Vittorio Ferrari.
\newblock Coco-stuff: Thing and stuff classes in context.
\newblock In \emph{2018 IEEE/CVF Conference on Computer Vision and Pattern
  Recognition}, pages 1209--1218, 2018.

\bibitem[Charbonnier et~al.(1994)Charbonnier, Blanc-Feraud, Aubert, and
  Barlaud]{charbonnier1994}
P. Charbonnier, L. Blanc-Feraud, G. Aubert, and M. Barlaud.
\newblock Two deterministic half-quadratic regularization algorithms for
  computed imaging.
\newblock In \emph{Proceedings of 1st International Conference on Image
  Processing}, pages 168--172 vol.2, 1994.

\bibitem[Cheng et~al.(2022)Cheng, Misra, Schwing, Kirillov, and
  Girdhar]{cheng2022mask2former}
Bowen Cheng, Ishan Misra, Alexander~G. Schwing, Alexander Kirillov, and Rohit
  Girdhar.
\newblock Masked-attention mask transformer for universal image segmentation.
\newblock In \emph{2022 IEEE/CVF Conference on Computer Vision and Pattern
  Recognition (CVPR)}, pages 1280--1289, 2022.

\bibitem[Ciprián-Sánchez et~al.(2025)Ciprián-Sánchez, Burmeister, Richter,
  and Döllner]{ciprian2025explaining}
Jorge~Francisco Ciprián-Sánchez, Josafat-Mattias Burmeister, Rico Richter,
  and Jürgen Döllner.
\newblock Explaining 3d point cloud semantic segmentation models through
  adversarial attacks.
\newblock In \emph{2025 IEEE/CVF Conference on Computer Vision and Pattern
  Recognition Workshops (CVPRW)}, pages 2782--2791, 2025.

\bibitem[Codella et~al.(2018)Codella, Gutman, Celebi, Helba, Marchetti, Dusza,
  Kalloo, Liopyris, Mishra, Kittler, and Halpern]{codella2018skin}
Noel C.~F. Codella, David Gutman, M.~Emre Celebi, Brian Helba, Michael~A.
  Marchetti, Stephen~W. Dusza, Aadi Kalloo, Konstantinos Liopyris, Nabin
  Mishra, Harald Kittler, and Allan Halpern.
\newblock Skin lesion analysis toward melanoma detection: A challenge at the
  2017 international symposium on biomedical imaging (isbi), hosted by the
  international skin imaging collaboration (isic).
\newblock In \emph{2018 IEEE 15th International Symposium on Biomedical Imaging
  (ISBI 2018)}, pages 168--172, 2018.

\bibitem[Cohen et~al.(2025)Cohen, Blankemeier, and
  Chaudhari]{cohen2025explaining}
Joseph~Paul Cohen, Louis Blankemeier, and Akshay Chaudhari.
\newblock Explaining {3D} computed tomography classifiers with counterfactuals.
\newblock \emph{arXiv preprint arXiv:2502.07156}, 2025.

\bibitem[Cordts et~al.(2016)Cordts, Omran, Ramos, Rehfeld, Enzweiler, Benenson,
  Franke, Roth, and Schiele]{cordts2016cityscapes}
Marius Cordts, Mohamed Omran, Sebastian Ramos, Timo Rehfeld, Markus Enzweiler,
  Rodrigo Benenson, Uwe Franke, Stefan Roth, and Bernt Schiele.
\newblock The cityscapes dataset for semantic urban scene understanding.
\newblock In \emph{Proceedings of the IEEE Conference on Computer Vision and
  Pattern Recognition (CVPR)}, 2016.

\bibitem[Epstein et~al.(2022)Epstein, Park, Zhang, Shechtman, and
  Efros]{epstein2022blobgan}
Dave Epstein, Taesung Park, Richard Zhang, Eli Shechtman, and Alexei~A. Efros.
\newblock Blobgan: Spatially disentangled scene representations.
\newblock In \emph{Computer Vision -- ECCV 2022}, pages 616--635, Cham, 2022.
  Springer Nature Switzerland.

\bibitem[Esser et~al.(2024)Esser, Kulal, Blattmann, Entezari, M{\"u}ller,
  Saini, Levi, Lorenz, Sauer, Boesel, Podell, Dockhorn, English, and
  Rombach]{esser2024sd3}
Patrick Esser, Sumith Kulal, Andreas Blattmann, Rahim Entezari, Jonas
  M{\"u}ller, Harry Saini, Yam Levi, Dominik Lorenz, Axel Sauer, Frederic
  Boesel, Dustin Podell, Tim Dockhorn, Zion English, and Robin Rombach.
\newblock Scaling rectified flow transformers for high-resolution image
  synthesis.
\newblock In \emph{Forty-first International Conference on Machine Learning},
  2024.

\bibitem[Feng et~al.(2021)Feng, Haase-Schütz, Rosenbaum, Hertlein, Gläser,
  Timm, Wiesbeck, and Dietmayer]{feng2021deep}
Di Feng, Christian Haase-Schütz, Lars Rosenbaum, Heinz Hertlein, Claudius
  Gläser, Fabian Timm, Werner Wiesbeck, and Klaus Dietmayer.
\newblock Deep multi-modal object detection and semantic segmentation for
  autonomous driving: Datasets, methods, and challenges.
\newblock \emph{IEEE Transactions on Intelligent Transportation Systems},
  22\penalty0 (3):\penalty0 1341--1360, 2021.

\bibitem[Fontanella et~al.(2025)Fontanella, Mair, Wardlaw, Trucco, and
  Storkey]{fontanella2024diffusion}
Alessandro Fontanella, Grant Mair, Joanna Wardlaw, Emanuele Trucco, and Amos
  Storkey.
\newblock Diffusion models for counterfactual generation and anomaly detection
  in brain images.
\newblock \emph{IEEE Transactions on Medical Imaging}, 44\penalty0
  (9):\penalty0 3574--3585, 2025.

\bibitem[Freiesleben(2022)]{freiesleben2022intriguing}
Timo Freiesleben.
\newblock The intriguing relation between counterfactual explanations and
  adversarial examples.
\newblock \emph{Minds and Machines}, 32\penalty0 (1):\penalty0 77--109, 2022.

\bibitem[Garg et~al.(2020)Garg, Sünderhauf, Dayoub, Morrison, Cosgun,
  Carneiro, Wu, Chin, Reid, Gould, Corke, and Milford]{garg2020semantics}
Sourav Garg, Niko Sünderhauf, Feras Dayoub, Douglas Morrison, Akansel Cosgun,
  Gustavo Carneiro, Qi Wu, Tat-Jun Chin, Ian Reid, Stephen Gould, Peter Corke,
  and Michael Milford.
\newblock Semantics for robotic mapping, perception and interaction: A survey.
\newblock \emph{Foundations and Trends in Robotics}, 8\penalty0 (1-2):\penalty0
  1--224, 2020.

\bibitem[Goyal et~al.(2019)Goyal, Wu, Ernst, Batra, Parikh, and
  Lee]{goyal2019counterfactual}
Yash Goyal, Ziyan Wu, Jan Ernst, Dhruv Batra, Devi Parikh, and Stefan Lee.
\newblock Counterfactual visual explanations.
\newblock In \emph{Proceedings of the 36th International Conference on Machine
  Learning}, pages 2376--2384. PMLR, 2019.

\bibitem[Gu et~al.(2022)Gu, Zhao, Tresp, and Torr]{gu2022segpgd}
Jindong Gu, Hengshuang Zhao, Volker Tresp, and Philip H.~S. Torr.
\newblock Segpgd: An effective and efficient adversarial attack
  for evaluating and boosting segmentation robustness.
\newblock In \emph{Computer Vision -- ECCV 2022}, pages 308--325, Cham, 2022.
  Springer Nature Switzerland.

\bibitem[Guidotti(2024)]{guidotti2024counterfactual}
Riccardo Guidotti.
\newblock Counterfactual explanations and how to find them: literature review
  and benchmarking.
\newblock \emph{Data Mining and Knowledge Discovery}, 38\penalty0 (5):\penalty0
  2770--2824, 2024.

\bibitem[Guo et~al.(2018)Guo, Rana, Cisse, and van~der
  Maaten]{guo2018countering}
Chuan Guo, Mayank Rana, Moustapha Cisse, and Laurens van~der Maaten.
\newblock Countering adversarial images using input transformations.
\newblock In \emph{International Conference on Learning Representations}, 2018.

\bibitem[Guo et~al.(2026)Guo, Christensen, Dahl, and
  Hannemose]{guo2026maskdime}
Changlu Guo, Anders~Nymark Christensen, Anders~Bjorholm Dahl, and Morten~Rieger
  Hannemose.
\newblock Maskdime: Adaptive masked diffusion for precise and efficient visual
  counterfactual explanations.
\newblock In \emph{Proceedings of the IEEE/CVF Conference on Computer Vision
  and Pattern Recognition (CVPR)}, pages 24118--24128, 2026.

\bibitem[Hoyer et~al.(2019)Hoyer, Munoz, Katiyar, Khoreva, and
  Fischer]{hoyer2019grid}
Lukas Hoyer, Mauricio Munoz, Prateek Katiyar, Anna Khoreva, and Volker Fischer.
\newblock Grid saliency for context explanations of semantic segmentation.
\newblock In \emph{Advances in Neural Information Processing Systems}. Curran
  Associates, Inc., 2019.

\bibitem[Jacob et~al.(2022)Jacob, Zablocki, Ben-Younes, Chen, P{\'e}rez, and
  Cord]{jacob2022steex}
Paul Jacob, {\'E}loi Zablocki, H{\'e}di Ben-Younes, Micka{\"e}l Chen, Patrick
  P{\'e}rez, and Matthieu Cord.
\newblock Steex: Steering counterfactual explanations with semantics.
\newblock In \emph{Computer Vision -- ECCV 2022}, pages 387--403, Cham, 2022.
  Springer Nature Switzerland.

\bibitem[Jeanneret et~al.(2022)Jeanneret, Simon, and Jurie]{jeanneret2022dime}
Guillaume Jeanneret, Loic Simon, and Frederic Jurie.
\newblock Diffusion models for counterfactual explanations.
\newblock In \emph{Proceedings of the Asian Conference on Computer Vision
  (ACCV)}, pages 858--876, 2022.

\bibitem[Jeanneret et~al.(2023)Jeanneret, Simon, and Jurie]{jeanneret2023ace}
Guillaume Jeanneret, Loic Simon, and Frederic Jurie.
\newblock { Adversarial Counterfactual Visual Explanations }.
\newblock In \emph{2023 IEEE/CVF Conference on Computer Vision and Pattern
  Recognition (CVPR)}, pages 16425--16435, Los Alamitos, CA, USA, 2023. IEEE
  Computer Society.

\bibitem[Jeanneret et~al.(2024)Jeanneret, Simon, and Jurie]{jeanneret2024time}
Guillaume Jeanneret, Loïc Simon, and Frédéric Jurie.
\newblock Text-to-image models for counterfactual explanations: a black-box
  approach.
\newblock In \emph{Proceedings of the IEEE/CVF Winter Conference on
  Applications of Computer Vision (WACV)}, 2024.

\bibitem[Keane et~al.(2021)Keane, Kenny, Delaney, and Smyth]{keane2021ifonly}
Mark~T. Keane, Eoin~M. Kenny, Eoin Delaney, and Barry Smyth.
\newblock If only we had better counterfactual explanations: Five key deficits
  to rectify in the evaluation of counterfactual {XAI} techniques.
\newblock In \emph{Proceedings of the Thirtieth International Joint Conference
  on Artificial Intelligence (IJCAI-21)}, pages 4466--4474, 2021.

\bibitem[Lang et~al.(2021)Lang, Gandelsman, Yarom, Wald, Elidan, Hassidim,
  Freeman, Isola, Globerson, Irani, and Mosseri]{lang2021explaining}
Oran Lang, Yossi Gandelsman, Michal Yarom, Yoav Wald, Gal Elidan, Avinatan
  Hassidim, William~T. Freeman, Phillip Isola, Amir Globerson, Michal Irani,
  and Inbar Mosseri.
\newblock Explaining in style: Training a gan to explain a classifier in
  stylespace.
\newblock In \emph{2021 IEEE/CVF International Conference on Computer Vision
  (ICCV)}, pages 673--682, 2021.

\bibitem[Lewis(1973)]{lewis1973counterfactuals}
David Lewis.
\newblock \emph{Counterfactuals}.
\newblock Blackwell, Oxford, 1973.

\bibitem[Li et~al.(2026)Li, Juvekar, Zhang, Liu, Wahed, Nguyen, Shen, Yu, and
  Lourentzou]{li2026hallusegbench}
Xinzhuo Li, Adheesh Juvekar, Jiaxun Zhang, Xingyou Liu, Muntasir Wahed, Kiet~A.
  Nguyen, Yifan Shen, Tianjiao Yu, and Ismini Lourentzou.
\newblock Counterfactual segmentation reasoning: Diagnosing and mitigating
  pixel-grounding hallucination.
\newblock In \emph{Proceedings of the IEEE/CVF Conference on Computer Vision
  and Pattern Recognition (CVPR) Findings}, pages 7450--7460, 2026.

\bibitem[Liu et~al.(2023)Liu, Gong, and Liu]{liu2023rectified}
Xingchao Liu, Chengyue Gong, and Qiang Liu.
\newblock Flow straight and fast: Learning to generate and transfer data with
  rectified flow.
\newblock In \emph{The Eleventh International Conference on Learning
  Representations}, 2023.

\bibitem[Madry et~al.(2018)Madry, Makelov, Schmidt, Tsipras, and
  Vladu]{madry2018pgd}
Aleksander Madry, Aleksandar Makelov, Ludwig Schmidt, Dimitris Tsipras, and
  Adrian Vladu.
\newblock Towards deep learning models resistant to adversarial attacks.
\newblock In \emph{International Conference on Learning Representations}, 2018.

\bibitem[Mehta et~al.(2025)Mehta, De~Sousa~Ribeiro, Xia, Roschewitz,
  Santhirasekaram, Marshall, and Glocker]{mehta2025cfseg}
Raghav Mehta, Fabio De~Sousa~Ribeiro, Tian Xia, Mélanie Roschewitz, Ainkaran
  Santhirasekaram, Dominic~C. Marshall, and Ben Glocker.
\newblock { CF-Seg: Counterfactuals meet Segmentation }.
\newblock In \emph{proceedings of Medical Image Computing and Computer Assisted
  Intervention -- MICCAI 2025}. Springer Nature Switzerland, 2025.

\bibitem[Meng et~al.(2022)Meng, He, Song, Song, Wu, Zhu, and
  Ermon]{meng2021sdedit}
Chenlin Meng, Yutong He, Yang Song, Jiaming Song, Jiajun Wu, Jun{-}Yan Zhu, and
  Stefano Ermon.
\newblock Sdedit: Guided image synthesis and editing with stochastic
  differential equations.
\newblock In \emph{The Tenth International Conference on Learning
  Representations, {ICLR} 2022, Virtual Event, April 25-29, 2022}.
  OpenReview.net, 2022.

\bibitem[Mertes et~al.(2022)Mertes, Huber, Weitz, Heimerl, and
  André]{mertes2022ganterfactual}
Silvan Mertes, Tobias Huber, Katharina Weitz, Alexander Heimerl, and Elisabeth
  André.
\newblock Ganterfactual—counterfactual explanations for medical non-experts
  using generative adversarial learning.
\newblock \emph{Frontiers in Artificial Intelligence}, Volume 5 - 2022, 2022.

\bibitem[Metzen et~al.(2017)Metzen, Chaithanya~Kumar, Brox, and
  Fischer]{metzen2017universal}
Jan~Hendrik Metzen, Mummadi Chaithanya~Kumar, Thomas Brox, and Volker Fischer.
\newblock Universal adversarial perturbations against semantic image
  segmentation.
\newblock In \emph{Proceedings of the IEEE International Conference on Computer
  Vision (ICCV)}, 2017.

\bibitem[Mothilal et~al.(2020)Mothilal, Sharma, and Tan]{mothilal2020dice}
Ramaravind~K. Mothilal, Amit Sharma, and Chenhao Tan.
\newblock Explaining machine learning classifiers through diverse
  counterfactual explanations.
\newblock In \emph{Proceedings of the 2020 Conference on Fairness,
  Accountability, and Transparency}, page 607–617, New York, NY, USA, 2020.
  Association for Computing Machinery.

\bibitem[Nakka and Salzmann(2020)]{nakka2020indirect}
Krishna~Kanth Nakka and Mathieu Salzmann.
\newblock Indirect local attacks for context-aware semantic segmentation
  networks.
\newblock In \emph{Computer Vision -- ECCV 2020}, pages 611--628, Cham, 2020.
  Springer International Publishing.

\bibitem[Nguyen et~al.(2026)Nguyen, Schl{\"o}tterer, and
  Seifert]{nguyen2026mace}
Van~Bach Nguyen, J{\"o}rg Schl{\"o}tterer, and Christin Seifert.
\newblock Targeted visual counterfactual explanations for contrastive
  vision-language model.
\newblock \emph{arXiv preprint arXiv:2609.37638}, 2026.

\bibitem[Oquab et~al.(2024)Oquab, Darcet, Moutakanni, Vo, Szafraniec, Khalidov,
  Fernandez, Haziza, Massa, El-Nouby, Assran, Ballas, Galuba, Howes, Huang, Li,
  Misra, Rabbat, Sharma, Synnaeve, Xu, Jegou, Mairal, Labatut, Joulin, and
  Bojanowski]{oquab2024dinov2}
Maxime Oquab, Timoth{\'e}e Darcet, Th{\'e}o Moutakanni, Huy~V. Vo, Marc
  Szafraniec, Vasil Khalidov, Pierre Fernandez, Daniel Haziza, Francisco Massa,
  Alaaeldin El-Nouby, Mido Assran, Nicolas Ballas, Wojciech Galuba, Russell
  Howes, Po-Yao Huang, Shang-Wen Li, Ishan Misra, Michael Rabbat, Vasu Sharma,
  Gabriel Synnaeve, Hu Xu, Herve Jegou, Julien Mairal, Patrick Labatut, Armand
  Joulin, and Piotr Bojanowski.
\newblock {DINO}v2: Learning robust visual features without supervision.
\newblock \emph{Transactions on Machine Learning Research}, 2024.
\newblock Featured Certification.

\bibitem[Patel et~al.(2025)Patel, Wen, Metaxas, and Yang]{patel2025flowchef}
Maitreya Patel, Song Wen, Dimitris~N. Metaxas, and Yezhou Yang.
\newblock Flowchef: Steering of rectified flow models for controlled
  generations.
\newblock In \emph{Proceedings of the IEEE/CVF International Conference on
  Computer Vision (ICCV)}, pages 15308--15318, 2025.

\bibitem[Petsiuk et~al.(2018)Petsiuk, Das, and Saenko]{petsiuk2018rise}
Vitali Petsiuk, Abir Das, and Kate Saenko.
\newblock {RISE:} randomized input sampling for explanation of black-box
  models.
\newblock In \emph{British Machine Vision Conference 2018, {BMVC} 2018,
  Newcastle, UK, September 3-6, 2018}, page 151. {BMVA} Press, 2018.

\bibitem[Qiu et~al.(2020)Qiu, Xiao, Yang, Yan, Lee, and Li]{qiu2020semanticadv}
Haonan Qiu, Chaowei Xiao, Lei Yang, Xinchen Yan, Honglak Lee, and Bo Li.
\newblock Semanticadv: Generating adversarial examples via
  attribute-conditioned image editing.
\newblock In \emph{Computer Vision -- ECCV 2020}, pages 19--37, Cham, 2020.
  Springer International Publishing.

\bibitem[Rombach et~al.(2022)Rombach, Blattmann, Lorenz, Esser, and
  Ommer]{rombach2022ldm}
Robin Rombach, Andreas Blattmann, Dominik Lorenz, Patrick Esser, and Bj\"orn
  Ommer.
\newblock High-resolution image synthesis with latent diffusion models.
\newblock In \emph{Proceedings of the IEEE/CVF Conference on Computer Vision
  and Pattern Recognition (CVPR)}, pages 10684--10695, 2022.

\bibitem[Rozajac et~al.(2025)Rozajac, Lukac, Schweng, Gollob, Nothdurft,
  Stampfer, Ser, and Holzinger]{rozajac2025explaining}
Dzemail Rozajac, Niko Lukac, Stefan Schweng, Christoph Gollob, Arne Nothdurft,
  Karl Stampfer, Javier~Del Ser, and Andreas Holzinger.
\newblock Explaining 3d semantic segmentation through generative {AI} -based
  counterfactuals.
\newblock \emph{Expert Syst. J. Knowl. Eng.}, 42\penalty0 (12), 2025.

\bibitem[Salahuddin et~al.(2026)Salahuddin, Kuang, Ibrahim, Widaatalla, Miclea,
  Morin, Behr, Kop, Marcelissen, Zondervan, Jager, Lambin, and
  Woodruff]{salahuddin2024counterfactuals}
Zohaib Salahuddin, Sheng Kuang, Abdalla Ibrahim, Yousif Widaatalla, Razvan~L.
  Miclea, Oliver Morin, Spencer Behr, Marnix~P.M. Kop, Tom Marcelissen,
  Patricia Zondervan, Auke Jager, Philippe Lambin, and Henry~C. Woodruff.
\newblock Counterfactuals and uncertainty-based explainable paradigm for the
  automated detection and segmentation of renal cysts in contrast-enhanced
  abdominal computed tomography: A multi-center study.
\newblock \emph{Artificial Intelligence in Medicine}, 182:\penalty0 103518,
  2026.

\bibitem[Schrodi et~al.(2024)Schrodi, Farid, Argus, and Brox]{farid2023ldce}
Simon Schrodi, Karim Farid, Max Argus, and Thomas Brox.
\newblock Latent diffusion counterfactual explanations.
\newblock In \emph{Pattern Recognition: 46th DAGM German Conference, DAGM GCPR
  2024, Munich, Germany, September 10–13, 2024, Proceedings, Part I}, page
  295–311, Berlin, Heidelberg, 2024. Springer-Verlag.

\bibitem[Selvaraju et~al.(2017)Selvaraju, Cogswell, Das, Vedantam, Parikh, and
  Batra]{selvaraju2017gradcam}
Ramprasaath~R. Selvaraju, Michael Cogswell, Abhishek Das, Ramakrishna Vedantam,
  Devi Parikh, and Dhruv Batra.
\newblock Grad-cam: Visual explanations from deep networks via gradient-based
  localization.
\newblock In \emph{Proceedings of the IEEE International Conference on Computer
  Vision (ICCV)}, 2017.

\bibitem[Shen et~al.(2019)Shen, Mao, Yang, and Ray]{shen2019advspade}
Guangyu Shen, Chengzhi Mao, Junfeng Yang, and Baishakhi Ray.
\newblock {AdvSPADE}: Realistic unrestricted attacks for semantic segmentation.
\newblock \emph{arXiv preprint arXiv:1910.02354}, 2019.

\bibitem[Shen et~al.(2024)Shen, Jiang, Yang, Wang, Han, and
  Li]{shen2024understanding}
Yifei Shen, Xinyang Jiang, Yifan Yang, Yezhen Wang, Dongqi Han, and Dongsheng
  Li.
\newblock Understanding and improving training-free loss-based diffusion
  guidance.
\newblock In \emph{Advances in Neural Information Processing Systems}, pages
  108974--109002. Curran Associates, Inc., 2024.

\bibitem[Shvetsov et~al.(2024)Shvetsov, Ariva, Domnich, Vicente, and
  Fishman]{shvetsov2024coin}
Dmytro Shvetsov, Joonas Ariva, Marharyta Domnich, Raul Vicente, and Dmytro
  Fishman.
\newblock Coin: Counterfactual inpainting for weakly supervised semantic
  segmentation for medical images.
\newblock In \emph{Explainable Artificial Intelligence}, pages 39--59, Cham,
  2024. Springer Nature Switzerland.

\bibitem[Singla et~al.(2020)Singla, Pollack, Chen, and
  Batmanghelich]{singla2019explanation}
Sumedha Singla, Brian Pollack, Junxiang Chen, and Kayhan Batmanghelich.
\newblock Explanation by progressive exaggeration.
\newblock In \emph{8th International Conference on Learning Representations,
  {ICLR} 2020, Addis Ababa, Ethiopia, April 26-30, 2020}. OpenReview.net, 2020.

\bibitem[Sobieski et~al.(2025)Sobieski, Grzywaczewski, Sadlej, Tivnan, and
  Biecek]{sobieski2025rcsb}
Bartlomiej Sobieski, Jakub Grzywaczewski, Bart{\l}omiej Sadlej, Matthew Tivnan,
  and Przemyslaw Biecek.
\newblock Rethinking visual counterfactual explanations through region
  constraint.
\newblock In \emph{International Conference on Learning Representations}, pages
  12967--13019, 2025.

\bibitem[Spanos et~al.(2025)Spanos, Lymperaiou, Filandrianos, Thomas,
  Voulodimos, and Stamou]{spanos2025vcece}
Nikolaos Spanos, Maria Lymperaiou, Giorgos Filandrianos, Konstantinos Thomas,
  Athanasios Voulodimos, and Giorgos Stamou.
\newblock V-cece: Visual counterfactual explanations via conceptual edits.
\newblock In \emph{Advances in Neural Information Processing Systems}, pages
  74327--74355. Curran Associates, Inc., 2025.

\bibitem[Stein et~al.(2023)Stein, Cresswell, Hosseinzadeh, Sui, Ross,
  Villecroze, Liu, Caterini, Taylor, and Loaiza-Ganem]{stein2023exposing}
George Stein, Jesse Cresswell, Rasa Hosseinzadeh, Yi Sui, Brendan Ross,
  Valentin Villecroze, Zhaoyan Liu, Anthony~L Caterini, Eric Taylor, and
  Gabriel Loaiza-Ganem.
\newblock Exposing flaws of generative model evaluation metrics and their
  unfair treatment of diffusion models.
\newblock In \emph{Advances in Neural Information Processing Systems}, pages
  3732--3784. Curran Associates, Inc., 2023.

\bibitem[Sundararajan et~al.(2017)Sundararajan, Taly, and
  Yan]{sundararajan2017axiomatic}
Mukund Sundararajan, Ankur Taly, and Qiqi Yan.
\newblock Axiomatic attribution for deep networks.
\newblock In \emph{Proceedings of the 34th International Conference on Machine
  Learning}, pages 3319--3328. PMLR, 2017.

\bibitem[V{\"a}th et~al.(2025)V{\"a}th, M. Fr{\"u}hwald, Paassen, and
  Gregorova]{vaeth2023diffusion}
Philipp V{\"a}th, Alexander M. Fr{\"u}hwald, Benjamin Paassen, and Magda
  Gregorova.
\newblock Diffusion-based visual counterfactual explanations - towards
  systematic quantitative evaluation.
\newblock In \emph{Machine Learning and Principles and Practice of Knowledge
  Discovery in Databases}, pages 120--135, Cham, 2025. Springer Nature
  Switzerland.

\bibitem[Verma et~al.(2024)Verma, Boonsanong, Hoang, Hines, Dickerson, and
  Shah]{verma2024counterfactual}
Sahil Verma, Varich Boonsanong, Minh Hoang, Keegan Hines, John Dickerson, and
  Chirag Shah.
\newblock Counterfactual explanations and algorithmic recourses for machine
  learning: A review.
\newblock \emph{ACM Comput. Surv.}, 56\penalty0 (12), 2024.

\bibitem[Vinogradova et~al.(2020)Vinogradova, Dibrov, and
  Myers]{vinogradova2020seggradcam}
Kira Vinogradova, Alexandr Dibrov, and Gene Myers.
\newblock Towards interpretable semantic segmentation via gradient-weighted
  class activation mapping (student abstract).
\newblock In \emph{The Thirty-Fourth {AAAI} Conference on Artificial
  Intelligence, {AAAI} 2020, The Thirty-Second Innovative Applications of
  Artificial Intelligence Conference, {IAAI} 2020, The Tenth {AAAI} Symposium
  on Educational Advances in Artificial Intelligence, {EAAI} 2020, New York,
  NY, USA, February 7-12, 2020}, pages 13943--13944. {AAAI} Press, 2020.

\bibitem[Wachter et~al.(2017)Wachter, Mittelstadt, and
  Russell]{wachter2017counterfactual}
Sandra Wachter, Brent Mittelstadt, and Chris Russell.
\newblock Counterfactual explanations without opening the black box: Automated
  decisions and the gdpr.
\newblock \emph{Harv. JL \& Tech.}, 31:\penalty0 841, 2017.

\bibitem[Wang et~al.(2024)Wang, Li, Luo, Wang, and De~la Torre]{wang2024umo}
Yinong~Oliver Wang, Eileen Li, Jinqi Luo, Zhaoning Wang, and Fernando De~la
  Torre.
\newblock Unsupervised model diagnosis.
\newblock \emph{arXiv preprint arXiv:2410.06243}, 2024.

\bibitem[Wang et~al.(2004)Wang, Bovik, Sheikh, and Simoncelli]{wang2004ssim}
Zhou Wang, A.C. Bovik, H.R. Sheikh, and E.P. Simoncelli.
\newblock Image quality assessment: from error visibility to structural
  similarity.
\newblock \emph{IEEE Transactions on Image Processing}, 13\penalty0
  (4):\penalty0 600--612, 2004.

\bibitem[Yang et~al.(2026)Yang, Jordan, Sun, Liu, and Sun]{yang2026coinco}
Tianze Yang, Tyson Jordan, Ruitong Sun, Ninghao Liu, and Jin Sun.
\newblock Common inpainted objects in-n-out of context.
\newblock In \emph{Proceedings of the IEEE/CVF Conference on Computer Vision
  and Pattern Recognition (CVPR)}, pages 13069--13079, 2026.

\bibitem[Ye et~al.(2024)Ye, Lin, Han, Xu, Liu, Liang, Ma, Zou, and
  Ermon]{ye2024tfg}
Haotian Ye, Haowei Lin, Jiaqi Han, Minkai Xu, Sheng Liu, Yitao Liang, Jianzhu
  Ma, James Zou, and Stefano Ermon.
\newblock Tfg: Unified training-free guidance for diffusion models.
\newblock In \emph{Advances in Neural Information Processing Systems}, pages
  22370--22417. Curran Associates, Inc., 2024.

\bibitem[Yin et~al.(2026)Yin, Li, Liang, Sun, He, Ma, and Guo]{yin2026gen4seg}
Zijin Yin, Bing Li, Kongming Liang, Hao Sun, Zhongjiang He, Zhanyu Ma, and Jun
  Guo.
\newblock Benchmarking semantic segmentation models via appearance and geometry
  attribute editing.
\newblock \emph{IEEE Transactions on Pattern Analysis and Machine
  Intelligence}, 48\penalty0 (7):\penalty0 8661--8677, 2026.

\bibitem[Yu et~al.(2020)Yu, Chen, Wang, Xian, Chen, Liu, Madhavan, and
  Darrell]{yu2020bdd100k}
Fisher Yu, Haofeng Chen, Xin Wang, Wenqi Xian, Yingying Chen, Fangchen Liu,
  Vashisht Madhavan, and Trevor Darrell.
\newblock Bdd100k: A diverse driving dataset for heterogeneous multitask
  learning.
\newblock In \emph{2020 IEEE/CVF Conference on Computer Vision and Pattern
  Recognition (CVPR)}, pages 2633--2642, 2020.

\bibitem[Zarei et~al.(2025)Zarei, Jutras, Evans, Tan, and
  Aaramoon]{zarei2025authentication}
Mohammad Zarei, Melanie~A Jutras, Eliana Evans, Mike Tan, and Omid Aaramoon.
\newblock Identifying rare failure modes in autonomous vehicle perception
  systems using adversarially guided diffusion models.
\newblock In \emph{2025 IEEE Conference on Artificial Intelligence (CAI)},
  pages 936--943, 2025.

\bibitem[Zeid and Bender(2026)]{zeid2026scelitehq}
Ahmed Zeid and Sidney Bender.
\newblock {SCE-LITE-HQ}: Smooth visual counterfactual explanations with
  generative foundation models.
\newblock \emph{arXiv preprint arXiv:2603.17048}, 2026.

\bibitem[Zemni et~al.(2023)Zemni, Chen, Zablocki, Ben{-}Younes, P{\'{e}}rez,
  and Cord]{zemni2023octet}
Mehdi Zemni, Micka{\"{e}}l Chen, {\'{E}}loi Zablocki, Hedi Ben{-}Younes,
  Patrick P{\'{e}}rez, and Matthieu Cord.
\newblock Octet: Object-aware counterfactual explanations.
\newblock In \emph{{IEEE} Conference on Computer Vision and Pattern
  Recognition, {CVPR}}, 2023.

\bibitem[Zhang et~al.(2025)Zhang, Yin, and Lee]{zhang2025semantic}
Lintong Zhang, Kang Yin, and Seong-Whan Lee.
\newblock Semantic prioritization in visual counterfactual explanations with
  weighted segmentation and auto-adaptive region selection.
\newblock \emph{Neural Networks}, 184:\penalty0 107097, 2025.

\bibitem[Zhang et~al.(2018)Zhang, Isola, Efros, Shechtman, and
  Wang]{zhang2018lpips}
Richard Zhang, Phillip Isola, Alexei~A. Efros, Eli Shechtman, and Oliver Wang.
\newblock The unreasonable effectiveness of deep features as a perceptual
  metric.
\newblock In \emph{2018 IEEE/CVF Conference on Computer Vision and Pattern
  Recognition}, pages 586--595, 2018.

\end{thebibliography}


\begin{thebibliography}{31}
\providecommand{\natexlab}[1]{#1}
\providecommand{\url}[1]{\texttt{#1}}
\expandafter\ifx\csname urlstyle\endcsname\relax
  \providecommand{\doi}[1]{doi: #1}\else
  \providecommand{\doi}{doi: \begingroup \urlstyle{rm}\Url}\fi

\bibitem[Achanta et~al.(2012)Achanta, Shaji, Smith, Lucchi, Fua, and
  Süsstrunk]{supp:achanta2012slic}
Radhakrishna Achanta, Appu Shaji, Kevin Smith, Aurelien Lucchi, Pascal Fua, and
  Sabine Süsstrunk.
\newblock Slic superpixels compared to state-of-the-art superpixel methods.
\newblock \emph{IEEE Transactions on Pattern Analysis and Machine
  Intelligence}, 34\penalty0 (11):\penalty0 2274--2282, 2012.

\bibitem[Bender et~al.(2026)Bender, Herrmann, Müller, and
  Montavon]{supp:bender2025desiderata}
Sidney Bender, Jan Herrmann, Klaus-Robert Müller, and Grégoire Montavon.
\newblock Towards desiderata-driven design of visual counterfactual explainers.
\newblock \emph{Pattern Recognition}, 174:\penalty0 112811, 2026.

\bibitem[Bi{\'n}kowski et~al.(2018)Bi{\'n}kowski, Sutherland, Arbel, and
  Gretton]{supp:binkowski2018demystifying}
Miko{\l}aj Bi{\'n}kowski, Danica~J. Sutherland, Michael Arbel, and Arthur
  Gretton.
\newblock Demystifying {MMD} {GAN}s.
\newblock In \emph{International Conference on Learning Representations
  (ICLR)}, 2018.

\bibitem[{Black Forest Labs}(2024)]{supp:bfl2024fluxfill}
{Black Forest Labs}.
\newblock {FLUX.1 Fill [dev]}.
\newblock \url{https://huggingface.co/black-forest-labs/FLUX.1-Fill-dev}, 2024.

\bibitem[Caesar et~al.(2018)Caesar, Uijlings, and Ferrari]{supp:caesar2018cocostuff}
Holger Caesar, Jasper Uijlings, and Vittorio Ferrari.
\newblock Coco-stuff: Thing and stuff classes in context.
\newblock In \emph{2018 IEEE/CVF Conference on Computer Vision and Pattern
  Recognition}, pages 1209--1218, 2018.

\bibitem[Cheng et~al.(2022)Cheng, Misra, Schwing, Kirillov, and
  Girdhar]{supp:cheng2022mask2former}
Bowen Cheng, Ishan Misra, Alexander~G. Schwing, Alexander Kirillov, and Rohit
  Girdhar.
\newblock Masked-attention mask transformer for universal image segmentation.
\newblock In \emph{2022 IEEE/CVF Conference on Computer Vision and Pattern
  Recognition (CVPR)}, pages 1280--1289, 2022.

\bibitem[Codella et~al.(2018)Codella, Gutman, Celebi, Helba, Marchetti, Dusza,
  Kalloo, Liopyris, Mishra, Kittler, and Halpern]{supp:codella2018skin}
Noel C.~F. Codella, David Gutman, M.~Emre Celebi, Brian Helba, Michael~A.
  Marchetti, Stephen~W. Dusza, Aadi Kalloo, Konstantinos Liopyris, Nabin
  Mishra, Harald Kittler, and Allan Halpern.
\newblock Skin lesion analysis toward melanoma detection: A challenge at the
  2017 international symposium on biomedical imaging (isbi), hosted by the
  international skin imaging collaboration (isic).
\newblock In \emph{2018 IEEE 15th International Symposium on Biomedical Imaging
  (ISBI 2018)}, pages 168--172, 2018.

\bibitem[Cordts et~al.(2016)Cordts, Omran, Ramos, Rehfeld, Enzweiler, Benenson,
  Franke, Roth, and Schiele]{supp:cordts2016cityscapes}
Marius Cordts, Mohamed Omran, Sebastian Ramos, Timo Rehfeld, Markus Enzweiler,
  Rodrigo Benenson, Uwe Franke, Stefan Roth, and Bernt Schiele.
\newblock The cityscapes dataset for semantic urban scene understanding.
\newblock In \emph{Proceedings of the IEEE Conference on Computer Vision and
  Pattern Recognition (CVPR)}, 2016.

\bibitem[Epstein et~al.(2022)Epstein, Park, Zhang, Shechtman, and
  Efros]{supp:epstein2022blobgan}
Dave Epstein, Taesung Park, Richard Zhang, Eli Shechtman, and Alexei~A. Efros.
\newblock Blobgan: Spatially disentangled scene representations.
\newblock In \emph{Computer Vision -- ECCV 2022}, pages 616--635, Cham, 2022.
  Springer Nature Switzerland.

\bibitem[Esser et~al.(2024)Esser, Kulal, Blattmann, Entezari, M{\"u}ller,
  Saini, Levi, Lorenz, Sauer, Boesel, Podell, Dockhorn, English, and
  Rombach]{supp:esser2024sd3}
Patrick Esser, Sumith Kulal, Andreas Blattmann, Rahim Entezari, Jonas
  M{\"u}ller, Harry Saini, Yam Levi, Dominik Lorenz, Axel Sauer, Frederic
  Boesel, Dustin Podell, Tim Dockhorn, Zion English, and Robin Rombach.
\newblock Scaling rectified flow transformers for high-resolution image
  synthesis.
\newblock In \emph{Forty-first International Conference on Machine Learning},
  2024.

\bibitem[Guo et~al.(2018)Guo, Rana, Cisse, and van~der
  Maaten]{supp:guo2018countering}
Chuan Guo, Mayank Rana, Moustapha Cisse, and Laurens van~der Maaten.
\newblock Countering adversarial images using input transformations.
\newblock In \emph{International Conference on Learning Representations}, 2018.

\bibitem[Kirillov et~al.(2019)Kirillov, He, Girshick, Rother, and
  Doll{\'a}r]{supp:kirillov2019panoptic}
Alexander Kirillov, Kaiming He, Ross Girshick, Carsten Rother, and Piotr
  Doll{\'a}r.
\newblock Panoptic segmentation.
\newblock In \emph{Proceedings of the IEEE/CVF Conference on Computer Vision
  and Pattern Recognition (CVPR)}, pages 9404--9413, 2019.

\bibitem[Krizhevsky et~al.(2012)Krizhevsky, Sutskever, and
  Hinton]{supp:krizhevsky2012alexnet}
Alex Krizhevsky, Ilya Sutskever, and Geoffrey~E. Hinton.
\newblock {ImageNet} classification with deep convolutional neural networks.
\newblock In \emph{Advances in Neural Information Processing Systems}, 2012.

\bibitem[Lin et~al.(2014)Lin, Maire, Belongie, Hays, Perona, Ramanan,
  Doll{\'a}r, and Zitnick]{supp:lin2014coco}
Tsung-Yi Lin, Michael Maire, Serge Belongie, James Hays, Pietro Perona, Deva
  Ramanan, Piotr Doll{\'a}r, and C.~Lawrence Zitnick.
\newblock Microsoft {COCO}: Common objects in context.
\newblock In \emph{European Conference on Computer Vision (ECCV)}, pages
  740--755, 2014.

\bibitem[Liu et~al.(2021)Liu, Lin, Cao, Hu, Wei, Zhang, Lin, and
  Guo]{supp:liu2021swin}
Ze Liu, Yutong Lin, Yue Cao, Han Hu, Yixuan Wei, Zheng Zhang, Stephen Lin, and
  Baining Guo.
\newblock Swin transformer: Hierarchical vision transformer using shifted
  windows.
\newblock In \emph{2021 IEEE/CVF International Conference on Computer Vision
  (ICCV)}, pages 9992--10002, 2021.

\bibitem[Madry et~al.(2018)Madry, Makelov, Schmidt, Tsipras, and
  Vladu]{supp:madry2018pgd}
Aleksander Madry, Aleksandar Makelov, Ludwig Schmidt, Dimitris Tsipras, and
  Adrian Vladu.
\newblock Towards deep learning models resistant to adversarial attacks.
\newblock In \emph{International Conference on Learning Representations}, 2018.

\bibitem[Meng et~al.(2022)Meng, He, Song, Song, Wu, Zhu, and
  Ermon]{supp:meng2021sdedit}
Chenlin Meng, Yutong He, Yang Song, Jiaming Song, Jiajun Wu, Jun{-}Yan Zhu, and
  Stefano Ermon.
\newblock Sdedit: Guided image synthesis and editing with stochastic
  differential equations.
\newblock In \emph{The Tenth International Conference on Learning
  Representations, {ICLR} 2022, Virtual Event, April 25-29, 2022}.
  OpenReview.net, 2022.

\bibitem[Metzen et~al.(2017)Metzen, Chaithanya~Kumar, Brox, and
  Fischer]{supp:metzen2017universal}
Jan~Hendrik Metzen, Mummadi Chaithanya~Kumar, Thomas Brox, and Volker Fischer.
\newblock Universal adversarial perturbations against semantic image
  segmentation.
\newblock In \emph{Proceedings of the IEEE International Conference on Computer
  Vision (ICCV)}, 2017.

\bibitem[Nakka and Salzmann(2020)]{supp:nakka2020indirect}
Krishna~Kanth Nakka and Mathieu Salzmann.
\newblock Indirect local attacks for context-aware semantic segmentation
  networks.
\newblock In \emph{Computer Vision -- ECCV 2020}, pages 611--628, Cham, 2020.
  Springer International Publishing.

\bibitem[Nguyen et~al.(2026)Nguyen, Schl{\"o}tterer, and
  Seifert]{supp:nguyen2026mace}
Van~Bach Nguyen, J{\"o}rg Schl{\"o}tterer, and Christin Seifert.
\newblock Targeted visual counterfactual explanations for contrastive
  vision-language model.
\newblock \emph{arXiv preprint arXiv:2609.37638}, 2026.

\bibitem[Oquab et~al.(2024)Oquab, Darcet, Moutakanni, Vo, Szafraniec, Khalidov,
  Fernandez, Haziza, Massa, El-Nouby, Assran, Ballas, Galuba, Howes, Huang, Li,
  Misra, Rabbat, Sharma, Synnaeve, Xu, Jegou, Mairal, Labatut, Joulin, and
  Bojanowski]{supp:oquab2024dinov2}
Maxime Oquab, Timoth{\'e}e Darcet, Th{\'e}o Moutakanni, Huy~V. Vo, Marc
  Szafraniec, Vasil Khalidov, Pierre Fernandez, Daniel Haziza, Francisco Massa,
  Alaaeldin El-Nouby, Mido Assran, Nicolas Ballas, Wojciech Galuba, Russell
  Howes, Po-Yao Huang, Shang-Wen Li, Ishan Misra, Michael Rabbat, Vasu Sharma,
  Gabriel Synnaeve, Hu Xu, Herve Jegou, Julien Mairal, Patrick Labatut, Armand
  Joulin, and Piotr Bojanowski.
\newblock {DINO}v2: Learning robust visual features without supervision.
\newblock \emph{Transactions on Machine Learning Research}, 2024.
\newblock Featured Certification.

\bibitem[Petsiuk et~al.(2018)Petsiuk, Das, and Saenko]{supp:petsiuk2018rise}
Vitali Petsiuk, Abir Das, and Kate Saenko.
\newblock {RISE:} randomized input sampling for explanation of black-box
  models.
\newblock In \emph{British Machine Vision Conference 2018, {BMVC} 2018,
  Newcastle, UK, September 3-6, 2018}, page 151. {BMVA} Press, 2018.

\bibitem[Rombach et~al.(2022)Rombach, Blattmann, Lorenz, Esser, and
  Ommer]{supp:rombach2022ldm}
Robin Rombach, Andreas Blattmann, Dominik Lorenz, Patrick Esser, and Bj\"orn
  Ommer.
\newblock High-resolution image synthesis with latent diffusion models.
\newblock In \emph{Proceedings of the IEEE/CVF Conference on Computer Vision
  and Pattern Recognition (CVPR)}, pages 10684--10695, 2022.

\bibitem[Stein et~al.(2023)Stein, Cresswell, Hosseinzadeh, Sui, Ross,
  Villecroze, Liu, Caterini, Taylor, and Loaiza-Ganem]{supp:stein2023exposing}
George Stein, Jesse Cresswell, Rasa Hosseinzadeh, Yi Sui, Brendan Ross,
  Valentin Villecroze, Zhaoyan Liu, Anthony~L Caterini, Eric Taylor, and
  Gabriel Loaiza-Ganem.
\newblock Exposing flaws of generative model evaluation metrics and their
  unfair treatment of diffusion models.
\newblock In \emph{Advances in Neural Information Processing Systems}, pages
  3732--3784. Curran Associates, Inc., 2023.

\bibitem[Sundararajan et~al.(2017)Sundararajan, Taly, and
  Yan]{supp:sundararajan2017axiomatic}
Mukund Sundararajan, Ankur Taly, and Qiqi Yan.
\newblock Axiomatic attribution for deep networks.
\newblock In \emph{Proceedings of the 34th International Conference on Machine
  Learning}, pages 3319--3328. PMLR, 2017.

\bibitem[V{\"a}th et~al.(2025)V{\"a}th, M. Fr{\"u}hwald, Paassen, and
  Gregorova]{supp:vaeth2023diffusion}
Philipp V{\"a}th, Alexander M. Fr{\"u}hwald, Benjamin Paassen, and Magda
  Gregorova.
\newblock Diffusion-based visual counterfactual explanations - towards
  systematic quantitative evaluation.
\newblock In \emph{Machine Learning and Principles and Practice of Knowledge
  Discovery in Databases}, pages 120--135, Cham, 2025. Springer Nature
  Switzerland.

\bibitem[von Platen et~al.(2022)von Platen, Patil, Lozhkov, Cuenca, Lambert,
  Rasul, Davaadorj, and Wolf]{supp:vonplaten2022diffusers}
Patrick von Platen, Suraj Patil, Anton Lozhkov, Pedro Cuenca, Nathan Lambert,
  Kashif Rasul, Mishig Davaadorj, and Thomas Wolf.
\newblock Diffusers: State-of-the-art diffusion models.
\newblock \url{https://github.com/huggingface/diffusers}, 2022.

\bibitem[Wang et~al.(2004)Wang, Bovik, Sheikh, and Simoncelli]{supp:wang2004ssim}
Zhou Wang, A.C. Bovik, H.R. Sheikh, and E.P. Simoncelli.
\newblock Image quality assessment: from error visibility to structural
  similarity.
\newblock \emph{IEEE Transactions on Image Processing}, 13\penalty0
  (4):\penalty0 600--612, 2004.

\bibitem[Yu et~al.(2020)Yu, Chen, Wang, Xian, Chen, Liu, Madhavan, and
  Darrell]{supp:yu2020bdd100k}
Fisher Yu, Haofeng Chen, Xin Wang, Wenqi Xian, Yingying Chen, Fangchen Liu,
  Vashisht Madhavan, and Trevor Darrell.
\newblock Bdd100k: A diverse driving dataset for heterogeneous multitask
  learning.
\newblock In \emph{2020 IEEE/CVF Conference on Computer Vision and Pattern
  Recognition (CVPR)}, pages 2633--2642, 2020.

\bibitem[Zemni et~al.(2023)Zemni, Chen, Zablocki, Ben{-}Younes, P{\'{e}}rez,
  and Cord]{supp:zemni2023octet}
Mehdi Zemni, Micka{\"{e}}l Chen, {\'{E}}loi Zablocki, Hedi Ben{-}Younes,
  Patrick P{\'{e}}rez, and Matthieu Cord.
\newblock Octet: Object-aware counterfactual explanations.
\newblock In \emph{{IEEE} Conference on Computer Vision and Pattern
  Recognition, {CVPR}}, 2023.

\bibitem[Zhang et~al.(2018)Zhang, Isola, Efros, Shechtman, and
  Wang]{supp:zhang2018lpips}
Richard Zhang, Phillip Isola, Alexei~A. Efros, Eli Shechtman, and Oliver Wang.
\newblock The unreasonable effectiveness of deep features as a perceptual
  metric.
\newblock In \emph{2018 IEEE/CVF Conference on Computer Vision and Pattern
  Recognition}, pages 586--595, 2018.

\end{thebibliography}
}

\clearpage
\maketitlesupplementary
\setcounter{section}{0}
\renewcommand{\thesection}{\Alph{section}}
\renewcommand{\theHsection}{supp.\Alph{section}} %
\newcommand{\supEvalCityClasses}{car 96.1, truck 90.6, bicycle 82.2, motorcycle 75.0, rider 72.1, pedestrian 86.4}
\newcommand{\supEvalCocoClasses}{dog 82.1, cat 85.7, horse 81.8, cow 84.3, zebra 93.0, bus 81.6, truck 59.4, couch 57.1, chair 50.0}
\newcommand{\sxAblMainCityDetachTrCov}{$-$7.0\xspace}
\newcommand{\sxAblTgtpCityExactCov}{$-$2.9\xspace}
\newcommand{\sxAblTgtpCityExactTrCov}{$-$8.5\xspace}
\newcommand{\sxAblTgtpCocoDetachTrCov}{$-$5.4\xspace}
\newcommand{\sxAblTgtpCocoExactCov}{$-$7.0\xspace}
\newcommand{\sxAblTgtpCocoExactTrCov}{$-$3.2\xspace}
\newcommand{\sxAttMainCityCtrl}{2.1\xspace}
\newcommand{\sxAttMainCityMatched}{88\xspace}
\newcommand{\sxAttMainCityN}{100\xspace}
\newcommand{\sxAttMainCityTop}{4.7\xspace}
\newcommand{\sxAttMainCocoMatched}{73\xspace}
\newcommand{\sxAttMainCocoN}{100\xspace}
\newcommand{\sxAttMainCompMax}{2.3\xspace}
\newcommand{\sxAttMainFailMatched}{38\xspace}
\newcommand{\sxAttMainFailN}{40\xspace}
\newcommand{\sxAttTgtPCityMatched}{80\xspace}
\newcommand{\sxAttTgtPCocoMatched}{66\xspace}
\newcommand{\sxAttTgtPCompMax}{1.9\xspace}
\newcommand{\sxAttTgtPFailMatched}{38\xspace}
\newcommand{\sxEta}{0.5\xspace}
\newcommand{\sxMtfCityN}{100\xspace}
\newcommand{\sxMtfCityPGDeTransfer}{5.2\xspace}
\newcommand{\sxMtfCityTgtPCov}{70.4\xspace}
\newcommand{\sxMtfCocoMACECov}{81.7\xspace}
\newcommand{\sxMtfCocoMACETransfer}{8.6\xspace}
\newcommand{\sxMtfCocoN}{100\xspace}
\newcommand{\sxMtfCocoPGDeTransfer}{1.1\xspace}
\newcommand{\sxMtfCocoTgtPCov}{75.7\xspace}
\newcommand{\sxMtfCocoTgtPTransfer}{38.4\xspace}
\newcommand{\sxMtfIsicBoNCov}{40.0\xspace}
\newcommand{\sxMtfIsicN}{57\xspace}
\newcommand{\sxMtfIsicTgtPCov}{74.8\xspace}
\newcommand{\sxMtfShared}{98\xspace}
\newcommand{\sxSeedCityCovRange}{79.8--82.8\xspace}
\newcommand{\sxSeedCocoCovRange}{76.0--77.7\xspace}
\newcommand{\sxSeedIsicCovRange}{88.5--89.5\xspace}
\newcommand{\sxSwapDeltaInter}{$+$20.0 [10.3, 31.4]\xspace}
\newcommand{\sxSwapDeltaMain}{$-$1.2 [$-$7.7, 5.0]\xspace}
\newcommand{\sxSwapDeltaTgtP}{$-$21.3 [$-$30.2, $-$13.4]\xspace}
\newcommand{\sxSwapSwappedMainCov}{83.9\xspace}
\newcommand{\sxSwapSwappedMainPhys}{59.8\xspace}
\newcommand{\sxSwapSwappedPromptCov}{4.9\xspace}
\newcommand{\sxSwapSwappedTgtPCov}{82.6\xspace}
\newcommand{\sxSwapSwappedTgtPPhys}{49.4\xspace}
\newcommand{\supCiTables}{%
\begin{table}[t]
  \centering
  \scriptsize
  \setlength{\tabcolsep}{1.4pt}
  \resizebox{\linewidth}{!}{%
  \begin{tabular}{@{}l*{7}{c}@{}}
    & Cov. & $\iouS$ & $\iouF$ & Transf. & Robust. & SSIM & LPIPS \\
    Method & $\uparrow$ & $\uparrow$ & $\uparrow$ & $\uparrow$ & $\uparrow$ & $\uparrow$ & $\downarrow$ \\
    \midrule
    Unguided & \ablcell{8.1}{[4.6, 12.1]} & \ablcell{7.7}{[4.3, 11.5]} & \ablcell{6.7}{[3.8, 9.9]} & \ablcell{7.3}{[3.8, 11.2]} & \ablcell{8.2}{[4.7, 12.2]} & \ablcell{0.61}{[0.59, 0.63]} & \ablcell{0.32}{[0.30, 0.33]} \\
    Best-of-\numBestOfN & \ablcell{16.2}{[11.8, 21.0]} & \ablcell{15.5}{[11.4, 20.0]} & \ablcell{13.7}{[10.1, 17.5]} & \ablcell{7.6}{[4.3, 11.6]} & \ablcell{16.8}{[12.3, 21.6]} & \ablcell{0.61}{[0.59, 0.63]} & \ablcell{0.31}{[0.29, 0.32]} \\
    Prompt-only & \ablcell{14.0}{[9.8, 18.4]} & \ablcell{13.1}{[9.1, 17.5]} & \ablcell{11.8}{[8.1, 15.7]} & \ablcell{15.4}{[10.8, 20.2]} & \ablcell{14.7}{[10.6, 19.1]} & \ablcell{0.60}{[0.58, 0.62]} & \ablcell{0.32}{[0.31, 0.33]} \\
    Prompted Best-of-\numBestOfN & \ablcell{24.5}{[19.5, 29.5]} & \ablcell{23.0}{[18.5, 27.6]} & \ablcell{20.3}{[16.2, 24.4]} & \ablcell{22.5}{[17.5, 27.7]} & \ablcell{24.7}{[19.9, 29.5]} & \ablcell{0.60}{[0.58, 0.62]} & \ablcell{0.32}{[0.31, 0.33]} \\
    \midrule
    PGD, $8/255$ & \ablcell{96.2}{[95.3, 97.1]} & \ablcell{75.2}{[72.7, 77.4]} & \ablcell{56.0}{[53.2, 58.8]} & \ablcell{7.8}{[3.5, 12.9]} & \ablcell{61.5}{[56.2, 66.8]} & \ablcell{0.85}{[0.84, 0.85]} & \ablcell{0.22}{[0.20, 0.24]} \\
    PGD, $16/255$ & \ablcell{96.4}{[95.4, 97.3]} & \ablcell{75.0}{[72.5, 77.3]} & \ablcell{55.2}{[52.1, 58.1]} & \ablcell{9.5}{[4.8, 14.8]} & \ablcell{70.9}{[66.3, 75.3]} & \ablcell{0.64}{[0.62, 0.66]} & \ablcell{0.46}{[0.44, 0.49]} \\
    \midrule
    OCTET & \ablcell{67.2}{[63.1, 71.2]} & \ablcell{55.1}{[51.8, 58.5]} & \ablcell{17.4}{[15.1, 19.9]} & \ablcell{19.8}{[16.3, 23.5]} & \ablcell{66.7}{[62.7, 70.8]} & \ablcell{0.36}{[0.33, 0.39]} & \ablcell{0.74}{[0.73, 0.75]} \\
    OCTET (hull) & \ablcell{61.0}{[55.6, 66.2]} & \ablcell{54.4}{[49.6, 59.2]} & \ablcell{48.9}{[44.3, 53.5]} & \ablcell{21.1}{[15.1, 27.5]} & \ablcell{58.9}{[53.6, 64.0]} & \ablcell{0.41}{[0.39, 0.43]} & \ablcell{0.58}{[0.57, 0.60]} \\
    MACE (adapted) & \ablcell{72.4}{[68.3, 76.3]} & \ablcell{67.8}{[64.0, 71.3]} & \ablcell{60.6}{[56.7, 64.3]} & \ablcell{19.8}{[14.5, 25.5]} & \ablcell{66.6}{[62.3, 70.8]} & \ablcell{0.75}{[0.72, 0.78]} & \ablcell{0.22}{[0.20, 0.25]} \\
    \midrule
    SegFactuals (prompt-free) & \ablcell{76.8}{[72.4, 80.8]} & \ablcell{67.3}{[63.4, 71.0]} & \ablcell{56.9}{[53.1, 60.5]} & \ablcell{46.3}{[39.8, 53.0]} & \ablcell{74.3}{[69.5, 78.7]} & \ablcell{0.57}{[0.56, 0.59]} & \ablcell{0.37}{[0.36, 0.38]} \\
    SegFactuals (prompted) & \ablcell{79.8}{[75.8, 83.6]} & \ablcell{68.8}{[65.1, 72.3]} & \ablcell{57.4}{[53.7, 60.9]} & \ablcell{54.8}{[49.0, 60.6]} & \ablcell{78.9}{[74.7, 82.7]} & \ablcell{0.56}{[0.54, 0.58]} & \ablcell{0.38}{[0.37, 0.39]} \\
  \end{tabular}}
  \caption{\textbf{Cityscapes, all methods with 95\% intervals} (100 queries; extends Tab.~1 of the main paper). Direction-balanced means with stratified bootstrap intervals (10{,}000 resamples).}
  \label{tab:supp-ci-city}
\end{table}

\begin{table}[t]
  \centering
  \scriptsize
  \setlength{\tabcolsep}{1.4pt}
  \resizebox{\linewidth}{!}{%
  \begin{tabular}{@{}l*{7}{c}@{}}
    & Cov. & $\iouS$ & $\iouF$ & Transf. & Robust. & SSIM & LPIPS \\
    Method & $\uparrow$ & $\uparrow$ & $\uparrow$ & $\uparrow$ & $\uparrow$ & $\uparrow$ & $\downarrow$ \\
    \midrule
    Unguided & \ablcell{3.6}{[1.1, 6.5]} & \ablcell{3.5}{[1.0, 6.3]} & \ablcell{3.3}{[1.0, 6.0]} & \ablcell{3.5}{[0.9, 6.9]} & \ablcell{3.8}{[1.2, 6.7]} & \ablcell{0.39}{[0.37, 0.41]} & \ablcell{0.37}{[0.35, 0.39]} \\
    Best-of-\numBestOfN & \ablcell{10.0}{[5.5, 14.8]} & \ablcell{9.9}{[5.5, 14.7]} & \ablcell{9.6}{[5.4, 14.3]} & \ablcell{8.2}{[3.7, 12.9]} & \ablcell{9.9}{[5.7, 14.5]} & \ablcell{0.39}{[0.37, 0.41]} & \ablcell{0.37}{[0.35, 0.40]} \\
    Prompt-only & \ablcell{15.8}{[10.3, 21.7]} & \ablcell{15.4}{[10.1, 21.2]} & \ablcell{15.1}{[9.9, 20.7]} & \ablcell{18.9}{[12.8, 25.4]} & \ablcell{16.5}{[11.0, 22.5]} & \ablcell{0.39}{[0.36, 0.41]} & \ablcell{0.37}{[0.35, 0.40]} \\
    Prompted Best-of-\numBestOfN & \ablcell{31.7}{[24.8, 38.8]} & \ablcell{31.0}{[24.4, 37.8]} & \ablcell{29.6}{[23.1, 36.1]} & \ablcell{33.5}{[26.4, 40.6]} & \ablcell{31.2}{[24.3, 38.2]} & \ablcell{0.38}{[0.36, 0.40]} & \ablcell{0.39}{[0.36, 0.41]} \\
    \midrule
    PGD, $8/255$ & \ablcell{89.6}{[86.4, 92.7]} & \ablcell{76.7}{[73.3, 79.9]} & \ablcell{64.5}{[60.4, 68.5]} & \ablcell{4.9}{[1.3, 8.8]} & \ablcell{18.9}{[13.3, 24.9]} & \ablcell{0.90}{[0.89, 0.90]} & \ablcell{0.06}{[0.05, 0.07]} \\
    PGD, $16/255$ & \ablcell{94.8}{[92.5, 96.5]} & \ablcell{78.4}{[75.6, 80.8]} & \ablcell{65.6}{[61.9, 69.1]} & \ablcell{9.9}{[5.0, 15.3]} & \ablcell{33.9}{[27.9, 40.0]} & \ablcell{0.76}{[0.74, 0.77]} & \ablcell{0.15}{[0.14, 0.17]} \\
    \midrule
    MACE (adapted) & \ablcell{64.2}{[58.7, 69.6]} & \ablcell{62.8}{[57.6, 67.9]} & \ablcell{58.5}{[53.6, 63.5]} & \ablcell{20.8}{[15.1, 26.6]} & \ablcell{51.6}{[45.3, 58.0]} & \ablcell{0.63}{[0.59, 0.67]} & \ablcell{0.27}{[0.24, 0.30]} \\
    \midrule
    SegFactuals (prompt-free) & \ablcell{70.1}{[64.5, 75.6]} & \ablcell{63.1}{[58.2, 67.8]} & \ablcell{56.7}{[52.0, 61.4]} & \ablcell{43.9}{[36.5, 51.4]} & \ablcell{68.6}{[63.2, 73.9]} & \ablcell{0.38}{[0.36, 0.40]} & \ablcell{0.45}{[0.43, 0.47]} \\
    SegFactuals (prompted) & \ablcell{77.1}{[72.1, 81.9]} & \ablcell{68.4}{[64.2, 72.5]} & \ablcell{60.7}{[56.4, 65.0]} & \ablcell{58.8}{[52.1, 65.2]} & \ablcell{75.1}{[69.9, 80.0]} & \ablcell{0.37}{[0.35, 0.39]} & \ablcell{0.47}{[0.45, 0.49]} \\
  \end{tabular}}
  \caption{\textbf{COCO-Stuff, all methods with 95\% intervals} (100 queries; extends Tab.~2 of the main paper). Direction-balanced means with stratified bootstrap intervals (10{,}000 resamples).}
  \label{tab:supp-ci-coco}
\end{table}

\begin{table}[t]
  \centering
  \scriptsize
  \setlength{\tabcolsep}{1.4pt}
  \resizebox{\linewidth}{!}{%
  \begin{tabular}{@{}l*{7}{c}@{}}
    & Cov. & $\iouS$ & $\iouF$ & Transf. & Robust. & SSIM & LPIPS \\
    Method & $\uparrow$ & $\uparrow$ & $\uparrow$ & $\uparrow$ & $\uparrow$ & $\uparrow$ & $\downarrow$ \\
    \midrule
    Unguided & \ablcell{10.2}{[5.7, 15.4]} & \ablcell{10.7}{[6.2, 15.9]} & \ablcell{10.7}{[6.2, 15.8]} & \ablcell{20.8}{[12.8, 28.5]} & \ablcell{10.3}{[5.7, 15.6]} & \ablcell{0.84}{[0.83, 0.86]} & \ablcell{0.46}{[0.43, 0.49]} \\
    Best-of-\numBestOfN & \ablcell{24.2}{[18.3, 30.4]} & \ablcell{25.4}{[19.8, 31.3]} & \ablcell{25.0}{[19.5, 30.6]} & \ablcell{16.2}{[8.6, 24.0]} & \ablcell{23.9}{[18.0, 30.1]} & \ablcell{0.84}{[0.83, 0.86]} & \ablcell{0.46}{[0.43, 0.49]} \\
    Prompt-only & \ablcell{15.5}{[10.6, 20.8]} & \ablcell{16.5}{[11.7, 21.6]} & \ablcell{16.4}{[11.6, 21.5]} & \ablcell{25.0}{[17.0, 32.5]} & \ablcell{15.6}{[10.6, 20.9]} & \ablcell{0.84}{[0.83, 0.86]} & \ablcell{0.45}{[0.43, 0.48]} \\
    Prompted Best-of-\numBestOfN & \ablcell{28.5}{[23.1, 34.1]} & \ablcell{30.4}{[25.2, 35.6]} & \ablcell{29.9}{[24.9, 34.9]} & \ablcell{21.0}{[13.2, 28.9]} & \ablcell{28.1}{[22.7, 33.7]} & \ablcell{0.85}{[0.83, 0.86]} & \ablcell{0.45}{[0.42, 0.48]} \\
    \midrule
    PGD, $8/255$ & \ablcell{99.6}{[99.4, 99.8]} & \ablcell{76.7}{[74.2, 79.1]} & \ablcell{55.0}{[52.3, 57.6]} & \ablcell{8.3}{[2.6, 15.1]} & \ablcell{97.4}{[96.2, 98.3]} & \ablcell{0.77}{[0.77, 0.77]} & \ablcell{0.32}{[0.30, 0.34]} \\
    PGD, $16/255$ & \ablcell{93.9}{[90.9, 96.7]} & \ablcell{74.2}{[71.6, 76.7]} & \ablcell{49.8}{[45.6, 53.8]} & \ablcell{6.8}{[1.7, 13.0]} & \ablcell{77.3}{[68.1, 85.9]} & \ablcell{0.46}{[0.45, 0.46]} & \ablcell{0.66}{[0.63, 0.69]} \\
    \midrule
    MACE (adapted) & \ablcell{70.0}{[65.1, 74.6]} & \ablcell{65.3}{[60.9, 69.5]} & \ablcell{63.9}{[59.6, 67.9]} & \ablcell{17.0}{[9.2, 25.5]} & \ablcell{68.6}{[63.6, 73.4]} & \ablcell{0.86}{[0.83, 0.88]} & \ablcell{0.44}{[0.40, 0.48]} \\
    \midrule
    SegFactuals (prompt-free) & \ablcell{84.9}{[81.6, 87.9]} & \ablcell{79.0}{[76.0, 81.4]} & \ablcell{75.9}{[72.8, 78.5]} & \ablcell{21.3}{[12.9, 30.0]} & \ablcell{84.9}{[81.6, 87.9]} & \ablcell{0.80}{[0.78, 0.81]} & \ablcell{0.54}{[0.51, 0.56]} \\
    SegFactuals (prompted) & \ablcell{89.5}{[87.1, 91.7]} & \ablcell{78.9}{[76.6, 81.0]} & \ablcell{75.3}{[72.8, 77.6]} & \ablcell{25.1}{[16.9, 33.6]} & \ablcell{89.4}{[87.1, 91.6]} & \ablcell{0.81}{[0.79, 0.82]} & \ablcell{0.51}{[0.49, 0.54]} \\
  \end{tabular}}
  \caption{\textbf{ISIC 2017, all methods with 95\% intervals} (64 queries; extends Tab.~3 of the main paper). Direction-balanced means with stratified bootstrap intervals (10{,}000 resamples).}
  \label{tab:supp-ci-isic}
\end{table}
}
\newcommand{\supMaceTable}{%
\begin{table}[t]
  \centering
  \scriptsize
  \setlength{\tabcolsep}{1.4pt}
  \resizebox{\linewidth}{!}{%
  \begin{tabular}{@{}l*{7}{c}@{}}
    & Cov. & $\iouS$ & $\iouF$ & Transf. & Robust. & SSIM & LPIPS \\
    \midrule
    Cityscapes & \ablcell{$+$7.4}{[3.6, 11.1]} & \ablcell{$+$1.0}{[$-$2.2, 4.2]} & \ablcell{$-$3.2}{[$-$6.2, $-$0.4]} & \ablcell{$+$35.0}{[28.2, 41.8]} & \ablcell{$+$12.3}{[8.0, 16.5]} & \ablcell{$-$0.19}{[$-$0.22, $-$0.16]} & \ablcell{$+$0.16}{[0.13, 0.18]} \\
    COCO-Stuff & \ablcell{$+$12.9}{[7.4, 18.4]} & \ablcell{$+$5.6}{[0.6, 10.8]} & \ablcell{$+$2.3}{[$-$2.5, 7.1]} & \ablcell{$+$38.1}{[29.1, 46.5]} & \ablcell{$+$23.5}{[17.5, 29.4]} & \ablcell{$-$0.26}{[$-$0.30, $-$0.22]} & \ablcell{$+$0.20}{[0.16, 0.24]} \\
    ISIC 2017 & \ablcell{$+$19.4}{[14.1, 25.1]} & \ablcell{$+$13.6}{[9.5, 17.9]} & \ablcell{$+$11.4}{[7.6, 15.4]} & \ablcell{$+$8.1}{[$-$2.6, 19.0]} & \ablcell{$+$20.8}{[15.3, 26.6]} & \ablcell{$-$0.05}{[$-$0.07, $-$0.03]} & \ablcell{$+$0.07}{[0.03, 0.12]} \\
  \end{tabular}}
  \caption{\textbf{SegFactuals (prompted) minus adapted MACE}, paired on the same queries: direction-balanced mean differences with 95\% stratified bootstrap intervals (10{,}000 resamples). Positive values favour SegFactuals (prompted).}
  \label{tab:supp-mace}
\end{table}
}
\newcommand{\supPerPairTables}{%
\begin{table*}[p]
  \centering
  \scriptsize
  \setlength{\tabcolsep}{2pt}
  \adjustbox{max width=\textwidth,max totalheight=0.84\textheight}{%
  \begin{tabular}{@{}lccccccc@{}}
    Method & car$\to$truck & truck$\to$car & bicycle$\to$moto. & moto.$\to$bicycle & rider$\to$ped. & ped.$\to$rider & mean \\
    \midrule
    \multicolumn{8}{@{}l}{\emph{Coverage}} \\
    Unguided & \ablcell{0.0}{[0.0, 0.0]} & \ablcell{24.7}{[11.9, 39.4]} & \ablcell{0.0}{[0.0, 0.0]} & \ablcell{21.5}{[5.8, 40.8]} & \ablcell{2.3}{[0.3, 5.0]} & \ablcell{0.0}{[0.0, 0.0]} & \ablcell{8.1}{[4.6, 12.1]} \\
    Best-of-\numBestOfN & \ablcell{0.0}{[0.0, 0.0]} & \ablcell{37.4}{[22.4, 54.0]} & \ablcell{0.0}{[0.0, 0.0]} & \ablcell{37.8}{[20.6, 56.0]} & \ablcell{19.0}{[6.2, 34.6]} & \ablcell{2.9}{[0.0, 8.6]} & \ablcell{16.2}{[11.8, 21.0]} \\
    Prompt-only & \ablcell{0.0}{[0.0, 0.0]} & \ablcell{22.4}{[9.7, 36.8]} & \ablcell{0.0}{[0.0, 0.0]} & \ablcell{43.8}{[26.6, 61.4]} & \ablcell{12.6}{[2.2, 25.3]} & \ablcell{5.1}{[0.1, 12.7]} & \ablcell{14.0}{[9.8, 18.4]} \\
    Prompted Best-of-\numBestOfN & \ablcell{0.0}{[0.0, 0.0]} & \ablcell{53.6}{[36.9, 70.6]} & \ablcell{0.0}{[0.0, 0.0]} & \ablcell{59.8}{[42.8, 76.0]} & \ablcell{23.4}{[9.0, 39.4]} & \ablcell{10.0}{[0.8, 21.2]} & \ablcell{24.5}{[19.5, 29.5]} \\
    PGD, $8/255$ & \ablcell{97.3}{[95.5, 98.9]} & \ablcell{96.6}{[94.2, 98.3]} & \ablcell{98.0}{[97.2, 98.8]} & \ablcell{95.7}{[93.8, 97.5]} & \ablcell{94.1}{[90.1, 97.6]} & \ablcell{95.6}{[93.7, 97.2]} & \ablcell{96.2}{[95.3, 97.1]} \\
    PGD, $16/255$ & \ablcell{97.9}{[96.4, 99.0]} & \ablcell{94.4}{[89.6, 97.9]} & \ablcell{97.9}{[96.2, 99.0]} & \ablcell{97.0}{[95.5, 98.3]} & \ablcell{96.0}{[92.8, 98.7]} & \ablcell{95.5}{[93.7, 97.0]} & \ablcell{96.4}{[95.4, 97.3]} \\
    OCTET & \ablcell{74.8}{[64.9, 84.3]} & \ablcell{77.3}{[70.2, 84.5]} & \ablcell{70.9}{[61.0, 80.2]} & \ablcell{61.3}{[52.8, 69.2]} & \ablcell{64.2}{[52.4, 75.3]} & \ablcell{54.5}{[41.4, 67.0]} & \ablcell{67.2}{[63.1, 71.2]} \\
    OCTET (hull) & \ablcell{44.5}{[29.7, 58.8]} & \ablcell{82.9}{[76.5, 88.3]} & \ablcell{78.3}{[72.6, 83.8]} & \ablcell{45.3}{[27.6, 63.1]} & \ablcell{77.7}{[65.1, 87.2]} & \ablcell{37.1}{[20.1, 53.6]} & \ablcell{61.0}{[55.6, 66.2]} \\
    MACE (adapted) & \ablcell{72.0}{[56.7, 84.8]} & \ablcell{84.1}{[76.8, 90.4]} & \ablcell{79.9}{[72.6, 86.9]} & \ablcell{75.0}{[68.3, 81.6]} & \ablcell{70.2}{[62.9, 77.6]} & \ablcell{53.3}{[38.2, 66.7]} & \ablcell{72.4}{[68.3, 76.3]} \\
    SegFactuals (prompt-free) & \ablcell{69.9}{[57.5, 80.8]} & \ablcell{90.0}{[84.5, 94.4]} & \ablcell{80.6}{[67.5, 90.9]} & \ablcell{86.8}{[79.6, 91.8]} & \ablcell{83.8}{[76.6, 90.3]} & \ablcell{49.6}{[33.5, 64.7]} & \ablcell{76.8}{[72.4, 80.8]} \\
    SegFactuals (prompted) & \ablcell{70.4}{[54.9, 83.7]} & \ablcell{89.6}{[84.4, 93.9]} & \ablcell{83.0}{[74.5, 90.5]} & \ablcell{90.0}{[87.4, 92.3]} & \ablcell{83.0}{[72.0, 91.4]} & \ablcell{63.1}{[49.7, 74.4]} & \ablcell{79.8}{[75.8, 83.6]} \\
    \midrule
    \multicolumn{8}{@{}l}{\emph{$\iouS$}} \\
    Unguided & 0.0 & 24.8 & 0.0 & 20.2 & 1.1 & 0.0 & 7.7 \\
    Best-of-\numBestOfN & 0.0 & 37.4 & 0.0 & 36.8 & 16.1 & 3.0 & 15.5 \\
    Prompt-only & 0.0 & 21.8 & 0.0 & 40.4 & 11.7 & 4.8 & 13.1 \\
    Prompted Best-of-\numBestOfN & 0.0 & 52.8 & 0.0 & 55.3 & 20.6 & 9.5 & 23.0 \\
    PGD, $8/255$ & 85.3 & 84.4 & 69.6 & 73.5 & 69.2 & 69.1 & 75.2 \\
    PGD, $16/255$ & 84.9 & 83.4 & 70.8 & 72.7 & 69.6 & 68.8 & 75.0 \\
    OCTET & 64.7 & 68.1 & 52.0 & 50.7 & 49.8 & 45.6 & 55.1 \\
    OCTET (hull) & 43.7 & 78.0 & 65.4 & 41.4 & 66.5 & 31.5 & 54.4 \\
    MACE (adapted) & 68.9 & 82.8 & 65.9 & 71.8 & 69.6 & 47.7 & 67.8 \\
    SegFactuals (prompt-free) & 68.0 & 83.0 & 66.3 & 72.6 & 70.0 & 44.1 & 67.3 \\
    SegFactuals (prompted) & 67.1 & 81.7 & 66.5 & 75.3 & 68.5 & 53.8 & 68.8 \\
    \midrule
    \multicolumn{8}{@{}l}{\emph{$\iouF$}} \\
    Unguided & 0.0 & 23.4 & 0.0 & 15.5 & 1.0 & 0.0 & 6.7 \\
    Best-of-\numBestOfN & 0.0 & 35.1 & 0.0 & 31.2 & 13.6 & 2.4 & 13.7 \\
    Prompt-only & 0.0 & 20.8 & 0.0 & 34.1 & 11.2 & 4.5 & 11.8 \\
    Prompted Best-of-\numBestOfN & 0.0 & 49.0 & 0.0 & 46.4 & 17.8 & 8.5 & 20.3 \\
    PGD, $8/255$ & 73.9 & 71.5 & 49.9 & 55.1 & 42.2 & 43.4 & 56.0 \\
    PGD, $16/255$ & 72.7 & 70.2 & 50.7 & 52.5 & 41.3 & 43.6 & 55.2 \\
    OCTET & 19.5 & 18.4 & 15.9 & 19.7 & 16.0 & 15.0 & 17.4 \\
    OCTET (hull) & 43.7 & 72.5 & 60.9 & 35.8 & 52.1 & 28.7 & 48.9 \\
    MACE (adapted) & 66.3 & 75.9 & 55.6 & 64.5 & 62.1 & 39.5 & 60.6 \\
    SegFactuals (prompt-free) & 67.0 & 74.4 & 54.5 & 58.2 & 53.2 & 33.9 & 56.9 \\
    SegFactuals (prompted) & 66.1 & 72.6 & 53.3 & 61.6 & 52.3 & 38.5 & 57.4 \\
  \end{tabular}}
  \caption{\textbf{Cityscapes, per direction: Coverage and IoU} (\%; Coverage with 95\% intervals over queries, IoU as means over queries).}
  \label{tab:supp-perpair-city}
\end{table*}

\begin{table*}[p]
  \centering
  \scriptsize
  \setlength{\tabcolsep}{2pt}
  \adjustbox{max width=\textwidth,max totalheight=0.84\textheight}{%
  \begin{tabular}{@{}lccccccc@{}}
    Method & car$\to$truck & truck$\to$car & bicycle$\to$moto. & moto.$\to$bicycle & rider$\to$ped. & ped.$\to$rider & mean \\
    \midrule
    \multicolumn{8}{@{}l}{\emph{Transfer}} \\
    Unguided & \ablcell{0.0}{[0.0, 0.0]} & \ablcell{21.4}{[8.6, 36.6]} & \ablcell{0.0}{[0.0, 0.0]} & \ablcell{21.2}{[5.4, 40.0]} & \ablcell{0.8}{[0.0, 2.1]} & \ablcell{0.2}{[0.0, 0.7]} & \ablcell{7.3}{[3.8, 11.2]} \\
    Best-of-\numBestOfN & \ablcell{0.0}{[0.0, 0.0]} & \ablcell{23.6}{[9.8, 40.5]} & \ablcell{0.0}{[0.0, 0.0]} & \ablcell{11.7}{[2.2, 25.0]} & \ablcell{5.9}{[0.7, 14.2]} & \ablcell{4.6}{[0.0, 12.1]} & \ablcell{7.6}{[4.3, 11.6]} \\
    Prompt-only & \ablcell{0.0}{[0.0, 0.0]} & \ablcell{28.6}{[12.6, 46.6]} & \ablcell{0.4}{[0.0, 1.1]} & \ablcell{38.9}{[22.0, 56.5]} & \ablcell{1.3}{[0.1, 3.1]} & \ablcell{22.9}{[8.8, 38.5]} & \ablcell{15.4}{[10.8, 20.2]} \\
    Prompted Best-of-\numBestOfN & \ablcell{0.0}{[0.0, 0.0]} & \ablcell{52.8}{[33.4, 71.8]} & \ablcell{0.4}{[0.0, 1.1]} & \ablcell{49.7}{[33.7, 65.2]} & \ablcell{8.9}{[1.5, 19.0]} & \ablcell{23.3}{[8.8, 39.1]} & \ablcell{22.5}{[17.5, 27.7]} \\
    PGD, $8/255$ & \ablcell{0.0}{[0.0, 0.0]} & \ablcell{7.2}{[0.8, 18.9]} & \ablcell{0.1}{[0.0, 0.4]} & \ablcell{17.7}{[0.7, 35.4]} & \ablcell{15.5}{[1.5, 32.6]} & \ablcell{6.6}{[0.0, 19.1]} & \ablcell{7.8}{[3.5, 12.9]} \\
    PGD, $16/255$ & \ablcell{0.0}{[0.0, 0.0]} & \ablcell{14.8}{[1.6, 31.1]} & \ablcell{0.1}{[0.0, 0.2]} & \ablcell{24.3}{[6.9, 45.3]} & \ablcell{12.5}{[0.2, 29.9]} & \ablcell{5.4}{[0.0, 16.0]} & \ablcell{9.5}{[4.8, 14.8]} \\
    OCTET & \ablcell{26.7}{[12.5, 42.4]} & \ablcell{68.6}{[58.8, 78.4]} & \ablcell{1.7}{[0.0, 4.3]} & \ablcell{8.8}{[2.7, 16.7]} & \ablcell{12.5}{[3.9, 23.2]} & \ablcell{0.6}{[0.0, 1.4]} & \ablcell{19.8}{[16.3, 23.5]} \\
    OCTET (hull) & \ablcell{8.7}{[0.0, 22.3]} & \ablcell{41.9}{[25.5, 59.2]} & \ablcell{29.0}{[10.5, 48.3]} & \ablcell{11.2}{[2.6, 21.7]} & \ablcell{10.2}{[1.5, 22.9]} & \ablcell{25.7}{[8.3, 45.7]} & \ablcell{21.1}{[15.1, 27.5]} \\
    MACE (adapted) & \ablcell{3.9}{[0.0, 11.7]} & \ablcell{27.0}{[12.1, 43.4]} & \ablcell{47.3}{[29.2, 65.0]} & \ablcell{10.1}{[2.0, 20.3]} & \ablcell{7.8}{[0.9, 17.3]} & \ablcell{23.0}{[7.2, 41.1]} & \ablcell{19.8}{[14.5, 25.5]} \\
    SegFactuals (prompt-free) & \ablcell{18.6}{[4.6, 36.4]} & \ablcell{87.5}{[79.3, 93.2]} & \ablcell{48.2}{[28.7, 67.5]} & \ablcell{59.7}{[41.4, 75.9]} & \ablcell{32.4}{[15.4, 50.2]} & \ablcell{31.6}{[14.8, 49.1]} & \ablcell{46.3}{[39.8, 53.0]} \\
    SegFactuals (prompted) & \ablcell{15.4}{[0.7, 31.6]} & \ablcell{86.8}{[79.2, 92.3]} & \ablcell{62.8}{[44.6, 78.7]} & \ablcell{73.4}{[60.4, 84.1]} & \ablcell{39.1}{[22.2, 56.7]} & \ablcell{51.6}{[37.1, 65.4]} & \ablcell{54.8}{[49.0, 60.6]} \\
    \midrule
    \multicolumn{8}{@{}l}{\emph{Robustness}} \\
    Unguided & 0.0 & 25.4 & 0.0 & 21.5 & 2.4 & 0.0 & 8.2 \\
    Best-of-\numBestOfN & 0.0 & 40.3 & 0.0 & 39.2 & 18.5 & 3.0 & 16.8 \\
    Prompt-only & 0.0 & 26.5 & 0.0 & 45.5 & 11.7 & 4.8 & 14.7 \\
    Prompted Best-of-\numBestOfN & 0.0 & 56.1 & 0.0 & 60.3 & 22.7 & 8.8 & 24.7 \\
    PGD, $8/255$ & 46.6 & 77.2 & 27.3 & 81.9 & 83.1 & 53.1 & 61.5 \\
    PGD, $16/255$ & 63.2 & 80.1 & 44.5 & 91.2 & 83.7 & 62.7 & 70.9 \\
    OCTET & 74.5 & 77.2 & 70.5 & 60.6 & 63.7 & 54.0 & 66.7 \\
    OCTET (hull) & 41.3 & 80.8 & 77.0 & 43.4 & 76.3 & 34.5 & 58.9 \\
    MACE (adapted) & 64.9 & 78.7 & 74.5 & 72.4 & 59.7 & 49.4 & 66.6 \\
    SegFactuals (prompt-free) & 65.8 & 89.7 & 75.8 & 85.6 & 83.2 & 45.7 & 74.3 \\
    SegFactuals (prompted) & 68.3 & 89.1 & 81.2 & 89.7 & 82.3 & 62.7 & 78.9 \\
    \midrule
    \multicolumn{8}{@{}l}{\emph{SSIM on $\supp$}} \\
    Unguided & 0.63 & 0.64 & 0.59 & 0.52 & 0.61 & 0.66 & 0.61 \\
    Best-of-\numBestOfN & 0.63 & 0.65 & 0.59 & 0.51 & 0.62 & 0.66 & 0.61 \\
    Prompt-only & 0.61 & 0.63 & 0.58 & 0.49 & 0.63 & 0.64 & 0.60 \\
    Prompted Best-of-\numBestOfN & 0.61 & 0.62 & 0.58 & 0.50 & 0.63 & 0.64 & 0.60 \\
    PGD, $8/255$ & 0.85 & 0.83 & 0.86 & 0.87 & 0.84 & 0.83 & 0.85 \\
    PGD, $16/255$ & 0.65 & 0.62 & 0.65 & 0.69 & 0.63 & 0.61 & 0.64 \\
    OCTET & 0.33 & 0.39 & 0.38 & 0.29 & 0.38 & 0.40 & 0.36 \\
    OCTET (hull) & 0.40 & 0.41 & 0.40 & 0.40 & 0.43 & 0.43 & 0.41 \\
    MACE (adapted) & 0.58 & 0.88 & 0.61 & 0.79 & 0.89 & 0.73 & 0.75 \\
    SegFactuals (prompt-free) & 0.58 & 0.62 & 0.56 & 0.48 & 0.59 & 0.61 & 0.57 \\
    SegFactuals (prompted) & 0.57 & 0.61 & 0.54 & 0.46 & 0.58 & 0.59 & 0.56 \\
    \midrule
    \multicolumn{8}{@{}l}{\emph{LPIPS on $\supp$}} \\
    Unguided & 0.27 & 0.40 & 0.28 & 0.35 & 0.32 & 0.27 & 0.32 \\
    Best-of-\numBestOfN & 0.27 & 0.37 & 0.28 & 0.33 & 0.30 & 0.27 & 0.31 \\
    Prompt-only & 0.29 & 0.39 & 0.28 & 0.36 & 0.30 & 0.29 & 0.32 \\
    Prompted Best-of-\numBestOfN & 0.29 & 0.38 & 0.28 & 0.36 & 0.31 & 0.29 & 0.32 \\
    PGD, $8/255$ & 0.22 & 0.23 & 0.20 & 0.16 & 0.24 & 0.26 & 0.22 \\
    PGD, $16/255$ & 0.47 & 0.48 & 0.44 & 0.38 & 0.51 & 0.51 & 0.46 \\
    OCTET & 0.75 & 0.77 & 0.75 & 0.71 & 0.73 & 0.72 & 0.74 \\
    OCTET (hull) & 0.63 & 0.64 & 0.61 & 0.56 & 0.51 & 0.55 & 0.58 \\
    MACE (adapted) & 0.35 & 0.12 & 0.33 & 0.18 & 0.11 & 0.25 & 0.22 \\
    SegFactuals (prompt-free) & 0.39 & 0.41 & 0.38 & 0.37 & 0.32 & 0.35 & 0.37 \\
    SegFactuals (prompted) & 0.40 & 0.42 & 0.40 & 0.36 & 0.33 & 0.37 & 0.38 \\
  \end{tabular}}
  \caption{\textbf{Cityscapes, per direction: Transfer, Robustness and similarity} (\%, except SSIM and LPIPS; Transfer with 95\% intervals over queries, the others as means over queries).}
  \label{tab:supp-overlap-city}
\end{table*}

\begin{table*}[p]
  \centering
  \scriptsize
  \setlength{\tabcolsep}{2pt}
  \adjustbox{max width=\textwidth,max totalheight=0.84\textheight}{%
  \begin{tabular}{@{}lccccccccccc@{}}
    Method & dog$\to$cat & cat$\to$dog & horse$\to$cow & cow$\to$horse & zebra$\to$horse & horse$\to$zebra & bus$\to$truck & truck$\to$bus & couch$\to$chair & chair$\to$couch & mean \\
    \midrule
    \multicolumn{12}{@{}l}{\emph{Coverage}} \\
    Unguided & \ablcell{25.1}{[0.0, 50.9]} & \ablcell{4.6}{[0.0, 13.7]} & \ablcell{0.0}{[0.0, 0.0]} & \ablcell{0.0}{[0.0, 0.0]} & \ablcell{0.5}{[0.0, 1.4]} & \ablcell{0.0}{[0.0, 0.0]} & \ablcell{0.3}{[0.0, 0.8]} & \ablcell{0.1}{[0.0, 0.2]} & \ablcell{5.9}{[0.0, 17.3]} & \ablcell{0.0}{[0.0, 0.0]} & \ablcell{3.6}{[1.1, 6.5]} \\
    Best-of-\numBestOfN & \ablcell{33.8}{[8.9, 61.0]} & \ablcell{15.2}{[0.0, 36.3]} & \ablcell{8.1}{[0.0, 23.1]} & \ablcell{4.2}{[0.0, 12.6]} & \ablcell{1.9}{[0.0, 5.6]} & \ablcell{0.0}{[0.0, 0.0]} & \ablcell{19.1}{[0.0, 46.4]} & \ablcell{10.2}{[0.0, 29.2]} & \ablcell{7.5}{[0.9, 18.8]} & \ablcell{0.0}{[0.0, 0.0]} & \ablcell{10.0}{[5.5, 14.8]} \\
    Prompt-only & \ablcell{32.5}{[9.0, 58.1]} & \ablcell{16.3}{[0.0, 37.2]} & \ablcell{7.0}{[0.0, 20.0]} & \ablcell{22.3}{[1.8, 43.8]} & \ablcell{8.9}{[0.0, 26.8]} & \ablcell{27.7}{[7.7, 50.4]} & \ablcell{18.8}{[0.0, 46.8]} & \ablcell{13.6}{[0.0, 33.0]} & \ablcell{10.5}{[0.0, 25.8]} & \ablcell{0.0}{[0.0, 0.0]} & \ablcell{15.8}{[10.3, 21.7]} \\
    Prompted Best-of-\numBestOfN & \ablcell{51.7}{[24.7, 77.9]} & \ablcell{48.9}{[23.4, 74.2]} & \ablcell{30.9}{[8.0, 55.9]} & \ablcell{28.9}{[7.1, 51.7]} & \ablcell{9.2}{[0.0, 27.6]} & \ablcell{48.4}{[26.6, 68.2]} & \ablcell{47.8}{[19.0, 76.7]} & \ablcell{31.6}{[7.7, 57.6]} & \ablcell{19.6}{[4.9, 37.9]} & \ablcell{0.0}{[0.0, 0.0]} & \ablcell{31.7}{[24.8, 38.8]} \\
    PGD, $8/255$ & \ablcell{96.0}{[93.6, 98.2]} & \ablcell{98.0}{[96.6, 99.2]} & \ablcell{92.1}{[83.7, 97.2]} & \ablcell{95.4}{[93.2, 97.2]} & \ablcell{53.0}{[27.3, 77.4]} & \ablcell{94.8}{[92.4, 97.1]} & \ablcell{98.9}{[97.9, 99.6]} & \ablcell{96.8}{[95.0, 98.4]} & \ablcell{96.0}{[90.2, 99.6]} & \ablcell{75.5}{[56.0, 89.7]} & \ablcell{89.6}{[86.4, 92.7]} \\
    PGD, $16/255$ & \ablcell{96.9}{[94.3, 99.0]} & \ablcell{96.9}{[93.1, 99.3]} & \ablcell{95.6}{[92.8, 97.8]} & \ablcell{96.2}{[94.4, 97.6]} & \ablcell{81.9}{[62.6, 93.6]} & \ablcell{95.5}{[93.6, 97.2]} & \ablcell{99.5}{[99.3, 99.8]} & \ablcell{98.0}{[96.9, 99.0]} & \ablcell{99.0}{[98.0, 99.7]} & \ablcell{88.1}{[77.5, 95.7]} & \ablcell{94.8}{[92.5, 96.5]} \\
    MACE (adapted) & \ablcell{59.5}{[34.6, 82.4]} & \ablcell{86.1}{[77.8, 93.4]} & \ablcell{75.6}{[56.9, 88.0]} & \ablcell{56.2}{[35.1, 75.6]} & \ablcell{31.6}{[9.8, 55.0]} & \ablcell{73.6}{[55.5, 85.8]} & \ablcell{91.2}{[83.7, 97.1]} & \ablcell{89.8}{[83.9, 94.7]} & \ablcell{59.9}{[41.1, 75.5]} & \ablcell{18.6}{[0.0, 45.9]} & \ablcell{64.2}{[58.7, 69.6]} \\
    SegFactuals (prompt-free) & \ablcell{73.5}{[52.6, 90.6]} & \ablcell{87.4}{[79.8, 93.7]} & \ablcell{79.1}{[59.5, 91.8]} & \ablcell{66.0}{[43.2, 84.3]} & \ablcell{30.9}{[7.9, 55.6]} & \ablcell{45.6}{[22.7, 67.6]} & \ablcell{97.9}{[96.7, 98.9]} & \ablcell{92.5}{[86.1, 97.9]} & \ablcell{91.6}{[85.6, 96.6]} & \ablcell{36.7}{[9.2, 65.5]} & \ablcell{70.1}{[64.5, 75.6]} \\
    SegFactuals (prompted) & \ablcell{73.7}{[53.5, 89.8]} & \ablcell{91.2}{[86.6, 95.7]} & \ablcell{77.9}{[58.4, 91.1]} & \ablcell{83.1}{[75.6, 89.7]} & \ablcell{45.3}{[24.0, 65.3]} & \ablcell{71.7}{[45.3, 90.7]} & \ablcell{96.6}{[93.5, 98.8]} & \ablcell{95.2}{[92.7, 97.5]} & \ablcell{92.0}{[85.5, 97.1]} & \ablcell{44.3}{[17.3, 72.2]} & \ablcell{77.1}{[72.1, 81.9]} \\
    \midrule
    \multicolumn{12}{@{}l}{\emph{$\iouS$}} \\
    Unguided & 24.1 & 4.7 & 0.0 & 0.0 & 0.5 & 0.0 & 0.0 & 0.0 & 5.6 & 0.0 & 3.5 \\
    Best-of-\numBestOfN & 32.9 & 15.8 & 7.4 & 4.4 & 1.7 & 0.0 & 19.1 & 10.3 & 7.3 & 0.0 & 9.9 \\
    Prompt-only & 32.8 & 16.9 & 6.3 & 21.1 & 7.8 & 27.0 & 17.9 & 13.6 & 11.0 & 0.0 & 15.4 \\
    Prompted Best-of-\numBestOfN & 49.9 & 48.7 & 28.6 & 28.3 & 8.3 & 48.2 & 45.8 & 31.8 & 20.5 & 0.0 & 31.0 \\
    PGD, $8/255$ & 75.4 & 87.1 & 76.6 & 78.4 & 45.9 & 76.3 & 89.1 & 88.3 & 87.1 & 62.5 & 76.7 \\
    PGD, $16/255$ & 73.6 & 85.3 & 76.5 & 76.4 & 67.4 & 71.9 & 89.2 & 87.5 & 88.2 & 67.6 & 78.4 \\
    MACE (adapted) & 61.2 & 85.7 & 72.8 & 56.8 & 30.4 & 65.1 & 88.3 & 90.3 & 61.0 & 15.8 & 62.8 \\
    SegFactuals (prompt-free) & 64.9 & 84.2 & 63.0 & 57.9 & 28.7 & 42.2 & 91.3 & 86.0 & 86.3 & 26.5 & 63.1 \\
    SegFactuals (prompted) & 66.2 & 85.0 & 62.6 & 73.2 & 42.7 & 54.6 & 90.7 & 88.5 & 86.5 & 34.0 & 68.4 \\
    \midrule
    \multicolumn{12}{@{}l}{\emph{$\iouF$}} \\
    Unguided & 22.7 & 4.6 & 0.0 & 0.0 & 0.5 & 0.0 & 0.0 & 0.0 & 5.5 & 0.0 & 3.3 \\
    Best-of-\numBestOfN & 31.2 & 15.8 & 7.1 & 4.4 & 1.7 & 0.0 & 18.8 & 10.1 & 7.2 & 0.0 & 9.6 \\
    Prompt-only & 31.0 & 16.9 & 6.1 & 20.1 & 7.8 & 27.0 & 17.6 & 13.4 & 10.8 & 0.0 & 15.1 \\
    Prompted Best-of-\numBestOfN & 43.3 & 46.8 & 28.2 & 25.5 & 8.3 & 48.1 & 44.5 & 31.1 & 20.1 & 0.0 & 29.6 \\
    PGD, $8/255$ & 52.3 & 79.3 & 63.6 & 52.4 & 43.9 & 69.0 & 76.3 & 83.4 & 68.2 & 56.6 & 64.5 \\
    PGD, $16/255$ & 51.4 & 78.2 & 59.8 & 51.3 & 62.0 & 64.2 & 75.5 & 82.8 & 70.7 & 59.4 & 65.6 \\
    MACE (adapted) & 51.6 & 83.7 & 65.3 & 42.8 & 30.2 & 64.6 & 85.5 & 87.1 & 58.8 & 15.0 & 58.5 \\
    SegFactuals (prompt-free) & 56.1 & 79.6 & 53.5 & 41.1 & 28.6 & 42.1 & 83.5 & 81.6 & 77.0 & 24.3 & 56.7 \\
    SegFactuals (prompted) & 57.6 & 76.6 & 52.8 & 52.1 & 42.7 & 53.0 & 83.0 & 84.2 & 74.0 & 31.5 & 60.7 \\
  \end{tabular}}
  \caption{\textbf{COCO-Stuff, per direction: Coverage and IoU} (\%; Coverage with 95\% intervals over queries, IoU as means over queries).}
  \label{tab:supp-perpair-coco}
\end{table*}

\begin{table*}[p]
  \centering
  \scriptsize
  \setlength{\tabcolsep}{2pt}
  \adjustbox{max width=\textwidth,max totalheight=0.84\textheight}{%
  \begin{tabular}{@{}lccccccccccc@{}}
    Method & dog$\to$cat & cat$\to$dog & horse$\to$cow & cow$\to$horse & zebra$\to$horse & horse$\to$zebra & bus$\to$truck & truck$\to$bus & couch$\to$chair & chair$\to$couch & mean \\
    \midrule
    \multicolumn{12}{@{}l}{\emph{Transfer}} \\
    Unguided & \ablcell{26.2}{[0.0, 52.9]} & \ablcell{0.0}{[0.0, 0.0]} & \ablcell{0.0}{[0.0, 0.0]} & \ablcell{0.0}{[0.0, 0.0]} & \ablcell{0.0}{[0.0, 0.0]} & \ablcell{0.0}{[0.0, 0.0]} & \ablcell{0.0}{[0.0, 0.0]} & \ablcell{0.1}{[0.0, 0.4]} & \ablcell{8.9}{[0.0, 26.6]} & \ablcell{0.0}{[0.0, 0.0]} & \ablcell{3.5}{[0.9, 6.9]} \\
    Best-of-\numBestOfN & \ablcell{37.4}{[9.1, 66.1]} & \ablcell{7.7}{[0.0, 23.1]} & \ablcell{7.9}{[0.0, 23.6]} & \ablcell{0.0}{[0.0, 0.0]} & \ablcell{0.0}{[0.0, 0.0]} & \ablcell{0.0}{[0.0, 0.0]} & \ablcell{9.7}{[0.0, 29.0]} & \ablcell{9.9}{[0.0, 29.2]} & \ablcell{9.4}{[0.2, 27.1]} & \ablcell{0.0}{[0.0, 0.0]} & \ablcell{8.2}{[3.7, 12.9]} \\
    Prompt-only & \ablcell{41.6}{[15.5, 68.7]} & \ablcell{27.2}{[0.0, 54.4]} & \ablcell{11.7}{[0.0, 28.3]} & \ablcell{28.2}{[6.4, 51.2]} & \ablcell{9.0}{[0.0, 27.0]} & \ablcell{31.6}{[8.5, 56.5]} & \ablcell{18.6}{[0.0, 46.2]} & \ablcell{19.6}{[0.0, 48.8]} & \ablcell{1.9}{[0.1, 4.9]} & \ablcell{0.0}{[0.0, 0.0]} & \ablcell{18.9}{[12.8, 25.4]} \\
    Prompted Best-of-\numBestOfN & \ablcell{53.7}{[25.5, 81.3]} & \ablcell{52.6}{[25.1, 79.5]} & \ablcell{31.8}{[7.9, 56.9]} & \ablcell{30.8}{[7.0, 54.8]} & \ablcell{9.1}{[0.0, 27.4]} & \ablcell{56.4}{[31.5, 78.2]} & \ablcell{47.7}{[18.9, 76.6]} & \ablcell{42.4}{[16.5, 69.3]} & \ablcell{10.3}{[0.5, 24.9]} & \ablcell{0.0}{[0.0, 0.0]} & \ablcell{33.5}{[26.4, 40.6]} \\
    PGD, $8/255$ & \ablcell{9.9}{[0.0, 29.7]} & \ablcell{28.2}{[0.0, 56.4]} & \ablcell{0.0}{[0.0, 0.0]} & \ablcell{9.7}{[0.0, 29.0]} & \ablcell{0.0}{[0.0, 0.0]} & \ablcell{0.0}{[0.0, 0.0]} & \ablcell{0.0}{[0.0, 0.1]} & \ablcell{0.0}{[0.0, 0.1]} & \ablcell{0.9}{[0.0, 2.6]} & \ablcell{0.0}{[0.0, 0.0]} & \ablcell{4.9}{[1.3, 8.8]} \\
    PGD, $16/255$ & \ablcell{19.2}{[0.0, 47.7]} & \ablcell{17.0}{[0.0, 42.2]} & \ablcell{9.7}{[0.0, 29.0]} & \ablcell{19.2}{[0.0, 47.9]} & \ablcell{0.0}{[0.0, 0.0]} & \ablcell{0.0}{[0.0, 0.0]} & \ablcell{16.3}{[0.0, 39.5]} & \ablcell{0.7}{[0.0, 2.1]} & \ablcell{17.3}{[1.5, 39.8]} & \ablcell{0.0}{[0.0, 0.0]} & \ablcell{9.9}{[5.0, 15.3]} \\
    MACE (adapted) & \ablcell{23.0}{[0.1, 47.8]} & \ablcell{11.7}{[0.0, 31.2]} & \ablcell{0.0}{[0.0, 0.0]} & \ablcell{5.9}{[0.0, 17.6]} & \ablcell{30.8}{[7.3, 55.4]} & \ablcell{69.9}{[44.6, 88.6]} & \ablcell{9.9}{[0.0, 29.7]} & \ablcell{45.9}{[17.4, 74.4]} & \ablcell{9.3}{[0.1, 22.6]} & \ablcell{1.6}{[0.0, 4.7]} & \ablcell{20.8}{[15.1, 26.6]} \\
    SegFactuals (prompt-free) & \ablcell{62.1}{[35.2, 86.4]} & \ablcell{69.4}{[45.4, 89.1]} & \ablcell{50.0}{[24.4, 75.0]} & \ablcell{40.6}{[15.7, 66.1]} & \ablcell{17.0}{[0.0, 42.3]} & \ablcell{25.2}{[0.0, 50.4]} & \ablcell{67.6}{[38.7, 95.5]} & \ablcell{60.2}{[33.6, 83.7]} & \ablcell{39.5}{[12.9, 66.6]} & \ablcell{7.3}{[0.0, 22.0]} & \ablcell{43.9}{[36.5, 51.4]} \\
    SegFactuals (prompted) & \ablcell{59.4}{[33.5, 83.4]} & \ablcell{90.1}{[85.1, 94.6]} & \ablcell{68.7}{[44.4, 88.3]} & \ablcell{51.7}{[25.0, 77.5]} & \ablcell{20.9}{[0.0, 43.3]} & \ablcell{61.4}{[35.6, 85.0]} & \ablcell{86.3}{[66.6, 97.0]} & \ablcell{71.9}{[46.2, 91.7]} & \ablcell{70.3}{[45.7, 90.0]} & \ablcell{7.8}{[0.0, 23.3]} & \ablcell{58.8}{[52.1, 65.2]} \\
    \midrule
    \multicolumn{12}{@{}l}{\emph{Robustness}} \\
    Unguided & 25.7 & 2.8 & 0.0 & 0.0 & 2.7 & 0.0 & 0.3 & 0.1 & 6.4 & 0.0 & 3.8 \\
    Best-of-\numBestOfN & 33.8 & 12.6 & 6.2 & 5.9 & 2.2 & 0.0 & 17.7 & 11.2 & 9.4 & 0.0 & 9.9 \\
    Prompt-only & 32.3 & 15.6 & 11.9 & 24.0 & 8.9 & 27.5 & 18.6 & 17.5 & 8.5 & 0.0 & 16.5 \\
    Prompted Best-of-\numBestOfN & 49.4 & 45.6 & 33.0 & 28.9 & 9.2 & 46.3 & 47.3 & 33.6 & 19.0 & 0.0 & 31.2 \\
    PGD, $8/255$ & 25.3 & 42.7 & 7.7 & 29.8 & 0.6 & 0.0 & 12.7 & 17.8 & 52.3 & 0.0 & 18.9 \\
    PGD, $16/255$ & 41.5 & 51.6 & 24.3 & 58.3 & 0.6 & 0.8 & 36.4 & 40.6 & 75.8 & 9.5 & 33.9 \\
    MACE (adapted) & 52.8 & 65.2 & 54.5 & 31.8 & 33.5 & 68.1 & 68.5 & 77.7 & 46.0 & 18.0 & 51.6 \\
    SegFactuals (prompt-free) & 69.1 & 86.7 & 78.6 & 65.0 & 28.4 & 41.3 & 97.5 & 92.3 & 90.7 & 36.5 & 68.6 \\
    SegFactuals (prompted) & 71.2 & 91.1 & 77.6 & 75.4 & 39.1 & 68.5 & 96.6 & 94.7 & 92.3 & 44.0 & 75.1 \\
    \midrule
    \multicolumn{12}{@{}l}{\emph{SSIM on $\supp$}} \\
    Unguided & 0.38 & 0.44 & 0.30 & 0.36 & 0.23 & 0.35 & 0.34 & 0.37 & 0.56 & 0.56 & 0.39 \\
    Best-of-\numBestOfN & 0.39 & 0.45 & 0.30 & 0.37 & 0.23 & 0.35 & 0.34 & 0.35 & 0.55 & 0.56 & 0.39 \\
    Prompt-only & 0.37 & 0.44 & 0.30 & 0.37 & 0.23 & 0.33 & 0.33 & 0.36 & 0.57 & 0.55 & 0.39 \\
    Prompted Best-of-\numBestOfN & 0.38 & 0.44 & 0.30 & 0.37 & 0.23 & 0.31 & 0.33 & 0.35 & 0.55 & 0.55 & 0.38 \\
    PGD, $8/255$ & 0.89 & 0.86 & 0.93 & 0.89 & 0.96 & 0.90 & 0.89 & 0.90 & 0.85 & 0.89 & 0.90 \\
    PGD, $16/255$ & 0.74 & 0.69 & 0.82 & 0.75 & 0.91 & 0.76 & 0.75 & 0.76 & 0.67 & 0.74 & 0.76 \\
    MACE (adapted) & 0.76 & 0.84 & 0.69 & 0.70 & 0.20 & 0.44 & 0.64 & 0.68 & 0.79 & 0.54 & 0.63 \\
    SegFactuals (prompt-free) & 0.39 & 0.41 & 0.32 & 0.35 & 0.25 & 0.34 & 0.34 & 0.36 & 0.52 & 0.52 & 0.38 \\
    SegFactuals (prompted) & 0.38 & 0.41 & 0.31 & 0.35 & 0.25 & 0.30 & 0.33 & 0.35 & 0.51 & 0.51 & 0.37 \\
    \midrule
    \multicolumn{12}{@{}l}{\emph{LPIPS on $\supp$}} \\
    Unguided & 0.36 & 0.40 & 0.38 & 0.34 & 0.42 & 0.36 & 0.46 & 0.42 & 0.34 & 0.23 & 0.37 \\
    Best-of-\numBestOfN & 0.34 & 0.40 & 0.38 & 0.33 & 0.43 & 0.36 & 0.46 & 0.45 & 0.34 & 0.23 & 0.37 \\
    Prompt-only & 0.38 & 0.38 & 0.39 & 0.34 & 0.41 & 0.38 & 0.47 & 0.43 & 0.33 & 0.23 & 0.37 \\
    Prompted Best-of-\numBestOfN & 0.38 & 0.41 & 0.39 & 0.34 & 0.42 & 0.40 & 0.49 & 0.45 & 0.34 & 0.23 & 0.39 \\
    PGD, $8/255$ & 0.07 & 0.10 & 0.03 & 0.07 & 0.02 & 0.05 & 0.05 & 0.05 & 0.09 & 0.05 & 0.06 \\
    PGD, $16/255$ & 0.18 & 0.23 & 0.10 & 0.17 & 0.06 & 0.14 & 0.13 & 0.13 & 0.22 & 0.15 & 0.15 \\
    MACE (adapted) & 0.14 & 0.11 & 0.18 & 0.18 & 0.61 & 0.44 & 0.25 & 0.24 & 0.17 & 0.32 & 0.27 \\
    SegFactuals (prompt-free) & 0.42 & 0.51 & 0.45 & 0.41 & 0.52 & 0.43 & 0.55 & 0.49 & 0.41 & 0.35 & 0.45 \\
    SegFactuals (prompted) & 0.44 & 0.50 & 0.46 & 0.41 & 0.53 & 0.49 & 0.56 & 0.48 & 0.43 & 0.37 & 0.47 \\
  \end{tabular}}
  \caption{\textbf{COCO-Stuff, per direction: Transfer, Robustness and similarity} (\%, except SSIM and LPIPS; Transfer with 95\% intervals over queries, the others as means over queries).}
  \label{tab:supp-overlap-coco}
\end{table*}

\begin{table*}[p]
  \centering
  \scriptsize
  \setlength{\tabcolsep}{2pt}
  \adjustbox{max width=\textwidth,max totalheight=0.84\textheight}{%
  \begin{tabular}{@{}lccc@{}}
    Method & melanoma$\to$nevus & nevus$\to$melanoma & mean \\
    \midrule
    \multicolumn{4}{@{}l}{\emph{Coverage}} \\
    Unguided & \ablcell{18.6}{[9.9, 28.5]} & \ablcell{1.7}{[0.1, 4.8]} & \ablcell{10.2}{[5.7, 15.4]} \\
    Best-of-\numBestOfN & \ablcell{38.3}{[27.4, 49.6]} & \ablcell{10.1}{[5.7, 15.2]} & \ablcell{24.2}{[18.3, 30.4]} \\
    Prompt-only & \ablcell{28.6}{[19.3, 38.8]} & \ablcell{2.3}{[0.2, 5.7]} & \ablcell{15.5}{[10.6, 20.8]} \\
    Prompted Best-of-\numBestOfN & \ablcell{49.8}{[39.5, 60.3]} & \ablcell{7.2}{[3.9, 11.1]} & \ablcell{28.5}{[23.1, 34.1]} \\
    PGD, $8/255$ & \ablcell{99.5}{[99.1, 99.8]} & \ablcell{99.7}{[99.5, 99.8]} & \ablcell{99.6}{[99.4, 99.8]} \\
    PGD, $16/255$ & \ablcell{90.7}{[85.0, 95.8]} & \ablcell{97.1}{[94.6, 99.1]} & \ablcell{93.9}{[90.9, 96.7]} \\
    MACE (adapted) & \ablcell{76.1}{[68.2, 83.2]} & \ablcell{64.0}{[58.0, 69.4]} & \ablcell{70.0}{[65.1, 74.6]} \\
    SegFactuals (prompt-free) & \ablcell{83.3}{[79.7, 87.0]} & \ablcell{86.6}{[80.8, 91.0]} & \ablcell{84.9}{[81.6, 87.9]} \\
    SegFactuals (prompted) & \ablcell{88.8}{[85.8, 91.8]} & \ablcell{90.1}{[86.5, 93.4]} & \ablcell{89.5}{[87.1, 91.7]} \\
    \midrule
    \multicolumn{4}{@{}l}{\emph{$\iouS$}} \\
    Unguided & 20.3 & 1.2 & 10.7 \\
    Best-of-\numBestOfN & 40.9 & 10.0 & 25.4 \\
    Prompt-only & 31.1 & 2.0 & 16.5 \\
    Prompted Best-of-\numBestOfN & 53.6 & 7.2 & 30.4 \\
    PGD, $8/255$ & 72.1 & 81.3 & 76.7 \\
    PGD, $16/255$ & 68.6 & 79.7 & 74.2 \\
    MACE (adapted) & 68.6 & 62.1 & 65.3 \\
    SegFactuals (prompt-free) & 77.7 & 80.2 & 79.0 \\
    SegFactuals (prompted) & 75.8 & 82.1 & 78.9 \\
    \midrule
    \multicolumn{4}{@{}l}{\emph{$\iouF$}} \\
    Unguided & 20.2 & 1.2 & 10.7 \\
    Best-of-\numBestOfN & 40.2 & 9.7 & 25.0 \\
    Prompt-only & 30.9 & 1.9 & 16.4 \\
    Prompted Best-of-\numBestOfN & 52.9 & 7.0 & 29.9 \\
    PGD, $8/255$ & 57.9 & 52.1 & 55.0 \\
    PGD, $16/255$ & 50.6 & 49.1 & 49.8 \\
    MACE (adapted) & 66.9 & 60.9 & 63.9 \\
    SegFactuals (prompt-free) & 76.2 & 75.5 & 75.9 \\
    SegFactuals (prompted) & 73.2 & 77.4 & 75.3 \\
  \end{tabular}}
  \caption{\textbf{ISIC 2017, per direction: Coverage and IoU} (\%; Coverage with 95\% intervals over queries, IoU as means over queries).}
  \label{tab:supp-perpair-isic}
\end{table*}

\begin{table*}[p]
  \centering
  \scriptsize
  \setlength{\tabcolsep}{2pt}
  \adjustbox{max width=\textwidth,max totalheight=0.84\textheight}{%
  \begin{tabular}{@{}lccc@{}}
    Method & melanoma$\to$nevus & nevus$\to$melanoma & mean \\
    \midrule
    \multicolumn{4}{@{}l}{\emph{Transfer}} \\
    Unguided & \ablcell{41.6}{[25.6, 57.1]} & \ablcell{0.0}{[0.0, 0.0]} & \ablcell{20.8}{[12.8, 28.5]} \\
    Best-of-\numBestOfN & \ablcell{32.3}{[17.2, 48.0]} & \ablcell{0.0}{[0.0, 0.0]} & \ablcell{16.2}{[8.6, 24.0]} \\
    Prompt-only & \ablcell{48.2}{[32.8, 62.6]} & \ablcell{1.9}{[0.0, 5.6]} & \ablcell{25.0}{[17.0, 32.5]} \\
    Prompted Best-of-\numBestOfN & \ablcell{42.0}{[26.5, 57.8]} & \ablcell{0.0}{[0.0, 0.0]} & \ablcell{21.0}{[13.2, 28.9]} \\
    PGD, $8/255$ & \ablcell{12.6}{[2.7, 25.1]} & \ablcell{4.1}{[0.0, 10.5]} & \ablcell{8.3}{[2.6, 15.1]} \\
    PGD, $16/255$ & \ablcell{9.6}{[0.4, 20.5]} & \ablcell{4.0}{[0.0, 10.4]} & \ablcell{6.8}{[1.7, 13.0]} \\
    MACE (adapted) & \ablcell{27.4}{[13.3, 42.5]} & \ablcell{6.7}{[0.0, 14.8]} & \ablcell{17.0}{[9.2, 25.5]} \\
    SegFactuals (prompt-free) & \ablcell{29.2}{[15.1, 43.9]} & \ablcell{13.4}{[5.3, 23.4]} & \ablcell{21.3}{[12.9, 30.0]} \\
    SegFactuals (prompted) & \ablcell{36.7}{[22.8, 50.8]} & \ablcell{13.5}{[4.9, 23.8]} & \ablcell{25.1}{[16.9, 33.6]} \\
    \midrule
    \multicolumn{4}{@{}l}{\emph{Robustness}} \\
    Unguided & 19.0 & 1.7 & 10.3 \\
    Best-of-\numBestOfN & 37.9 & 9.8 & 23.9 \\
    Prompt-only & 28.8 & 2.3 & 15.6 \\
    Prompted Best-of-\numBestOfN & 49.3 & 7.0 & 28.1 \\
    PGD, $8/255$ & 96.8 & 97.9 & 97.4 \\
    PGD, $16/255$ & 70.1 & 84.4 & 77.3 \\
    MACE (adapted) & 74.3 & 62.9 & 68.6 \\
    SegFactuals (prompt-free) & 83.3 & 86.6 & 84.9 \\
    SegFactuals (prompted) & 88.7 & 90.1 & 89.4 \\
    \midrule
    \multicolumn{4}{@{}l}{\emph{SSIM on $\supp$}} \\
    Unguided & 0.86 & 0.82 & 0.84 \\
    Best-of-\numBestOfN & 0.86 & 0.82 & 0.84 \\
    Prompt-only & 0.87 & 0.82 & 0.84 \\
    Prompted Best-of-\numBestOfN & 0.87 & 0.83 & 0.85 \\
    PGD, $8/255$ & 0.76 & 0.77 & 0.77 \\
    PGD, $16/255$ & 0.45 & 0.47 & 0.46 \\
    MACE (adapted) & 0.85 & 0.86 & 0.86 \\
    SegFactuals (prompt-free) & 0.84 & 0.76 & 0.80 \\
    SegFactuals (prompted) & 0.86 & 0.76 & 0.81 \\
    \midrule
    \multicolumn{4}{@{}l}{\emph{LPIPS on $\supp$}} \\
    Unguided & 0.46 & 0.46 & 0.46 \\
    Best-of-\numBestOfN & 0.46 & 0.45 & 0.46 \\
    Prompt-only & 0.45 & 0.45 & 0.45 \\
    Prompted Best-of-\numBestOfN & 0.46 & 0.44 & 0.45 \\
    PGD, $8/255$ & 0.32 & 0.31 & 0.32 \\
    PGD, $16/255$ & 0.67 & 0.65 & 0.66 \\
    MACE (adapted) & 0.49 & 0.39 & 0.44 \\
    SegFactuals (prompt-free) & 0.53 & 0.54 & 0.54 \\
    SegFactuals (prompted) & 0.49 & 0.54 & 0.51 \\
  \end{tabular}}
  \caption{\textbf{ISIC 2017, per direction: Transfer, Robustness and similarity} (\%, except SSIM and LPIPS; Transfer with 95\% intervals over queries, the others as means over queries).}
  \label{tab:supp-overlap-isic}
\end{table*}
}
\newcommand{\supRobustTables}{%
\begin{table*}[p]
  \centering
  \scriptsize
  \setlength{\tabcolsep}{3pt}
  \resizebox{\textwidth}{!}{%
  \begin{tabular}{@{}lccccc|cccc@{}}
    & \multicolumn{5}{c|}{Coverage (\%)} & \multicolumn{4}{c}{Change of Coverage (points)} \\
    Method & None & JPEG & Blur & Rescale & VAE & JPEG & Blur & Rescale & VAE \\
    \midrule
    \multicolumn{10}{@{}l}{\emph{Explained segmenter}} \\
    Unguided & \ablcell{8.1}{[4.6, 12.1]} & \ablcell{8.3}{[4.7, 12.3]} & \ablcell{8.3}{[4.8, 12.3]} & \ablcell{8.3}{[4.8, 12.3]} & \ablcell{8.0}{[4.5, 12.0]} & \ablcell{$+$0.2}{[$-$0.1, 0.6]} & \ablcell{$+$0.2}{[$-$0.2, 0.6]} & \ablcell{$+$0.2}{[$-$0.1, 0.6]} & \ablcell{$-$0.1}{[$-$0.2, 0.1]} \\
    Best-of-\numBestOfN & \ablcell{16.2}{[11.8, 21.0]} & \ablcell{16.2}{[11.8, 21.0]} & \ablcell{17.4}{[12.9, 22.3]} & \ablcell{17.4}{[12.7, 22.2]} & \ablcell{16.3}{[11.8, 21.1]} & \ablcell{$+$0.0}{[$-$0.4, 0.5]} & \ablcell{$+$1.2}{[0.4, 2.3]} & \ablcell{$+$1.2}{[0.3, 2.3]} & \ablcell{$+$0.1}{[$-$0.2, 0.3]} \\
    Prompt-only & \ablcell{14.0}{[9.8, 18.4]} & \ablcell{14.3}{[10.2, 18.6]} & \ablcell{15.1}{[10.8, 19.5]} & \ablcell{15.5}{[11.1, 20.0]} & \ablcell{14.1}{[10.0, 18.5]} & \ablcell{$+$0.3}{[$-$0.9, 1.5]} & \ablcell{$+$1.1}{[$-$0.2, 2.5]} & \ablcell{$+$1.5}{[0.2, 2.9]} & \ablcell{$+$0.1}{[$-$0.4, 0.8]} \\
    Prompted Best-of-\numBestOfN & \ablcell{24.5}{[19.5, 29.5]} & \ablcell{24.7}{[20.0, 29.5]} & \ablcell{24.7}{[19.9, 29.5]} & \ablcell{24.9}{[20.1, 29.6]} & \ablcell{24.4}{[19.6, 29.3]} & \ablcell{$+$0.2}{[$-$0.8, 1.4]} & \ablcell{$+$0.2}{[$-$0.8, 1.5]} & \ablcell{$+$0.4}{[$-$0.6, 1.7]} & \ablcell{$-$0.0}{[$-$0.5, 0.5]} \\
    PGD, $8/255$ & \ablcell{96.2}{[95.3, 97.1]} & \ablcell{76.5}{[70.8, 81.9]} & \ablcell{47.3}{[41.0, 53.7]} & \ablcell{51.7}{[45.6, 58.0]} & \ablcell{70.5}{[64.1, 76.6]} & \ablcell{$-$19.7}{[$-$25.3, $-$14.4]} & \ablcell{$-$48.9}{[$-$55.1, $-$42.7]} & \ablcell{$-$44.5}{[$-$50.4, $-$38.5]} & \ablcell{$-$25.7}{[$-$32.0, $-$19.7]} \\
    PGD, $16/255$ & \ablcell{96.4}{[95.4, 97.3]} & \ablcell{91.5}{[88.2, 94.3]} & \ablcell{57.3}{[51.0, 63.5]} & \ablcell{60.3}{[54.2, 66.3]} & \ablcell{74.5}{[68.6, 80.2]} & \ablcell{$-$4.9}{[$-$8.2, $-$2.4]} & \ablcell{$-$39.1}{[$-$45.3, $-$33.0]} & \ablcell{$-$36.1}{[$-$42.1, $-$30.2]} & \ablcell{$-$22.0}{[$-$27.8, $-$16.4]} \\
    OCTET & \ablcell{67.2}{[63.1, 71.2]} & \ablcell{66.4}{[62.3, 70.4]} & \ablcell{66.7}{[62.7, 70.8]} & \ablcell{66.9}{[62.9, 71.0]} & \ablcell{67.0}{[63.0, 71.1]} & \ablcell{$-$0.8}{[$-$1.1, $-$0.5]} & \ablcell{$-$0.5}{[$-$0.6, $-$0.3]} & \ablcell{$-$0.2}{[$-$0.4, $-$0.0]} & \ablcell{$-$0.2}{[$-$0.3, $-$0.0]} \\
    OCTET (hull) & \ablcell{61.0}{[55.6, 66.2]} & \ablcell{57.3}{[52.0, 62.5]} & \ablcell{58.0}{[52.6, 63.2]} & \ablcell{59.6}{[54.4, 64.7]} & \ablcell{60.6}{[55.3, 65.8]} & \ablcell{$-$3.7}{[$-$5.1, $-$2.4]} & \ablcell{$-$2.9}{[$-$4.3, $-$1.8]} & \ablcell{$-$1.4}{[$-$2.2, $-$0.5]} & \ablcell{$-$0.4}{[$-$0.6, $-$0.1]} \\
    MACE (adapted) & \ablcell{72.4}{[68.3, 76.3]} & \ablcell{64.4}{[59.7, 69.0]} & \ablcell{65.8}{[61.3, 70.1]} & \ablcell{66.0}{[61.5, 70.3]} & \ablcell{70.2}{[66.0, 74.3]} & \ablcell{$-$8.0}{[$-$10.5, $-$5.7]} & \ablcell{$-$6.6}{[$-$8.7, $-$4.8]} & \ablcell{$-$6.5}{[$-$8.6, $-$4.6]} & \ablcell{$-$2.2}{[$-$3.1, $-$1.5]} \\
    SegFactuals (prompt-free) & \ablcell{76.8}{[72.4, 80.8]} & \ablcell{73.9}{[69.0, 78.5]} & \ablcell{73.5}{[68.5, 78.1]} & \ablcell{73.6}{[68.6, 78.3]} & \ablcell{76.1}{[71.7, 80.2]} & \ablcell{$-$2.9}{[$-$4.9, $-$1.3]} & \ablcell{$-$3.3}{[$-$5.3, $-$1.9]} & \ablcell{$-$3.2}{[$-$5.2, $-$1.6]} & \ablcell{$-$0.6}{[$-$1.1, $-$0.2]} \\
    SegFactuals (prompted) & \ablcell{79.8}{[75.8, 83.6]} & \ablcell{78.4}{[74.2, 82.4]} & \ablcell{78.6}{[74.4, 82.6]} & \ablcell{78.9}{[74.8, 82.8]} & \ablcell{79.5}{[75.5, 83.3]} & \ablcell{$-$1.5}{[$-$2.8, $-$0.4]} & \ablcell{$-$1.2}{[$-$2.0, $-$0.4]} & \ablcell{$-$0.9}{[$-$1.6, $-$0.2]} & \ablcell{$-$0.4}{[$-$0.6, $-$0.0]} \\
    \midrule
    \multicolumn{10}{@{}l}{\emph{Independent segmenter}} \\
    Unguided & \ablcell{7.3}{[3.8, 11.2]} & \ablcell{7.2}{[3.6, 11.1]} & \ablcell{7.5}{[4.0, 11.4]} & \ablcell{7.5}{[4.0, 11.4]} & \ablcell{6.9}{[3.4, 10.8]} & \ablcell{$-$0.1}{[$-$1.2, 0.9]} & \ablcell{$+$0.2}{[$-$0.3, 1.1]} & \ablcell{$+$0.3}{[$-$0.4, 1.2]} & \ablcell{$-$0.3}{[$-$1.5, 0.6]} \\
    Best-of-\numBestOfN & \ablcell{7.6}{[4.3, 11.6]} & \ablcell{10.0}{[6.0, 14.6]} & \ablcell{11.3}{[7.2, 15.7]} & \ablcell{11.1}{[7.1, 15.4]} & \ablcell{9.1}{[5.5, 13.2]} & \ablcell{$+$2.4}{[0.2, 5.0]} & \ablcell{$+$3.6}{[1.3, 6.5]} & \ablcell{$+$3.4}{[1.2, 6.1]} & \ablcell{$+$1.4}{[$-$0.6, 3.9]} \\
    Prompt-only & \ablcell{15.4}{[10.8, 20.2]} & \ablcell{14.4}{[9.9, 19.2]} & \ablcell{16.0}{[11.2, 21.0]} & \ablcell{13.1}{[8.7, 17.8]} & \ablcell{13.1}{[8.6, 17.8]} & \ablcell{$-$0.9}{[$-$3.8, 1.8]} & \ablcell{$+$0.6}{[$-$1.6, 3.1]} & \ablcell{$-$2.2}{[$-$5.0, 0.1]} & \ablcell{$-$2.3}{[$-$4.9, $-$0.3]} \\
    Prompted Best-of-\numBestOfN & \ablcell{22.5}{[17.5, 27.7]} & \ablcell{22.9}{[17.9, 28.0]} & \ablcell{23.3}{[18.2, 28.7]} & \ablcell{22.4}{[17.3, 27.6]} & \ablcell{22.3}{[17.3, 27.4]} & \ablcell{$+$0.4}{[$-$1.3, 2.2]} & \ablcell{$+$0.8}{[$-$0.9, 2.9]} & \ablcell{$-$0.1}{[$-$1.3, 1.1]} & \ablcell{$-$0.3}{[$-$1.1, 0.6]} \\
    PGD, $8/255$ & \ablcell{7.8}{[3.5, 12.9]} & \ablcell{12.0}{[6.9, 17.7]} & \ablcell{11.5}{[6.8, 16.9]} & \ablcell{10.4}{[5.7, 15.8]} & \ablcell{9.4}{[5.0, 14.4]} & \ablcell{$+$4.2}{[1.0, 7.9]} & \ablcell{$+$3.7}{[0.8, 7.0]} & \ablcell{$+$2.6}{[$-$0.1, 5.7]} & \ablcell{$+$1.6}{[$-$1.5, 4.6]} \\
    PGD, $16/255$ & \ablcell{9.5}{[4.8, 14.8]} & \ablcell{13.0}{[8.1, 18.3]} & \ablcell{15.5}{[10.2, 21.2]} & \ablcell{15.4}{[10.0, 21.3]} & \ablcell{12.4}{[7.6, 17.6]} & \ablcell{$+$3.5}{[$-$0.3, 7.5]} & \ablcell{$+$6.0}{[1.8, 10.6]} & \ablcell{$+$5.9}{[2.1, 10.2]} & \ablcell{$+$2.9}{[$-$1.5, 7.5]} \\
    OCTET & \ablcell{19.8}{[16.3, 23.5]} & \ablcell{20.1}{[16.3, 24.2]} & \ablcell{20.5}{[16.9, 24.4]} & \ablcell{22.4}{[18.6, 26.4]} & \ablcell{19.7}{[16.2, 23.5]} & \ablcell{$+$0.3}{[$-$1.5, 2.1]} & \ablcell{$+$0.7}{[$-$0.7, 2.0]} & \ablcell{$+$2.6}{[0.5, 4.8]} & \ablcell{$-$0.1}{[$-$1.0, 0.9]} \\
    OCTET (hull) & \ablcell{21.1}{[15.1, 27.5]} & \ablcell{16.2}{[10.5, 22.5]} & \ablcell{18.6}{[12.6, 25.1]} & \ablcell{18.4}{[12.7, 24.7]} & \ablcell{18.6}{[13.0, 24.8]} & \ablcell{$-$4.9}{[$-$9.9, 0.0]} & \ablcell{$-$2.5}{[$-$6.5, 1.3]} & \ablcell{$-$2.8}{[$-$7.1, 1.4]} & \ablcell{$-$2.5}{[$-$6.0, 0.9]} \\
    MACE (adapted) & \ablcell{19.8}{[14.5, 25.5]} & \ablcell{22.3}{[16.6, 28.6]} & \ablcell{19.7}{[14.5, 25.3]} & \ablcell{21.9}{[16.3, 27.9]} & \ablcell{19.4}{[14.4, 24.9]} & \ablcell{$+$2.5}{[$-$2.3, 7.5]} & \ablcell{$-$0.1}{[$-$2.5, 2.2]} & \ablcell{$+$2.0}{[$-$1.3, 5.5]} & \ablcell{$-$0.4}{[$-$3.1, 2.0]} \\
    SegFactuals (prompt-free) & \ablcell{46.3}{[39.8, 53.0]} & \ablcell{50.6}{[44.3, 56.9]} & \ablcell{45.0}{[38.6, 51.6]} & \ablcell{45.5}{[38.8, 52.5]} & \ablcell{44.4}{[38.1, 50.9]} & \ablcell{$+$4.2}{[0.0, 8.6]} & \ablcell{$-$1.4}{[$-$4.1, 1.1]} & \ablcell{$-$0.9}{[$-$4.4, 2.5]} & \ablcell{$-$1.9}{[$-$5.4, 1.1]} \\
    SegFactuals (prompted) & \ablcell{54.8}{[49.0, 60.6]} & \ablcell{54.9}{[48.8, 61.1]} & \ablcell{53.6}{[47.4, 59.7]} & \ablcell{51.8}{[45.8, 57.6]} & \ablcell{53.2}{[47.2, 59.2]} & \ablcell{$+$0.1}{[$-$4.3, 4.5]} & \ablcell{$-$1.3}{[$-$5.2, 2.9]} & \ablcell{$-$3.1}{[$-$7.2, 0.8]} & \ablcell{$-$1.7}{[$-$4.2, 0.5]} \\
  \end{tabular}}
  \caption{\textbf{Cityscapes, robustness per transformation}, with 95\% intervals. Robust.\ in Tab.~1 of the main paper is the mean of the four transformed Coverages of the explained segmenter.}
  \label{tab:supp-robust-city}
\end{table*}

\begin{table*}[p]
  \centering
  \scriptsize
  \setlength{\tabcolsep}{3pt}
  \resizebox{\textwidth}{!}{%
  \begin{tabular}{@{}lccccc|cccc@{}}
    & \multicolumn{5}{c|}{Coverage (\%)} & \multicolumn{4}{c}{Change of Coverage (points)} \\
    Method & None & JPEG & Blur & Rescale & VAE & JPEG & Blur & Rescale & VAE \\
    \midrule
    \multicolumn{10}{@{}l}{\emph{Explained segmenter}} \\
    Unguided & \ablcell{3.6}{[1.1, 6.5]} & \ablcell{2.9}{[0.7, 5.5]} & \ablcell{3.9}{[1.2, 6.9]} & \ablcell{4.4}{[1.5, 7.8]} & \ablcell{3.9}{[1.2, 6.9]} & \ablcell{$-$0.7}{[$-$1.7, $-$0.0]} & \ablcell{$+$0.2}{[$-$0.3, 0.9]} & \ablcell{$+$0.8}{[$-$0.2, 2.3]} & \ablcell{$+$0.3}{[0.0, 0.6]} \\
    Best-of-\numBestOfN & \ablcell{10.0}{[5.5, 14.8]} & \ablcell{8.6}{[4.6, 13.1]} & \ablcell{10.3}{[5.8, 15.1]} & \ablcell{10.5}{[6.1, 15.2]} & \ablcell{10.3}{[5.8, 15.0]} & \ablcell{$-$1.4}{[$-$3.7, 0.6]} & \ablcell{$+$0.3}{[$-$1.6, 1.7]} & \ablcell{$+$0.5}{[$-$1.2, 2.1]} & \ablcell{$+$0.3}{[$-$0.7, 1.3]} \\
    Prompt-only & \ablcell{15.8}{[10.3, 21.7]} & \ablcell{15.7}{[10.3, 21.6]} & \ablcell{16.9}{[11.3, 23.0]} & \ablcell{17.3}{[11.6, 23.6]} & \ablcell{16.0}{[10.5, 22.0]} & \ablcell{$-$0.0}{[$-$1.1, 1.3]} & \ablcell{$+$1.1}{[$-$0.4, 2.8]} & \ablcell{$+$1.6}{[$-$0.2, 3.5]} & \ablcell{$+$0.2}{[$-$0.1, 0.7]} \\
    Prompted Best-of-\numBestOfN & \ablcell{31.7}{[24.8, 38.8]} & \ablcell{30.3}{[23.5, 37.2]} & \ablcell{32.2}{[25.1, 39.2]} & \ablcell{31.6}{[24.6, 38.8]} & \ablcell{30.9}{[24.0, 38.0]} & \ablcell{$-$1.5}{[$-$3.4, 0.1]} & \ablcell{$+$0.5}{[$-$0.8, 1.8]} & \ablcell{$-$0.1}{[$-$1.9, 1.7]} & \ablcell{$-$0.8}{[$-$2.1, 0.1]} \\
    PGD, $8/255$ & \ablcell{89.6}{[86.4, 92.7]} & \ablcell{17.1}{[11.4, 23.2]} & \ablcell{23.6}{[17.3, 30.4]} & \ablcell{15.2}{[9.5, 21.3]} & \ablcell{19.7}{[13.8, 25.8]} & \ablcell{$-$72.5}{[$-$78.8, $-$66.0]} & \ablcell{$-$66.0}{[$-$72.8, $-$58.9]} & \ablcell{$-$74.5}{[$-$80.7, $-$67.8]} & \ablcell{$-$70.0}{[$-$76.4, $-$63.2]} \\
    PGD, $16/255$ & \ablcell{94.8}{[92.5, 96.5]} & \ablcell{38.0}{[31.1, 44.8]} & \ablcell{42.3}{[35.3, 49.2]} & \ablcell{20.6}{[14.2, 27.4]} & \ablcell{34.8}{[27.9, 41.7]} & \ablcell{$-$56.8}{[$-$63.8, $-$49.9]} & \ablcell{$-$52.4}{[$-$59.6, $-$45.5]} & \ablcell{$-$74.1}{[$-$80.4, $-$67.2]} & \ablcell{$-$59.9}{[$-$66.8, $-$53.0]} \\
    MACE (adapted) & \ablcell{64.2}{[58.7, 69.6]} & \ablcell{52.8}{[46.4, 59.2]} & \ablcell{54.2}{[47.6, 60.8]} & \ablcell{44.2}{[37.1, 51.4]} & \ablcell{55.3}{[48.9, 61.6]} & \ablcell{$-$11.4}{[$-$15.4, $-$7.8]} & \ablcell{$-$10.0}{[$-$14.1, $-$6.2]} & \ablcell{$-$20.0}{[$-$25.6, $-$14.5]} & \ablcell{$-$8.9}{[$-$12.7, $-$5.5]} \\
    SegFactuals (prompt-free) & \ablcell{70.1}{[64.5, 75.6]} & \ablcell{69.3}{[63.8, 74.9]} & \ablcell{68.7}{[63.2, 74.0]} & \ablcell{66.5}{[61.0, 71.9]} & \ablcell{69.8}{[64.3, 75.3]} & \ablcell{$-$0.8}{[$-$2.4, 1.1]} & \ablcell{$-$1.4}{[$-$3.8, 0.9]} & \ablcell{$-$3.6}{[$-$7.1, $-$0.4]} & \ablcell{$-$0.3}{[$-$1.6, 1.3]} \\
    SegFactuals (prompted) & \ablcell{77.1}{[72.1, 81.9]} & \ablcell{75.9}{[70.7, 80.9]} & \ablcell{75.2}{[70.1, 80.0]} & \ablcell{73.0}{[67.5, 78.2]} & \ablcell{76.2}{[71.1, 81.1]} & \ablcell{$-$1.2}{[$-$2.2, $-$0.3]} & \ablcell{$-$1.9}{[$-$2.8, $-$1.1]} & \ablcell{$-$4.1}{[$-$6.7, $-$1.9]} & \ablcell{$-$0.9}{[$-$1.6, $-$0.3]} \\
    \midrule
    \multicolumn{10}{@{}l}{\emph{Independent segmenter}} \\
    Unguided & \ablcell{3.5}{[0.9, 6.9]} & \ablcell{2.7}{[0.1, 5.3]} & \ablcell{3.7}{[0.9, 7.0]} & \ablcell{3.6}{[0.9, 6.9]} & \ablcell{3.5}{[0.9, 6.9]} & \ablcell{$-$0.9}{[$-$2.6, 0.0]} & \ablcell{$+$0.2}{[$-$2.5, 2.9]} & \ablcell{$+$0.1}{[$-$2.6, 2.8]} & \ablcell{$+$0.0}{[$-$0.0, 0.1]} \\
    Best-of-\numBestOfN & \ablcell{8.2}{[3.7, 12.9]} & \ablcell{8.2}{[3.7, 12.9]} & \ablcell{7.3}{[3.0, 11.8]} & \ablcell{7.4}{[3.0, 11.9]} & \ablcell{8.2}{[3.7, 13.0]} & \ablcell{$-$0.0}{[$-$2.6, 2.6]} & \ablcell{$-$0.8}{[$-$2.6, 0.1]} & \ablcell{$-$0.8}{[$-$2.6, 0.1]} & \ablcell{$+$0.0}{[$-$0.0, 0.1]} \\
    Prompt-only & \ablcell{18.9}{[12.8, 25.4]} & \ablcell{19.8}{[13.5, 26.4]} & \ablcell{18.9}{[12.8, 25.4]} & \ablcell{19.8}{[13.5, 26.4]} & \ablcell{20.6}{[14.1, 27.5]} & \ablcell{$+$0.9}{[$-$0.3, 2.9]} & \ablcell{$-$0.0}{[$-$0.1, 0.1]} & \ablcell{$+$0.8}{[$-$0.3, 2.9]} & \ablcell{$+$1.7}{[$-$0.0, 4.3]} \\
    Prompted Best-of-\numBestOfN & \ablcell{33.5}{[26.4, 40.6]} & \ablcell{32.4}{[25.4, 39.5]} & \ablcell{31.8}{[24.9, 38.8]} & \ablcell{31.8}{[24.9, 38.8]} & \ablcell{33.5}{[26.4, 40.8]} & \ablcell{$-$1.1}{[$-$2.8, $-$0.0]} & \ablcell{$-$1.7}{[$-$4.3, 0.2]} & \ablcell{$-$1.7}{[$-$4.2, 0.2]} & \ablcell{$+$0.0}{[$-$3.3, 3.4]} \\
    PGD, $8/255$ & \ablcell{4.9}{[1.3, 8.8]} & \ablcell{1.9}{[0.0, 4.8]} & \ablcell{0.0}{[0.0, 0.0]} & \ablcell{0.0}{[0.0, 0.0]} & \ablcell{1.9}{[0.0, 4.7]} & \ablcell{$-$2.9}{[$-$5.9, $-$0.2]} & \ablcell{$-$4.9}{[$-$8.7, $-$1.2]} & \ablcell{$-$4.9}{[$-$8.7, $-$1.2]} & \ablcell{$-$3.0}{[$-$6.7, $-$0.1]} \\
    PGD, $16/255$ & \ablcell{9.9}{[5.0, 15.3]} & \ablcell{2.2}{[0.1, 5.1]} & \ablcell{1.7}{[0.0, 4.3]} & \ablcell{2.0}{[0.0, 4.9]} & \ablcell{6.5}{[2.5, 11.1]} & \ablcell{$-$7.8}{[$-$12.6, $-$3.4]} & \ablcell{$-$8.3}{[$-$13.2, $-$3.9]} & \ablcell{$-$8.0}{[$-$12.9, $-$3.6]} & \ablcell{$-$3.5}{[$-$6.8, $-$0.7]} \\
    MACE (adapted) & \ablcell{20.8}{[15.1, 26.6]} & \ablcell{22.0}{[16.0, 28.1]} & \ablcell{19.4}{[13.4, 25.7]} & \ablcell{17.9}{[12.2, 24.1]} & \ablcell{21.5}{[15.5, 27.8]} & \ablcell{$+$1.2}{[$-$0.5, 3.6]} & \ablcell{$-$1.4}{[$-$5.9, 3.4]} & \ablcell{$-$2.8}{[$-$7.8, 2.0]} & \ablcell{$+$0.7}{[$-$2.5, 4.1]} \\
    SegFactuals (prompt-free) & \ablcell{43.9}{[36.5, 51.4]} & \ablcell{45.0}{[37.4, 52.4]} & \ablcell{43.2}{[36.0, 50.4]} & \ablcell{42.0}{[34.5, 49.5]} & \ablcell{43.8}{[36.5, 51.1]} & \ablcell{$+$1.1}{[$-$1.7, 4.0]} & \ablcell{$-$0.7}{[$-$4.8, 3.6]} & \ablcell{$-$1.9}{[$-$7.0, 3.1]} & \ablcell{$-$0.0}{[$-$3.4, 3.3]} \\
    SegFactuals (prompted) & \ablcell{58.8}{[52.1, 65.2]} & \ablcell{57.4}{[50.3, 64.0]} & \ablcell{58.3}{[51.4, 64.8]} & \ablcell{55.8}{[48.3, 62.9]} & \ablcell{59.0}{[52.4, 65.4]} & \ablcell{$-$1.5}{[$-$4.9, 1.6]} & \ablcell{$-$0.6}{[$-$3.4, 2.2]} & \ablcell{$-$3.1}{[$-$6.9, 0.5]} & \ablcell{$+$0.2}{[$-$2.0, 2.6]} \\
  \end{tabular}}
  \caption{\textbf{COCO-Stuff, robustness per transformation}, with 95\% intervals. Robust.\ in Tab.~2 of the main paper is the mean of the four transformed Coverages of the explained segmenter.}
  \label{tab:supp-robust-coco}
\end{table*}

\begin{table*}[p]
  \centering
  \scriptsize
  \setlength{\tabcolsep}{3pt}
  \resizebox{\textwidth}{!}{%
  \begin{tabular}{@{}lccccc|cccc@{}}
    & \multicolumn{5}{c|}{Coverage (\%)} & \multicolumn{4}{c}{Change of Coverage (points)} \\
    Method & None & JPEG & Blur & Rescale & VAE & JPEG & Blur & Rescale & VAE \\
    \midrule
    \multicolumn{10}{@{}l}{\emph{Explained segmenter}} \\
    Unguided & \ablcell{10.2}{[5.7, 15.4]} & \ablcell{10.3}{[5.7, 15.6]} & \ablcell{10.4}{[5.8, 15.7]} & \ablcell{10.3}{[5.7, 15.6]} & \ablcell{10.3}{[5.8, 15.6]} & \ablcell{$+$0.2}{[$-$0.1, 0.5]} & \ablcell{$+$0.2}{[$-$0.1, 0.6]} & \ablcell{$+$0.1}{[$-$0.0, 0.4]} & \ablcell{$+$0.2}{[$-$0.3, 0.6]} \\
    Best-of-\numBestOfN & \ablcell{24.2}{[18.3, 30.4]} & \ablcell{23.5}{[17.8, 29.6]} & \ablcell{24.0}{[18.0, 30.4]} & \ablcell{24.0}{[18.1, 30.3]} & \ablcell{23.9}{[18.0, 30.0]} & \ablcell{$-$0.7}{[$-$1.3, $-$0.1]} & \ablcell{$-$0.2}{[$-$0.8, 0.5]} & \ablcell{$-$0.2}{[$-$0.5, 0.3]} & \ablcell{$-$0.3}{[$-$0.8, 0.1]} \\
    Prompt-only & \ablcell{15.5}{[10.6, 20.8]} & \ablcell{16.0}{[10.9, 21.4]} & \ablcell{15.4}{[10.4, 20.8]} & \ablcell{15.2}{[10.3, 20.5]} & \ablcell{15.7}{[10.7, 21.1]} & \ablcell{$+$0.5}{[$-$0.3, 1.8]} & \ablcell{$-$0.1}{[$-$0.5, 0.4]} & \ablcell{$-$0.3}{[$-$0.5, 0.0]} & \ablcell{$+$0.3}{[$-$0.2, 0.8]} \\
    Prompted Best-of-\numBestOfN & \ablcell{28.5}{[23.1, 34.1]} & \ablcell{28.1}{[22.7, 33.7]} & \ablcell{27.8}{[22.3, 33.4]} & \ablcell{28.2}{[22.8, 33.9]} & \ablcell{28.4}{[23.1, 33.9]} & \ablcell{$-$0.4}{[$-$1.3, 0.5]} & \ablcell{$-$0.7}{[$-$1.5, $-$0.1]} & \ablcell{$-$0.3}{[$-$0.8, 0.2]} & \ablcell{$-$0.1}{[$-$0.5, 0.4]} \\
    PGD, $8/255$ & \ablcell{99.6}{[99.4, 99.8]} & \ablcell{97.6}{[96.3, 98.6]} & \ablcell{97.4}{[96.4, 98.3]} & \ablcell{97.3}{[96.2, 98.2]} & \ablcell{97.2}{[96.0, 98.2]} & \ablcell{$-$2.0}{[$-$3.2, $-$1.1]} & \ablcell{$-$2.2}{[$-$3.1, $-$1.4]} & \ablcell{$-$2.3}{[$-$3.3, $-$1.4]} & \ablcell{$-$2.4}{[$-$3.5, $-$1.5]} \\
    PGD, $16/255$ & \ablcell{93.9}{[90.9, 96.7]} & \ablcell{81.9}{[72.6, 90.3]} & \ablcell{73.8}{[63.3, 84.0]} & \ablcell{77.3}{[67.5, 86.5]} & \ablcell{76.1}{[65.7, 85.9]} & \ablcell{$-$12.1}{[$-$20.2, $-$4.7]} & \ablcell{$-$20.1}{[$-$29.1, $-$11.7]} & \ablcell{$-$16.6}{[$-$24.3, $-$9.7]} & \ablcell{$-$17.9}{[$-$25.9, $-$10.4]} \\
    MACE (adapted) & \ablcell{70.0}{[65.1, 74.6]} & \ablcell{67.3}{[62.3, 72.1]} & \ablcell{69.4}{[64.4, 74.1]} & \ablcell{68.9}{[63.9, 73.7]} & \ablcell{68.8}{[63.7, 73.6]} & \ablcell{$-$2.7}{[$-$4.0, $-$1.5]} & \ablcell{$-$0.6}{[$-$1.5, 0.1]} & \ablcell{$-$1.1}{[$-$1.9, $-$0.4]} & \ablcell{$-$1.2}{[$-$2.0, $-$0.6]} \\
    SegFactuals (prompt-free) & \ablcell{84.9}{[81.6, 87.9]} & \ablcell{85.0}{[81.6, 88.0]} & \ablcell{84.9}{[81.5, 87.8]} & \ablcell{84.9}{[81.5, 87.8]} & \ablcell{85.0}{[81.7, 87.9]} & \ablcell{$+$0.0}{[$-$0.2, 0.2]} & \ablcell{$-$0.1}{[$-$0.2, 0.0]} & \ablcell{$-$0.1}{[$-$0.2, 0.0]} & \ablcell{$+$0.1}{[$-$0.1, 0.2]} \\
    SegFactuals (prompted) & \ablcell{89.5}{[87.1, 91.7]} & \ablcell{89.4}{[87.1, 91.6]} & \ablcell{89.4}{[87.0, 91.6]} & \ablcell{89.3}{[87.0, 91.6]} & \ablcell{89.4}{[87.0, 91.6]} & \ablcell{$-$0.0}{[$-$0.5, 0.4]} & \ablcell{$-$0.1}{[$-$0.2, 0.0]} & \ablcell{$-$0.1}{[$-$0.3, 0.0]} & \ablcell{$-$0.1}{[$-$0.2, 0.1]} \\
  \end{tabular}}
  \caption{\textbf{ISIC 2017, robustness per transformation}, with 95\% intervals. Robust.\ in Tab.~3 of the main paper is the mean of the four transformed Coverages of the explained segmenter. ISIC 2017 has no robustness evaluation under the independent segmenter.}
  \label{tab:supp-robust-isic}
\end{table*}
}
\newcommand{\supKddTable}{%
\begin{table*}[t]
  \centering
  \scriptsize
  \setlength{\tabcolsep}{2.5pt}
  \resizebox{\textwidth}{!}{%
  \begin{tabular}{@{}l*{12}{c}@{}}
    & \multicolumn{4}{c}{Cityscapes} & \multicolumn{4}{c}{COCO-Stuff} & \multicolumn{4}{c}{ISIC 2017} \\
    \cmidrule(lr){2-5}\cmidrule(lr){6-9}\cmidrule(l){10-13}
    Method & \shortstack{Cropped\\object} & \shortstack{Diff.\ to\\SegFactuals\\(prompted)} & \shortstack{Full\\image} & \shortstack{Diff.\ to\\SegFactuals\\(prompted)} & \shortstack{Cropped\\object} & \shortstack{Diff.\ to\\SegFactuals\\(prompted)} & \shortstack{Full\\image} & \shortstack{Diff.\ to\\SegFactuals\\(prompted)} & \shortstack{Cropped\\object} & \shortstack{Diff.\ to\\SegFactuals\\(prompted)} & \shortstack{Full\\image} & \shortstack{Diff.\ to\\SegFactuals\\(prompted)} \\
    \midrule
    Original images & 2.15 & \ablcell{$-$2.54}{[$-$3.86, $-$1.23]} & 6.36 & \ablcell{$-$0.16}{[$-$0.40, 0.04]} & $-$0.19 & \ablcell{$-$4.26}{[$-$5.87, $-$2.35]} & 7.24 & \ablcell{$-$3.17}{[$-$4.82, $-$1.64]} & 8.09 & \ablcell{$-$49.26}{[$-$59.01, $-$41.44]} & 7.68 & \ablcell{$-$25.60}{[$-$32.11, $-$19.59]} \\
    Unguided & 2.27 & \ablcell{$-$2.42}{[$-$3.57, $-$1.17]} & 6.18 & \ablcell{$-$0.34}{[$-$0.55, $-$0.14]} & 0.56 & \ablcell{$-$3.52}{[$-$5.04, $-$1.74]} & 6.36 & \ablcell{$-$4.05}{[$-$6.00, $-$2.36]} & 47.96 & \ablcell{$-$9.39}{[$-$18.36, $-$0.54]} & 25.48 & \ablcell{$-$7.79}{[$-$13.68, $-$2.24]} \\
    Best-of-\numBestOfN & 2.25 & \ablcell{$-$2.43}{[$-$3.61, $-$1.20]} & 6.19 & \ablcell{$-$0.32}{[$-$0.56, $-$0.11]} & 0.79 & \ablcell{$-$3.28}{[$-$4.84, $-$1.57]} & 6.79 & \ablcell{$-$3.62}{[$-$5.61, $-$1.95]} & 43.97 & \ablcell{$-$13.39}{[$-$22.55, $-$4.28]} & 24.76 & \ablcell{$-$8.52}{[$-$14.43, $-$2.43]} \\
    Prompt-only & 3.38 & \ablcell{$-$1.31}{[$-$2.45, $-$0.26]} & 6.27 & \ablcell{$-$0.25}{[$-$0.48, $-$0.07]} & 1.01 & \ablcell{$-$3.07}{[$-$4.08, $-$1.77]} & 8.54 & \ablcell{$-$1.88}{[$-$2.84, $-$0.80]} & 46.12 & \ablcell{$-$11.23}{[$-$20.47, $-$3.42]} & 24.09 & \ablcell{$-$9.19}{[$-$14.99, $-$3.65]} \\
    Prompted Best-of-\numBestOfN & 3.16 & \ablcell{$-$1.52}{[$-$2.63, $-$0.53]} & 6.26 & \ablcell{$-$0.26}{[$-$0.51, $-$0.05]} & 0.71 & \ablcell{$-$3.36}{[$-$4.57, $-$2.17]} & 8.72 & \ablcell{$-$1.69}{[$-$2.68, $-$0.70]} & 43.55 & \ablcell{$-$13.80}{[$-$22.70, $-$5.61]} & 23.09 & \ablcell{$-$10.18}{[$-$15.93, $-$4.90]} \\
    \midrule
    PGD, $8/255$ & 5.24 & \ablcell{$+$0.56}{[$-$0.79, 1.96]} & 6.36 & \ablcell{$-$0.15}{[$-$0.41, 0.05]} & 0.17 & \ablcell{$-$3.90}{[$-$5.44, $-$2.11]} & 7.32 & \ablcell{$-$3.09}{[$-$4.75, $-$1.56]} & 8.32 & \ablcell{$-$49.03}{[$-$59.45, $-$41.19]} & 7.42 & \ablcell{$-$25.85}{[$-$32.23, $-$20.00]} \\
    PGD, $16/255$ & 7.95 & \ablcell{$+$3.26}{[1.88, 4.63]} & 6.44 & \ablcell{$-$0.08}{[$-$0.32, 0.12]} & 0.65 & \ablcell{$-$3.43}{[$-$4.94, $-$1.73]} & 7.53 & \ablcell{$-$2.88}{[$-$4.52, $-$1.35]} & 10.26 & \ablcell{$-$47.09}{[$-$57.33, $-$38.87]} & 7.14 & \ablcell{$-$26.14}{[$-$32.44, $-$20.44]} \\
    \midrule
    OCTET & 89.27 & \ablcell{$+$84.59}{[78.58, 89.94]} & 169.87 & \ablcell{$+$163.36}{[154.77, 173.75]} & -- & -- & -- & -- & -- & -- & -- & -- \\
    OCTET (hull) & 16.01 & \ablcell{$+$11.32}{[9.37, 13.15]} & 6.62 & \ablcell{$+$0.10}{[$-$0.15, 0.39]} & -- & -- & -- & -- & -- & -- & -- & -- \\
    MACE (adapted) & 3.65 & \ablcell{$-$1.04}{[$-$2.19, 0.15]} & 6.44 & \ablcell{$-$0.08}{[$-$0.28, 0.11]} & 0.91 & \ablcell{$-$3.16}{[$-$4.53, $-$1.74]} & 8.71 & \ablcell{$-$1.70}{[$-$2.80, $-$0.57]} & 19.10 & \ablcell{$-$38.26}{[$-$48.43, $-$29.18]} & 12.01 & \ablcell{$-$21.26}{[$-$27.19, $-$15.38]} \\
    \midrule
    SegFactuals (prompt-free) & 4.13 & \ablcell{$-$0.56}{[$-$1.35, 0.26]} & 6.55 & \ablcell{$+$0.04}{[$-$0.12, 0.19]} & 5.54 & \ablcell{$+$1.47}{[0.01, 2.84]} & 9.43 & \ablcell{$-$0.98}{[$-$2.40, 0.04]} & 69.77 & \ablcell{$+$12.42}{[3.07, 22.21]} & 38.17 & \ablcell{$+$4.89}{[$-$0.52, 10.98]} \\
    SegFactuals (prompted) & 4.69 & -- & 6.52 & -- & 4.07 & -- & 10.41 & -- & 57.35 & -- & 33.27 & -- \\
  \end{tabular}}
  \caption{\textbf{KDD on cropped objects and full images} (all values multiplied by $10^{5}$; lower is closer to real images). Diff.\ to SegFactuals (prompted): paired difference, method minus SegFactuals (prompted), with 95\% interval over query resamples (fixed reference); a negative value means closer to real images than SegFactuals (prompted). OCTET was run on Cityscapes only.}
  \label{tab:supp-kdd}
\end{table*}
}
\newcommand{\supSeedTable}{%
\begin{table}[t]
  \centering
  \scriptsize
  \setlength{\tabcolsep}{2pt}
  \resizebox{\linewidth}{!}{%
  \begin{tabular}{@{}lccccc@{}}
    & Cov. & $\iouF$ & Transf. & SSIM & LPIPS \\
    \midrule
    Cityscapes & 79.8 / 82.8 / 80.4 & 57.4 / 58.7 / 57.3 & 54.8 / 57.3 / 56.5 & 0.56 / 0.55 / 0.56 & 0.38 / 0.38 / 0.38 \\
    COCO-Stuff & 77.1 / 77.7 / 76.0 & 60.7 / 62.3 / 61.1 & 58.8 / 62.6 / 57.6 & 0.37 / 0.36 / 0.37 & 0.47 / 0.47 / 0.47 \\
    ISIC 2017 & 89.5 / 88.5 / 88.9 & 75.3 / 76.4 / 75.2 & 25.1 / 26.6 / 19.8 & 0.81 / 0.82 / 0.81 & 0.51 / 0.51 / 0.51 \\
  \end{tabular}}
  \caption{\textbf{Seeds.} SegFactuals (prompted) with the seed of the main tables and two further seeds (seed 1 / 2 / 3), all other settings unchanged.}
  \label{tab:supp-seeds}
\end{table}
}
\newcommand{\supAblTable}{%
\begin{table}[t]
  \centering
  \scriptsize
  \setlength{\tabcolsep}{1.2pt}
  \resizebox{\linewidth}{!}{%
  \begin{tabular}{@{}lcccccc@{}}
    & \multicolumn{3}{c}{Cityscapes} & \multicolumn{3}{c}{COCO-Stuff} \\
    \cmidrule(lr){2-4}\cmidrule(l){5-7}
    Variant & $\Delta$Cov. & $\Delta$Transf. & $\Delta$SSIM & $\Delta$Cov. & $\Delta$Transf. & $\Delta$SSIM \\
    \midrule
    w/o validity loss & \ablcell{$-$68.7}{[$-$74.2, $-$62.9]} & \ablcell{$-$43.2}{[$-$49.9, $-$36.3]} & \ablcell{$+$11.4}{[10.2, 12.6]} & \ablcell{$-$62.7}{[$-$69.2, $-$55.8]} & \ablcell{$-$40.8}{[$-$47.7, $-$33.9]} & \ablcell{$+$7.2}{[6.3, 8.2]} \\
    w/o similarity loss & \ablcell{$+$0.4}{[$-$1.9, 2.7]} & \ablcell{$-$0.6}{[$-$5.6, 4.3]} & \ablcell{$-$5.0}{[$-$5.5, $-$4.5]} & \ablcell{$-$2.6}{[$-$5.4, 0.0]} & \ablcell{$-$4.8}{[$-$10.3, 0.8]} & \ablcell{$-$3.7}{[$-$4.0, $-$3.3]} \\
    full noise & \ablcell{$-$0.4}{[$-$3.4, 2.5]} & \ablcell{$+$1.8}{[$-$4.4, 8.2]} & \ablcell{$-$5.6}{[$-$6.7, $-$4.5]} & \ablcell{$-$2.2}{[$-$5.6, 1.1]} & \ablcell{$+$0.6}{[$-$4.9, 6.1]} & \ablcell{$-$5.8}{[$-$6.6, $-$4.9]} \\
    detached denoiser & \ablcell{$+$1.0}{[$-$2.3, 3.9]} & \ablcell{$-$0.3}{[$-$6.3, 5.8]} & \ablcell{$+$2.2}{[1.4, 3.0]} & \ablcell{$-$2.1}{[$-$5.1, 0.8]} & \ablcell{$-$5.4}{[$-$10.9, $-$0.2]} & \ablcell{$+$2.6}{[2.0, 3.2]} \\
    pooling over $\core$ & \ablcell{$+$6.6}{[4.1, 9.0]} & \ablcell{$-$1.0}{[$-$5.7, 3.8]} & \ablcell{$-$0.5}{[$-$1.1, 0.0]} & \ablcell{$+$3.9}{[1.6, 6.1]} & \ablcell{$-$0.1}{[$-$5.1, 4.8]} & \ablcell{$+$0.5}{[0.1, 0.9]} \\
    exact mask & \ablcell{$-$2.9}{[$-$6.4, 0.4]} & \ablcell{$-$8.5}{[$-$14.6, $-$2.2]} & \ablcell{$+$5.5}{[4.3, 6.7]} & \ablcell{$-$7.0}{[$-$11.4, $-$3.1]} & \ablcell{$-$3.2}{[$-$8.3, 1.5]} & \ablcell{$+$8.2}{[7.1, 9.3]} \\
  \end{tabular}}
  \caption{\textbf{Ablations of SegFactuals (prompted).} Each row changes one component (\cref{sec:supp-ablations}); values are the difference to SegFactuals (prompted) in Tabs.~1 and~2 of the main paper, in percentage points (SSIM $\times100$), on the same queries and seeds.
    $\Delta$Cov., $\Delta$Transf.: change in Coverage and Transfer. $\Delta$SSIM: change in SSIM on $\supp$ (exact mask: on $\core$ for both). Positive values mean that the variant scores higher. Brackets: paired 95\% confidence intervals from 10{,}000 bootstrap resamples of the queries.}
  \label{tab:ablations}
\end{table}
}
\newcommand{\supAblFreeTable}{%
\begin{table}[t]
  \centering
  \scriptsize
  \setlength{\tabcolsep}{1.2pt}
  \resizebox{\linewidth}{!}{%
  \begin{tabular}{@{}lcccccc@{}}
    & \multicolumn{3}{c}{Cityscapes} & \multicolumn{3}{c}{COCO-Stuff} \\
    \cmidrule(lr){2-4}\cmidrule(l){5-7}
    Variant & $\Delta$Cov. & $\Delta$Transf. & $\Delta$SSIM & $\Delta$Cov. & $\Delta$Transf. & $\Delta$SSIM \\
    \midrule
    w/o validity loss & \ablcell{$-$69.9}{[$-$75.1, $-$64.3]} & \ablcell{$-$40.9}{[$-$48.1, $-$33.9]} & \ablcell{$+$10.9}{[9.7, 12.0]} & \ablcell{$-$67.0}{[$-$72.7, $-$61.2]} & \ablcell{$-$40.3}{[$-$47.9, $-$32.9]} & \ablcell{$+$6.6}{[5.8, 7.5]} \\
    w/o similarity loss & \ablcell{$+$1.2}{[$-$1.3, 3.8]} & \ablcell{$-$2.8}{[$-$8.6, 3.0]} & \ablcell{$-$5.5}{[$-$6.1, $-$4.9]} & \ablcell{$+$2.4}{[$-$0.1, 5.1]} & \ablcell{$+$5.3}{[0.0, 10.8]} & \ablcell{$-$3.7}{[$-$4.1, $-$3.3]} \\
    full noise & \ablcell{$-$0.2}{[$-$3.1, 2.6]} & \ablcell{$-$0.6}{[$-$6.1, 4.7]} & \ablcell{$-$5.4}{[$-$6.5, $-$4.3]} & \ablcell{$-$3.8}{[$-$7.6, $-$0.2]} & \ablcell{$+$4.6}{[$-$1.4, 10.7]} & \ablcell{$-$5.7}{[$-$6.4, $-$4.9]} \\
    detached denoiser & \ablcell{$+$3.9}{[0.4, 7.1]} & \ablcell{$-$7.0}{[$-$13.5, $-$0.7]} & \ablcell{$+$1.8}{[1.0, 2.7]} & \ablcell{$+$2.5}{[$-$0.4, 5.7]} & \ablcell{$-$0.5}{[$-$7.6, 6.6]} & \ablcell{$+$2.1}{[1.4, 2.7]} \\
    pooling over $\core$ & \ablcell{$+$6.8}{[3.7, 9.6]} & \ablcell{$-$4.2}{[$-$10.6, 2.0]} & \ablcell{$-$1.1}{[$-$1.8, $-$0.3]} & \ablcell{$+$4.3}{[2.4, 6.2]} & \ablcell{$-$4.3}{[$-$9.8, 1.1]} & \ablcell{$+$0.4}{[$-$0.0, 0.8]} \\
    exact mask & \ablcell{$-$3.0}{[$-$6.9, 0.7]} & \ablcell{$-$5.3}{[$-$11.8, 1.1]} & \ablcell{$+$5.4}{[4.4, 6.5]} & \ablcell{$-$1.8}{[$-$5.9, 2.3]} & \ablcell{$+$1.9}{[$-$5.8, 9.5]} & \ablcell{$+$8.6}{[7.4, 9.8]} \\
  \end{tabular}}
  \caption{\textbf{Ablations of SegFactuals (prompt-free).} Each row changes one component (\cref{sec:supp-ablations}); values are the difference to SegFactuals (prompt-free) in Tabs.~1 and~2 of the main paper, in percentage points (SSIM $\times100$), on the same queries and seeds.
    $\Delta$Cov., $\Delta$Transf.: change in Coverage and Transfer. $\Delta$SSIM: change in SSIM on $\supp$ (exact mask: on $\core$ for both). Positive values mean that the variant scores higher. Brackets: paired 95\% confidence intervals from 10{,}000 bootstrap resamples of the queries.}
  \label{tab:ablations-free}
\end{table}
}
\newcommand{\supSwapTable}{%
\begin{table}[t]
  \centering
  \scriptsize
  \setlength{\tabcolsep}{2.2pt}
  \resizebox{\linewidth}{!}{%
  \begin{tabular}{@{}ll*{6}{c}@{}}
    & & \multicolumn{2}{c}{All} & \multicolumn{2}{c}{Truck$\to$car} & \multicolumn{2}{c}{Car$\to$truck} \\
    \cmidrule(lr){3-4}\cmidrule(lr){5-6}\cmidrule(l){7-8}
    Head & Method & Cov. & Intended & Cov. & Intended & Cov. & Intended \\
    \midrule
    Unswapped & Prompt-only & \ablcell{12.3}{[8.3, 16.7]} & \ablcell{16.8}{[9.9, 24.4]} & \ablcell{24.2}{[16.4, 32.9]} & \ablcell{30.5}{[17.9, 44.3]} & \ablcell{0.4}{[0.0, 1.3]} & \ablcell{3.0}{[0.0, 9.1]} \\
     & SegFactuals (prompted) & \ablcell{86.1}{[81.2, 90.2]} & \ablcell{70.7}{[61.5, 79.1]} & \ablcell{91.9}{[89.2, 94.4]} & \ablcell{81.0}{[70.2, 89.8]} & \ablcell{80.2}{[70.9, 88.1]} & \ablcell{60.3}{[45.5, 74.1]} \\
     & SegFactuals (prompt-free) & \ablcell{81.3}{[74.6, 87.5]} & \ablcell{61.0}{[52.9, 69.3]} & \ablcell{92.2}{[89.5, 94.5]} & \ablcell{85.7}{[77.9, 91.2]} & \ablcell{70.4}{[57.3, 82.4]} & \ablcell{36.4}{[21.5, 51.7]} \\
    \midrule
    Swapped & Prompt-only & \ablcell{4.9}{[3.0, 7.0]} & \ablcell{3.7}{[0.7, 8.0]} & \ablcell{9.8}{[6.0, 14.0]} & \ablcell{7.4}{[1.3, 16.0]} & \ablcell{0.1}{[0.0, 0.2]} & \ablcell{0.1}{[0.0, 0.2]} \\
     & SegFactuals (prompted) & \ablcell{82.6}{[76.3, 88.1]} & \ablcell{49.4}{[40.2, 58.5]} & \ablcell{92.8}{[91.2, 94.4]} & \ablcell{72.0}{[59.0, 83.4]} & \ablcell{72.3}{[59.9, 83.2]} & \ablcell{26.8}{[13.7, 41.1]} \\
     & SegFactuals (prompt-free) & \ablcell{83.9}{[77.8, 89.3]} & \ablcell{59.8}{[50.8, 68.8]} & \ablcell{92.4}{[89.8, 94.6]} & \ablcell{81.0}{[71.0, 89.1]} & \ablcell{75.4}{[63.5, 85.8]} & \ablcell{38.6}{[23.3, 54.2]} \\
  \end{tabular}}
  \caption{\textbf{Label swap} (\numSwapN queries, \%, with 95\% intervals). Cov.: Coverage under the respective head, for the requested label. Intended: fraction of the object that the independent segmenter segments as intended, \emph{i.e.}\ with swapped labels for the swapped head. X$\to$Y describes the intended query.}
  \label{tab:swap}
\end{table}
}
\newcommand{\supMtfTable}{%
\begin{table}[t]
  \centering
  \scriptsize
  \setlength{\tabcolsep}{1.6pt}
  \resizebox{\linewidth}{!}{%
  \begin{tabular}{@{}l*{9}{c}@{}}
    & Cov. & $\iouS$ & $\iouF$ & Transf. & Robust. & SSIM & LPIPS & KDD & Time \\
    Method & $\uparrow$ & $\uparrow$ & $\uparrow$ & $\uparrow$ & $\uparrow$ & $\uparrow$ & $\downarrow$ & $\downarrow$ & s \\
    \midrule
    \multicolumn{10}{@{}l}{\textit{Cityscapes}} \\
    Prompt-only & 15.7 & 14.6 & 13.7 & 16.0 & 15.0 & 0.60 & 0.31 & 3.25 & 11 \\
    Unguided & 8.0 & 7.6 & 7.1 & 8.9 & 7.6 & 0.61 & 0.31 & 2.28 & 11 \\
    Best-of-\numBestOfN & 14.9 & 14.5 & 13.7 & 12.5 & 15.0 & 0.61 & 0.31 & 2.24 & 89 \\
    PGD, $8/255$ & 81.4 & 74.5 & 68.6 & 5.2 & 12.3 & 0.86 & 0.15 & 3.33 & 75 \\
    OCTET & 28.2 & 25.4 & 8.1 & 14.7 & 26.9 & 0.36 & 0.77 & 89.03 & 390 \\
    OCTET (hull) & 39.6 & 34.9 & 32.0 & 11.1 & 31.0 & 0.40 & 0.56 & 15.48 & 390 \\
    MACE (adapted) & 66.5 & 62.3 & 58.1 & 11.2 & 48.7 & 0.73 & 0.21 & 3.65 & 487 \\
    SegFactuals (prompt-free) & 64.3 & 59.1 & 54.3 & 24.1 & 59.8 & 0.60 & 0.35 & 3.52 & 102 \\
    SegFactuals (prompted) & 70.4 & 64.0 & 59.6 & 33.5 & 67.4 & 0.59 & 0.35 & 3.96 & 102 \\
    \midrule
    \multicolumn{10}{@{}l}{\textit{COCO-Stuff}} \\
    Prompt-only & 19.3 & 18.4 & 18.1 & 15.7 & 20.7 & 0.38 & 0.38 & -- & 11 \\
    Unguided & 4.5 & 4.4 & 4.3 & 4.1 & 4.2 & 0.39 & 0.38 & -- & 11 \\
    Best-of-\numBestOfN & 14.8 & 14.1 & 14.0 & 7.9 & 12.1 & 0.38 & 0.38 & -- & 87 \\
    PGD, $8/255$ & 89.0 & 81.1 & 75.2 & 1.1 & 7.8 & 0.91 & 0.04 & -- & 30 \\
    MACE (adapted) & 81.7 & 76.9 & 75.0 & 8.6 & 48.2 & 0.65 & 0.24 & -- & 370 \\
    SegFactuals (prompt-free) & 70.3 & 64.7 & 61.5 & 25.3 & 65.7 & 0.39 & 0.42 & -- & 87 \\
    SegFactuals (prompted) & 75.7 & 70.5 & 67.3 & 38.4 & 72.0 & 0.38 & 0.42 & -- & 87 \\
    \midrule
    \multicolumn{10}{@{}l}{\textit{ISIC 2017}} \\
    Prompt-only & 23.4 & 25.7 & 25.5 & 15.4 & 23.3 & 0.85 & 0.46 & 43.12 & 11 \\
    Unguided & 17.9 & 19.6 & 19.6 & 10.6 & 19.0 & 0.85 & 0.46 & 44.83 & 11 \\
    Best-of-\numBestOfN & 40.0 & 39.0 & 37.6 & 10.9 & 39.7 & 0.85 & 0.47 & 46.34 & 86 \\
    PGD, $8/255$ & 83.7 & 78.4 & 68.8 & 34.1 & 70.2 & 0.77 & 0.33 & 5.66 & 34 \\
    MACE (adapted) & 42.3 & 42.3 & 40.4 & 11.1 & 40.7 & 0.80 & 0.51 & 27.74 & 514 \\
    SegFactuals (prompt-free) & 68.1 & 70.5 & 68.5 & 19.9 & 67.8 & 0.80 & 0.54 & 62.56 & 84 \\
    SegFactuals (prompted) & 74.8 & 75.3 & 73.1 & 20.8 & 74.1 & 0.81 & 0.54 & 54.41 & 84 \\
  \end{tabular}}
  \caption{\textbf{Mask2Former as the explained segmenter}. Columns as in Tab.~1 of the main paper; Transfer is measured under the DINOv2-B segmenter of the main tables.
    KDD on Cityscapes is computed on the \numMtfKddN queries shared with Tab.~1 of the main paper and is not reported on COCO-Stuff.}
  \label{tab:supp-m2f}
\end{table}
}
\newcommand{\supFailTable}{%
\begin{table}[t]
  \centering
  \scriptsize
  \setlength{\tabcolsep}{2pt}
  \resizebox{\linewidth}{!}{%
  \begin{tabular}{@{}lccccc@{}}
    & \multicolumn{2}{c}{\shortstack{Coverage of the\\correct class}} & Repair & SSIM & LPIPS \\
    \cmidrule(lr){2-3}
    Method & before & after & & on $\supp$ & on $\supp$ \\
    \midrule
    SegFactuals (prompted) & 18.0$\,\pm\,$20.8 & 86.7$\,\pm\,$12.6 & 93.4$\,\pm\,$9.0 & 0.59$\,\pm\,$0.11 & 0.35$\,\pm\,$0.07 \\
    SegFactuals (prompt-free) & 18.0$\,\pm\,$20.8 & 85.8$\,\pm\,$12.3 & 94.9$\,\pm\,$7.9 & 0.60$\,\pm\,$0.10 & 0.35$\,\pm\,$0.07 \\
  \end{tabular}}
  \caption{\textbf{Cityscapes failures} (\numFailCityN queries, Fig.~6 of the main paper). The query asks for the correct class. Repair: fraction of the originally misclassified pixels of an object that are predicted correctly afterwards (\%). Direction-balanced means over queries, $\pm$ standard deviation over queries.}
  \label{tab:supp-failures}
\end{table}
}
\newcommand{\supAttTable}{%
\begin{table}[t]
  \centering
  \scriptsize
  \setlength{\tabcolsep}{1.2pt}
  \resizebox{\linewidth}{!}{%
  \begin{tabular}{@{}lcccccc@{}}
    & \multicolumn{3}{c}{Deletion AUC$\downarrow$} & \multicolumn{2}{c}{Single-region revert} & Insertion \\
    \cmidrule(lr){2-4}\cmidrule(lr){5-6}\cmidrule(l){7-7}
    Queries & IG & change & random & top & random & top-\numAttInsertK gain \\
    \midrule
    \multicolumn{7}{@{}l}{\emph{SegFactuals (prompted)}} \\
    Cityscapes & \ablcell{27.6}{[24.4, 31.1]} & \ablcell{32.4}{[28.8, 36.1]} & \ablcell{39.3}{[35.7, 42.9]} & \ablcell{3.7}{[2.5, 5.1]} & \ablcell{1.5}{[0.9, 2.2]} & \ablcell{14.1}{[10.2, 18.3]} \\
    COCO-Stuff & \ablcell{22.2}{[19.0, 25.4]} & \ablcell{26.0}{[22.4, 29.5]} & \ablcell{33.9}{[29.7, 37.7]} & \ablcell{8.6}{[5.2, 12.2]} & \ablcell{2.2}{[1.0, 3.9]} & \ablcell{23.2}{[17.3, 29.5]} \\
    Failures & \ablcell{49.8}{[44.5, 55.7]} & \ablcell{53.7}{[47.9, 59.7]} & \ablcell{59.9}{[54.0, 65.5]} & \ablcell{1.3}{[0.6, 2.1]} & \ablcell{0.5}{[0.1, 1.0]} & \ablcell{23.0}{[15.9, 29.9]} \\
    \midrule
    \multicolumn{7}{@{}l}{\emph{SegFactuals (prompt-free)}} \\
    Cityscapes & \ablcell{25.8}{[22.5, 29.2]} & \ablcell{31.2}{[27.3, 35.3]} & \ablcell{36.1}{[32.1, 40.0]} & \ablcell{4.7}{[2.8, 7.2]} & \ablcell{2.1}{[1.1, 3.4]} & \ablcell{10.2}{[6.8, 14.1]} \\
    COCO-Stuff & \ablcell{20.1}{[16.9, 23.2]} & \ablcell{23.5}{[19.9, 26.9]} & \ablcell{29.6}{[25.6, 33.7]} & \ablcell{6.4}{[4.2, 8.7]} & \ablcell{1.8}{[1.1, 2.7]} & \ablcell{14.3}{[9.8, 19.5]} \\
    Failures & \ablcell{46.8}{[40.6, 53.0]} & \ablcell{51.8}{[45.6, 57.9]} & \ablcell{58.5}{[52.4, 64.2]} & \ablcell{2.0}{[1.0, 3.2]} & \ablcell{0.6}{[0.1, 1.2]} & \ablcell{26.1}{[19.8, 33.3]} \\
  \end{tabular}}
  \caption{\textbf{Reverting Edits by Feature Attribution.} All values are in percentage points of target probability, averaged over queries.
    Deletion AUC: the regions are reverted one after another, ordered by IG, by pixel change or at random. A lower AUC means that the target probability drops earlier.
    Single-region revert: loss of target probability when only the top IG region or only a random region of similar area is reverted.
    Insertion: gain of target probability when only the top-\numAttInsertK{} IG regions of the counterfactual are pasted into the original.
    Brackets: 95\% confidence intervals of the mean from \numAttBootstrap bootstrap resamples of the queries.}
  \label{tab:attribution}
\end{table}
}

\renewcommand{\topfraction}{0.6}
\renewcommand{\dbltopfraction}{0.5}
\renewcommand{\bottomfraction}{0.5}
\renewcommand{\textfraction}{0.35}
\renewcommand{\floatpagefraction}{0.55}
\renewcommand{\dblfloatpagefraction}{0.55}
\setcounter{topnumber}{1}
\setcounter{dbltopnumber}{1}
\setcounter{totalnumber}{1}
\makeatletter
\NewCommandCopy\maincite\cite
\DeclareRobustCommand{\cite}[1]{%
  \begingroup
  \def\supp@keys{}%
  \edef\supp@in{\zap@space#1 \@empty}%
  \@for\supp@k:=\supp@in\do{%
    \ifx\supp@keys\@empty\edef\supp@keys{supp:\supp@k}\else\edef\supp@keys{\supp@keys,supp:\supp@k}\fi}%
  \@fileswfalse %
  \expandafter\maincite\expandafter{\supp@keys}%
  \endgroup}
\makeatother

\begin{center}
\fbox{\parbox{0.94\linewidth}{\small
\textbf{Code.} The code is available at \url{https://github.com/XITASO/SegFactuals}.}}
\end{center}

\noindent All results in this supplement use the settings of the main tables for both variants of SegFactuals, and the metric definitions of Sec.~5 of the main paper.

\section{Implementation details}
\label{sec:supp-impl}

\paragraph{Crop and resolution.}
FLUX~\cite{bfl2024fluxfill} works best near its native resolution of about $1024^2$ pixels, for which we use five aspect ratios ($1024\times1024$, $1152\times896$, $1216\times832$, $1344\times768$ and $1536\times640$, each in landscape or portrait format), while many Cityscapes~\cite{cordts2016cityscapes} objects are small.
We therefore crop rectangles around the object within our object-level queries and edit only this crop.
The rectangle is the object's bounding box enlarged by $\max(160\,\text{px},\,0.6\,\ell)$ on every side, where $\ell$ is the longer box side. 
We clip the rectangle to the image borders and resize it to the one of these resolutions with the closest aspect ratio.
The crop is internal only: the explained segmenter always sees the full scene, resized to $1024\times1024$ in both guidance and evaluation.

\paragraph{Object classes.}
The convex hull excludes pixels that the explained segmenter originally assigns to another object class (Sec.~4.1 of the main paper).
On Cityscapes, the object classes are pole, traffic light, traffic sign, person, rider, car, truck, bus, train, motorcycle and bicycle. The remaining eight classes (road, sidewalk, building, wall, fence, vegetation, terrain and sky) are background.
On COCO-Stuff, the object classes are the 80 \emph{thing} classes, and the 91 \emph{stuff} classes are background.
On ISIC 2017, each image contains a single lesion, so nothing is removed from the hull.

\paragraph{Sampler.}
We use the \textit{Diffusers} API~\cite{vonplaten2022diffusers}. 
Here, our starting noise level corresponds to a nominal strength of \numSupStrength at \numSupStepsNominal nominal steps.
Because of FLUX's shifted noise schedule~\cite{esser2024sd3}, this gives an actual level of $\sigma_0\in[\numSupSigmaMin,\numSupSigmaMax]$ and \numSupStepsActual executed denoising steps.
Guidance is active with constant weight for $\sigma\in[\numSupGuideLow,\numSupGuideHigh]$, which covers \numSupStepsGuided of these steps. The last step is unguided.
The gradient includes the Jacobian of the current denoising step. The sampling trajectory is not unrolled.

\paragraph{Prompts.} While SegFactuals (prompt-free) use empty prompts, \emph{SegFactuals (prompted)} use target prompts. 
The prompts follow the template ``a photo of a \{target\}''.
On Cityscapes, \{target\} is ``car'', ``truck'', ``bicycle'', ``motorcycle'', ``pedestrian walking'' or ``person riding a bicycle or motorcycle''.
On COCO-Stuff~\cite{caesar2018cocostuff}, it is the literal class name: dog, cat, horse, cow, zebra, bus, truck, couch or chair.
On ISIC 2017~\cite{codella2018skin}, it is ``a dermoscopy image of a benign mole'' or ``a dermoscopy image of a melanoma'', which replaces the whole template.
\Cref{tab:supp-settings} summarises the default settings of SegFactuals.

\begin{table}[h]
  \centering
  \footnotesize
  \begin{tabular}{@{}ll@{}}
    Setting & Value \\
    \midrule
    Generator & FLUX.1 Fill [dev]~\cite{bfl2024fluxfill} (frozen) \\
    Prompt & target class (prompt-free variant: empty) \\
    Distilled guidance & \numSupGuidance \\
    Starting noise level $\sigma_0$ & \numSupSigmaMin--\numSupSigmaMax \\
    Executed / guided steps & \numSupStepsActual{} / \numSupStepsGuided \\
    Correction strength $\eta$ & \sxEta \\
    Similarity weight $\lambda_{\text{sim}}$ & \numSupSim \\
    Pooling & top \numSupPool\% of the object \\
    Feather radius & \numSupFeather\,px \\
    Seed & one fixed seed per query \\
    Time per counterfactual & \numTabCityTgtPTime\,s / \numTabCocoTgtPTime\,s / \numTabIsicTgtPTime\,s \\
  \end{tabular}
  \caption{Default settings of SegFactuals, identical on all datasets and for both variants. All settings were selected on a disjoint development set and fixed before evaluation. Time: Cityscapes / COCO-Stuff / ISIC 2017.}
  \label{tab:supp-settings}
\end{table}

\paragraph{Gradient-free baselines.}
To test whether an inpainter alone is sufficient for segmentation counterfactual explanations, we use four baselines that run the generator and sampler of SegFactuals without guidance through the gradient of the explained segmenter.
They cross two factors: with or without the target prompt, and a single counterfactual or the best counterfactual out of \numBestOfN seeds.
\emph{Unguided} and \emph{Best-of-\numBestOfN} use an empty prompt, \emph{Prompt-only} and \emph{Prompted Best-of-\numBestOfN} use the target prompt.
\emph{Best-of-\numBestOfN} and \emph{Prompted Best-of-\numBestOfN} draw \numBestOfN unguided counterfactuals with different seeds and keep the one with the highest Coverage under the explained segmenter, then the highest $\iouS$, then the earliest index.

\paragraph{Adversarial baseline.}
To compare SegFactuals with adversarial attacks we use Projected Gradient Descent (PGD)~\cite{madry2018pgd}, a standard white-box adversarial attack.
PGD optimises the pixels of the original image directly, without a generative prior, and after every step projects each pixel back into an $\ell_\infty$ ball of radius $\epsilon$ around its original value.
It edits the same region as SegFactuals: the perturbation is restricted to the convex hull $\supp$ and applied with the same feathered compositing.
Its loss function is the same as the validity loss term of SegFactuals, the negative log of the mean target class probability over the most responsive half of $\core$.
We run \numSupPGDIters iterations with step size $\epsilon/\numSupPGDStepDiv$, a random start and $\epsilon\in\{8,16\}/255$ of the pixel value range.

\paragraph{OCTET baseline.}
OCTET~\cite{zemni2023octet} is an object-centric counterfactual method for driving scenes. It inverts the image into the latent space of a BlobGAN~\cite{epstein2022blobgan}, in which each blob represents an object by its position, size and style, and optimises these latents until the explained decision model changes its prediction, while keeping them close to those of the original.
We use the pinned public OCTET~\cite{zemni2023octet} code with its released BlobGAN~\cite{epstein2022blobgan} and encoder, trained on BDD100K~\cite{yu2020bdd100k} driving scenes, at $\numOctResH\times\numOctResW$ pixels, on the \numCityN Cityscapes objects of the main comparison.
OCTET works in two stages, and we keep the released hyperparameters of both.
First, the image is inverted: the encoder predicts initial blob latents, which are then refined for \numOctInvSteps optimisation steps so that BlobGAN reconstructs the input image $x$ as closely as possible.
This reconstruction loss compares pixels and intermediate network features of the original and the reconstruction. 
For the latter, we use the frozen explained segmenter in place of the released feature network that OCTET uses.
Second, the counterfactual is found by optimising all spatial and style parameters of the blob latents for \numOctCfSteps steps, so that the explained segmenter predicts the target class while the latents stay close to the inverted ones.
OCTET's original objective concerns four binary driving decisions.
We replace it by our task, in which the target term pools the top half of the target probability over the same $\core$ as for SegFactuals.
The hull variant composites into the original on $\supp$ with the same feather, for the decision and the final output.
Outputs are upsampled to the native resolution for scoring.
Reconstructions without target optimisation are scored as a reference (Coverage \numCityRecNCov\% without and \numCityRecMCov\% with the hull).

\paragraph{MACE baseline.}
MACE~\cite{nguyen2026mace} explains CLIP zero-shot predictions. It computes an attribution map of the prediction, inpaints the most attributed region with a frozen inpainter guided by CLIP towards the target class, and grows this region step by step until the prediction changes.
We adapt MACE~\cite{nguyen2026mace} to segmentation, and make three changes. (i) Generator: FLUX.1 Fill [dev]~\cite{bfl2024fluxfill} replaces Stable Diffusion 1.5~\cite{rombach2022ldm} inpainting for a fairer comparison, with the same target prompt as SegFactuals (prompted). (ii) Attribution: MACE uses a CLIP-specific attribution method, which does not apply to a segmenter. As attribution map, we therefore use gradient times input of the source log-probability, averaged over $\core$, smoothed with a 2\,px Gaussian and restricted to $\supp$. (iii) Guidance: the explained segmenter replaces CLIP as the guiding model. Each attempt repaints the top fraction $r$ of the attribution map from full noise over all 24 nominal steps, minimising the mean of $\log p_{\src}-\log p_{\tgt}$ over $\core$ with step size $3$ (selected from $\{1,3,10,30\}$ on queries from a development set).

As in the original, the mask grows until the prediction changes, \emph{i.e.}\ until Coverage reaches $0.5$, over $r\in\{0.25,0.35,\dots,0.85,1\}$, i.e. at most eight attempts instead of the original 5\% increments over up to 20 attempts. All attempts share the same initial noise. On average, MACE uses 5.0, 5.4 and 5.6 attempts on Cityscapes, COCO-Stuff and ISIC 2017. 
\Cref{tab:supp-mace} gives paired differences to SegFactuals (prompted).

\supKddTable

\paragraph{Hardware.}
All methods run on a single NVIDIA L40S (48\,GB) or an NVIDIA A100 (40\,GB).

\supFailTable

\paragraph{Checkpoints.}
\begin{itemize}
    \item \textbf{Explained segmenters.} For all three datasets, we use DINOv2 ViT-B/14~\cite{oquab2024dinov2} encoders with a linear head. We resample the patch embedding from 14 to 16 pixels, so that an input of $1024\times1024$ pixels gives $64\times64$ tokens, and train each model with early stopping. The segmenters achieve 76.1\% mIoU, 47.4\% mIoU, and \numIsicSegMIoU\% mIoU on the Cityscapes, COCO-Stuff, and ISIC 2017 validation sets, respectively.
    \item \textbf{Independent segmenters.}
    On Cityscapes and COCO-Stuff, we use the public Mask2Former~\cite{cheng2022mask2former} checkpoints trained on the respective datasets (\cref{sec:supp-evaluators}).
    For ISIC 2017, we train a Mask2Former with a Swin-S~\cite{liu2021swin} backbone, initialised from COCO panoptic~\cite{lin2014coco,kirillov2019panoptic} weights.
    The mIoU of all three independent segmenters is given in \cref{sec:supp-evaluators}.
\end{itemize}

\section{Query selection}
\label{sec:supp-queries}
A Cityscapes object is eligible for a query in our main experiments if the explained segmenter predicts the source class on at least 60\% of the object with mean probability at least 0.5 and the target class on less than 30\%, the object covers at least 4000 pixels, and its bounding-box short side is at least 48 pixels.
We aim for equally many medium and large objects per direction (large: at least 10{,}000 pixels for pedestrians and riders, 20{,}000 otherwise), subject to availability, and use at most one object per frame. The 100 queries contain 60 medium and 40 large objects; the imbalance stems mainly from motorcycle$\to$bicycle (16 medium, 1 large).
Final query counts per direction: motorcycle$\to$bicycle \numCityNMotoBike, bicycle$\to$motorcycle \numCityNBikeMoto, car$\to$truck \numCityNCarTruck, truck$\to$car \numCityNTruckCar, rider$\to$pedestrian \numCityNRiderPed, pedestrian$\to$rider \numCityNPedRider.
A COCO-Stuff object is eligible if it is a non-crowd instance of at least 4096 pixels, the explained segmenter predicts the source class on at least 60\% and the target class on less than 30\% of it, and its frame is not in the development set.
We use one object per frame and \numCocoNPerPairMin objects per direction.
An ISIC 2017 lesion comes from the official test split, where the image-level diagnosis defines the source class. The explained segmenter predicts that class on at least 60\% of the lesion, the lesion covers at least 4000 pixels and does not touch the border.
We use up to 40 eligible lesions per direction, \emph{i.e.}\ all 24 melanomas and 40 of the 260 nevi (10 per size quartile, drawn at random). We query only between melanoma and nevus; seborrheic keratosis is never the source or target of our queries.
There are no neighbouring objects, so $\supp$ is the full convex hull.
On all datasets, selection uses only ground truth and the original predictions, never generated outcomes.

For the failures (Sec.~6.3 of the main paper), we scan all \numFailCityScanned Cityscapes validation images for instances of the six queried classes with at least \numFailMinArea pixels, of which the segmenter assigns at least \numFailMinWrong\% to the paired wrong class, and keep up to \numFailMaxPerPair per direction (\numFailCityN objects).
Figure~6 of the main paper shows prompt-free outputs for these objects, and \cref{tab:supp-failures} reports both variants.

\supCiTables
\supMaceTable

\section{Metric definitions}
\label{sec:supp-metrics}

\paragraph{Prediction scores.}
Coverage is the fraction of $\core$ predicted as $\tgt$~\cite{metzen2017universal,nakka2020indirect}. 
$\iouS$ (Local Counterfactual IoU) and $\iouF$ (Counterfactual IoU) follow Sec.~5 of the main paper: both compare the source-class pixels of $\core$ with the pixels that newly become $\tgt$, within $\supp$ for $\iouS$ and anywhere in the image for $\iouF$.
Transfer is Coverage under the independent segmenter~\cite{vaeth2023diffusion,bender2025desiderata}.
Robustness is the mean Coverage after the four transformations of \cref{sec:supp-robust}.

\paragraph{Similarity.}
SSIM~\cite{wang2004ssim} is averaged over window centres in the convex hull $\supp$.
LPIPS~\cite{zhang2018lpips} uses the calibrated AlexNet~\cite{krizhevsky2012alexnet} variant, spatially resolved and averaged over $\supp$, on the box around $\supp$ enlarged by 32 pixels with a minimum size of 64 pixels, without rescaling.
Pixels outside $\supp$ are unchanged by construction for all methods except OCTET without the hull.

\paragraph{KDD.}
For KDD~\cite{stein2023exposing}, we use L2-normalised CLS features of DINOv2-L/14~\cite{oquab2024dinov2} on RGB crops resized to $224^2$ with bicubic interpolation, the polynomial kernel $(x^\top y/1024+1)^3$ and the unbiased MMD$^2$ estimator~\cite{binkowski2018demystifying}.
The reference is a fixed set of \numSupKddRefs real object crops of the queried classes from the training images, disjoint from all evaluated frames.
\emph{Crop} KDD uses the box around $\supp$ enlarged by 10\% per side, identical for all methods. \emph{Full} KDD uses the whole frame.
Unbiased estimates can be negative.
\Cref{tab:supp-kdd} reports both modes.
Resampling queries duplicates samples and biases absolute MMD estimates upwards, so we give intervals only for paired differences (\numSupKddBootstrap query bootstraps, fixed reference).

\paragraph{Averaging.}
Unless stated otherwise, scores are means within each direction, averaged over directions, with 95\% intervals from \numSupBootstrap query bootstraps stratified by direction. Differences use the same resamples for both methods.
Attribution scores (\cref{tab:attribution}) are plain query means.

\supSeedTable

\section{Additional results}
\label{sec:supp-perpair}
\Cref{tab:supp-ci-city,tab:supp-ci-coco,tab:supp-ci-isic} repeat Tabs.~1 to~3 of the main paper with 95\% intervals and add further baselines (Unguided, Best-of-\numBestOfN, PGD).
\Cref{tab:supp-mace} gives paired differences between SegFactuals (prompted) and the adapted MACE: SegFactuals (prompted) reach higher Coverage and Robustness on all three datasets and higher Transfer on Cityscapes and COCO-Stuff, with intervals excluding zero, and higher $\iouS$ on all three (interval excluding zero on COCO-Stuff and ISIC 2017).
\Cref{tab:supp-perpair-city,tab:supp-overlap-city,tab:supp-perpair-coco,tab:supp-overlap-coco,tab:supp-perpair-isic,tab:supp-overlap-isic} break all scores down by direction, \cref{tab:supp-robust-city,tab:supp-robust-coco,tab:supp-robust-isic} report Coverage under each robustness transformation (\cref{sec:supp-robust}), and \cref{tab:supp-kdd} reports KDD on crops and full frames.

\paragraph{Seeds.}
SegFactuals use one fixed seed per query.
\Cref{tab:supp-seeds} repeats SegFactuals (prompted) with two further seeds and otherwise unchanged settings.
Coverage varies by at most three points across seeds (\sxSeedCityCovRange\% on Cityscapes, \sxSeedCocoCovRange\% on COCO-Stuff, \sxSeedIsicCovRange\% on ISIC 2017).

\section{Additional examples}
\label{sec:supp-uncurated}
\Cref{fig:supp-seed} isolates the effect of the guidance: Prompt-only and SegFactuals (prompted) share the seed, prompt, crop and convex hull $\supp$ and differ only in the guidance, so the difference map shows what the gradients of $\seg$ change beyond the inpainter's prior.
\Cref{fig:supp-city-random,fig:supp-coco-random} show two Cityscapes objects and one COCO-Stuff object per direction.
\Cref{fig:supp-notflipped} draws six unsuccessful queries from Cityscapes and COCO.
These queries have a fixed seed and SegFactuals (prompt-free) reach a Coverage below $0.5$.
Rows show the direction and the Coverage of SegFactuals (prompted, or prompt-free in \cref{fig:supp-notflipped}), and the maps below the images show the explained segmenter's prediction on the same crop, with the queried classes in blue and violet.

\section{Validation of the independent segmenters}
\label{sec:supp-evaluators}
To verify that our independent segmenters work reasonably well on our datasets, we check the independent segmenters on real images (validation images on Cityscapes and COCO-Stuff, test images on ISIC 2017).
These scores differ from Transfer, which is measured on the counterfactuals.

\paragraph{Cityscapes.}
Mask2Former~\cite{cheng2022mask2former} reaches \numCityIndepMIoU\% mIoU on all \numCityIndepMIoUImages validation images, at native resolution, single-scale and without test-time augmentation.
Class IoU (\%) on the queried classes: \supEvalCityClasses.

\paragraph{COCO-Stuff.}
The independent segmenter has 133 COCO panoptic~\cite{kirillov2019panoptic} classes, whereas the explained segmenter has 171 COCO-Stuff classes, so we map predictions by exact class name and assign the rest to an \emph{other} class.
We verified this mapping for all nine queried classes.
On all \numCocoIndepImages validation images, it reaches \numCocoIndepSharedMIoU\% mIoU over the \numCocoIndepSharedCount labels shared by both taxonomies, and \numCocoIndepMappedMIoU\% under the mapped \numCocoIndepMappedCount-class evaluation, where classes without a counterpart cannot be predicted.
In its own panoptic taxonomy, it reaches \numCocoIndepNativeMIoU\%. Class IoU (\%) on the queried classes: \supEvalCocoClasses.

\paragraph{ISIC 2017.}
The independent segmenter reaches \numIsicTrSegMIoU\% mIoU on the test split (nevus \numIsicTrNevusIoU\%, melanoma \numIsicTrMelanomaIoU\%) and predicts the target class on \numIsicOrigTrCov\% of the original lesions.

\section{Robustness transformations}
\label{sec:supp-robust}
\begin{figure}[!htb]
  \centering
  \includegraphics[width=\linewidth]{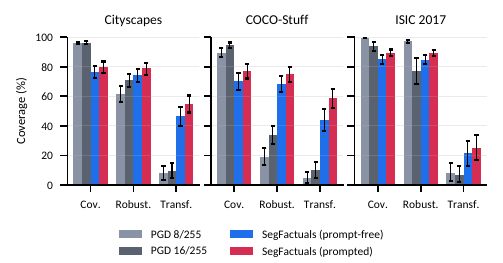}
  \caption{\textbf{Semantic, not adversarial.} Coverage with 95\% intervals under the explained segmenter (Cov.), after the transformations (Robust.) and under the independent segmenter (Transf.).
    PGD reaches high Coverage under the explained segmenter but barely under the independent one, and on Cityscapes and COCO-Stuff the transformations remove much of its Coverage.
    Both variants of SegFactuals transfer partly and keep their Coverage under the transformations. All methods are in \cref{tab:supp-robust-city,tab:supp-robust-coco,tab:supp-robust-isic}.}
  \label{fig:transfer}
\end{figure}

\begin{figure*}[p]
  \centering
  \includegraphics[width=\textwidth]{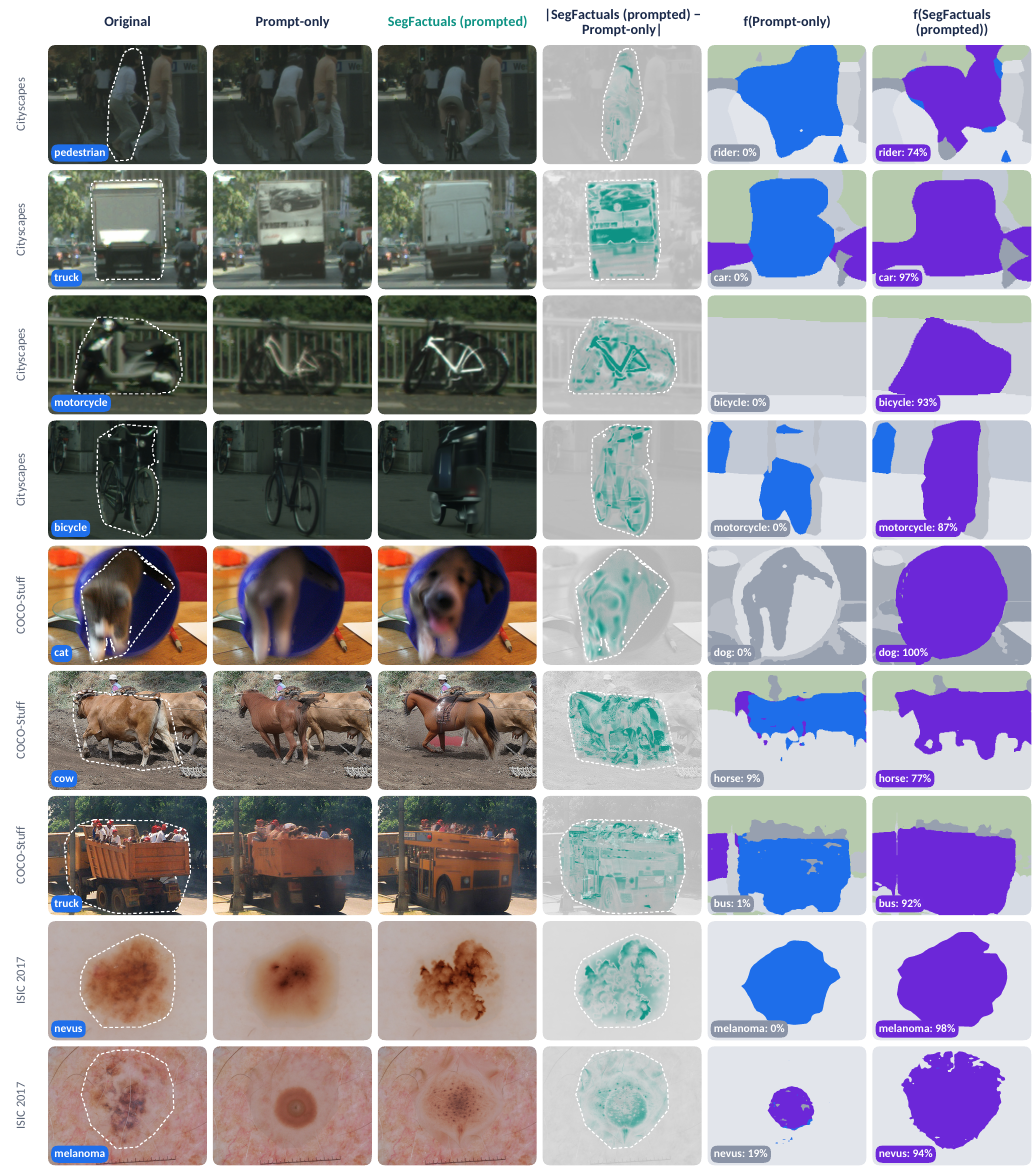}
  \caption{\textbf{Same seed, with and without guidance.} Prompt-only and SegFactuals (prompted) start from the same noise, with the same prompt and convex hull (dashed). The difference map ($|$SegFactuals (prompted)$-$Prompt-only$|$) and the predictions of the explained segmenter demonstrate the effect of segmenter-gradient guidance on the generated counterfactuals. Blue: source class, violet: target class. Labels: target class and its Coverage under the explained segmenter.}
  \label{fig:supp-seed}
\end{figure*}

Each counterfactual is re-segmented after four transformations of the full image~\cite{guo2018countering}: JPEG compression at quality 75, Gaussian blur with $\sigma=1$\,px, downsampling to half resolution and upsampling back, and an encode-decode round trip through the FLUX VAE.
\Cref{tab:supp-robust-city,tab:supp-robust-coco,tab:supp-robust-isic} show the robustness results for our three datasets. 
They report both the Coverage after each transformation in \% and the change of Coverage compared to the non-transformed counterfactual, computed per query and then averaged.
A method that starts high can keep higher Coverage after the transformations despite a larger drop, so the two must be read together.
The main tables report the mean Coverage (\%) over the four transformations (Robust.).
\Cref{fig:transfer} compares both variants of SegFactuals with PGD.

\setcounter{topnumber}{2}\setcounter{totalnumber}{2}
\section{Ablations}
\label{sec:supp-ablations}
To isolate the contribution of each component of SegFactuals, we ablate one at a time and keep everything else fixed. \Cref{tab:ablations,tab:ablations-free} report the change relative to SegFactuals (prompted) and SegFactuals (prompt-free) on the Cityscapes and COCO-Stuff queries of the main tables. We compare six variants:
\begin{itemize}
    \item \textbf{w/o validity loss:} the guidance objective uses only the similarity loss, so the segmenter gives no gradient.
    \item \textbf{w/o similarity loss:} the guidance objective uses only the validity loss ($\lambda_{\mathrm{sim}}=0$).
    \item \textbf{full noise:} generation starts from pure noise ($\sigma_0=1$, 24 steps) instead of partial noise~\cite{meng2021sdedit} ($\sigma_0\approx0.94$, \numSupStepsActual{} steps).
    \item \textbf{detached denoiser:} gradients are not backpropagated through the denoiser.
    \item \textbf{pooling over $\core$:} the validity loss averages over all pixels of $\core$ instead of the half with the highest target-class probability.
    \item \textbf{exact mask:} only $\core$ is editable instead of its convex hull $\supp$.
\end{itemize}

\supAblTable
\supAblFreeTable

\paragraph{The validity loss drives Coverage, the other terms keep the edit close.}
Without the validity loss, Coverage drops by 62.7 to 69.9 points and Transfer by 40.3 to 43.2 points (across both SegFactuals variants and both Cityscapes and COCO-Stuff).
Removing the similarity loss or starting from full noise changes Coverage by at most 3.8 points but lowers SSIM by 3.7 to 5.8 points.

\paragraph{Design choices.}
Detaching the denoiser raises SSIM by 1.8 to 2.6 points, but lowers Transfer for SegFactuals (prompted) on COCO-Stuff (\sxAblTgtpCocoDetachTrCov points) and for SegFactuals (prompt-free) on Cityscapes (\sxAblMainCityDetachTrCov points).
Pooling over $\core$ raises Coverage by 3.9 to 6.8 points (depending on the SegFactuals variant and the dataset) without a gain in Transfer, which suggests that the additional Coverage relies on cues specific to the explained segmenter.
The exact mask raises SSIM on $\core$ by 5.4 to 8.6 points. For SegFactuals (prompted), it lowers Coverage (\sxAblTgtpCityExactCov points on Cityscapes and \sxAblTgtpCocoExactCov points on COCO-Stuff) and Transfer (\sxAblTgtpCityExactTrCov and \sxAblTgtpCocoExactTrCov points), with intervals excluding zero for Coverage on COCO-Stuff and for Transfer on Cityscapes, in line with the inpainter reconstructing the original from its silhouette (Fig.~2 and Sec.~4.1 of the main paper).
For SegFactuals (prompt-free), the intervals for the changes in Coverage and Transfer include zero.

\supSwapTable

\supMtfTable

\section{Label swap}
\label{sec:supp-swap}
For our label swap experiment, we use two different linear heads on one frozen DINOv2-B~\cite{oquab2024dinov2} encoder, with identical initialisation, seed and augmentations, trained on all \numSwapTrainImages Cityscapes training images.
The only difference is that the swapped head sees the car and truck labels exchanged.
We select one shared step (\numSwapStep) by early stopping.
For calculating the mIoU in our swapped label experiments, each head uses the head's own label convention.

We choose \numSwapPerDirection cars and \numSwapPerDirection trucks from the Cityscapes validation images in random order, at most one per image and preferring large objects, without looking at generated counterfactuals. Both heads predict their source label on at least \numSwapMinSource\% of each object.
Originals, masks, convex hulls, crops and seeds are identical across heads, and the counterfactuals are generated independently.
Prompts use the un-swapped requested label, ``a photo of a car'' or ``a photo of a truck''.
As a proxy for semantic change, we verify whether the independent segmenter segments $\core$ for the counterfactual as intended, \emph{i.e.}\ as the requested label under the unswapped head and with swapped labels under the swapped head.

\Cref{tab:swap} reports both heads.
Under the swapped head, SegFactuals (prompt-free) and SegFactuals (prompted) reach \sxSwapSwappedMainCov\% and \sxSwapSwappedTgtPCov\% Coverage, whereas Prompt-only reaches \sxSwapSwappedPromptCov\%.
The independent segmenter recognises the swapped label in \sxSwapSwappedMainPhys\% (prompt-free) and \sxSwapSwappedTgtPPhys\% (prompted) of the object.
Swapping the head barely changes how much of the object the independent segmenter segments as intended for SegFactuals (prompt-free) (\sxSwapDeltaMain{} points) but lowers it for SegFactuals (prompted) (\sxSwapDeltaTgtP{} points). The two changes differ by \sxSwapDeltaInter{} points (paired 95\% intervals, 1000 query bootstraps).

\section{Testing the Model-Agnosticism of SegFactuals}
\label{sec:supp-m2f}
To test whether SegFactuals depend on the explained architecture, we explain the Mask2Former~\cite{cheng2022mask2former} that serves as the independent segmenter in the main tables (Swin-L on Cityscapes, Swin-S on COCO-Stuff and ISIC 2017) and swap the roles: the DINOv2-B segmenters of the main tables now measure Transfer.
On COCO-Stuff, the 133 panoptic classes are mapped by name onto the 171 COCO-Stuff classes.
All settings are those of the main tables without retuning. Unlike the DINOv2 segmenters, whose linear head classifies each patch before upsampling to pixels, Mask2Former combines the class and mask predictions of its segment queries into a semantic map. Gradients therefore flow through both outputs, via the semantic map at full resolution.
We keep the queries of the main tables that are also eligible under Mask2Former, \emph{i.e.}\ whose object Mask2Former also segments as the source class according to the criteria of \cref{sec:supp-queries}. These are \sxMtfShared{} of 100 queries on Cityscapes, 99 of 100 on COCO-Stuff and 49 of 64 on ISIC 2017. We replace queries that do not meet these criteria by new queries that are eligible under both segmenters. This gives \sxMtfCityN, \sxMtfCocoN{} and \sxMtfIsicN{} queries.
\Cref{tab:supp-m2f} shows the same pattern as for DINOv2.
Prompt-only, Unguided and Best-of-\numBestOfN reach at most \sxMtfIsicBoNCov\% Coverage.
PGD reaches high Coverage under the explained segmenter, but on Cityscapes and COCO-Stuff this Coverage neither transfers (\sxMtfCityPGDeTransfer\% and \sxMtfCocoPGDeTransfer\%) nor survives the transformations.
On COCO-Stuff, MACE's Coverage rarely transfers (\sxMtfCocoMACETransfer\% against \sxMtfCocoTgtPTransfer\% for SegFactuals (prompted)) and decreases under the transformations, despite higher initial Coverage (\sxMtfCocoMACECov\% against \sxMtfCocoTgtPCov\%).
SegFactuals (prompted) reach \sxMtfCityTgtPCov\%, \sxMtfCocoTgtPCov\% and \sxMtfIsicTgtPCov\% Coverage and are the most robust method on all three datasets.

\section{Feature Attribution Experiments}
\label{sec:supp-attribution}
\supAttTable

During our experiments, we also used Integrated Gradients (IG)~\cite{sundararajan2017axiomatic} feature attribution to analyse the outputs of both variants of SegFactuals (Sec.~6.4 of the main paper).
The experiments use both SegFactuals variants on the \sxAttMainCityN Cityscapes and \sxAttMainCocoN COCO-Stuff queries of the main comparison and the \sxAttMainFailN failures.
For IG, we use \numAttIntervals integration steps along a path from the original to the counterfactual image. 
The resulting feature attribution maps have a resolution of $1024\times1024$ based on the input of the segmenter. 
We resize them to the native input resolution with the adjoint of the evaluation resize, which preserves their sum.
During our experiments, the attributions sum to the target class logit gain with a relative error of at most \sxAttTgtPCompMax\% (prompted) and \sxAttMainCompMax\% (prompt-free).

To test whether the regions with high IG attribution actually drive the prediction, we undo the counterfactual edit region by region and measure how much target probability is lost (inspired by the deletion metric in \cite{petsiuk2018rise}).
For this, SLIC~\cite{achanta2012slic} splits $\supp$ into regions (target number: \numAttSegments). 
Then, a revert pastes the original RGB values back into each region, with a \numAttFeather-pixel feather towards the inside of the region.
\Cref{tab:attribution} reports two kinds of deletion metrics.
In the deletion Area Under the Curve (AUC)~\cite{petsiuk2018rise}, we revert all regions one after another in IG order and compare this with the order given by the most changed pixels and with random orders (mean over \numAttRandomOrders random orders per query).
In the single-region revert, we revert only the top IG region and compare it with a random region of similar area, \emph{i.e.}\ within $\pm\numAttControlTol\%$ of the top region's area. Queries without such a region are excluded, which leaves \sxAttTgtPCityMatched, \sxAttTgtPCocoMatched{} and \sxAttTgtPFailMatched{} queries (prompted) and \sxAttMainCityMatched, \sxAttMainCocoMatched{} and \sxAttMainFailMatched{} queries (prompt-free) on Cityscapes, COCO-Stuff and the failures.

The two Cityscapes numbers in Sec.~6.4 of the main paper are those of SegFactuals (prompt-free): reverting the top region costs \sxAttMainCityTop points of target probability and reverting the random region costs \sxAttMainCityCtrl points.

\section{Licences}
\label{sec:supp-licences}
FLUX.1 Fill [dev]~\cite{bfl2024fluxfill} is released under the FLUX.1 [dev] non-commercial licence, and the Mask2Former~\cite{cheng2022mask2former} weights under CC BY-NC 4.0.
Cityscapes~\cite{cordts2016cityscapes}, COCO-Stuff~\cite{caesar2018cocostuff}, ISIC 2017~\cite{codella2018skin} and BDD100K~\cite{yu2020bdd100k} are used under their published terms for non-commercial research.

\begin{figure*}[p]
  \centering
  \includegraphics[width=\textwidth]{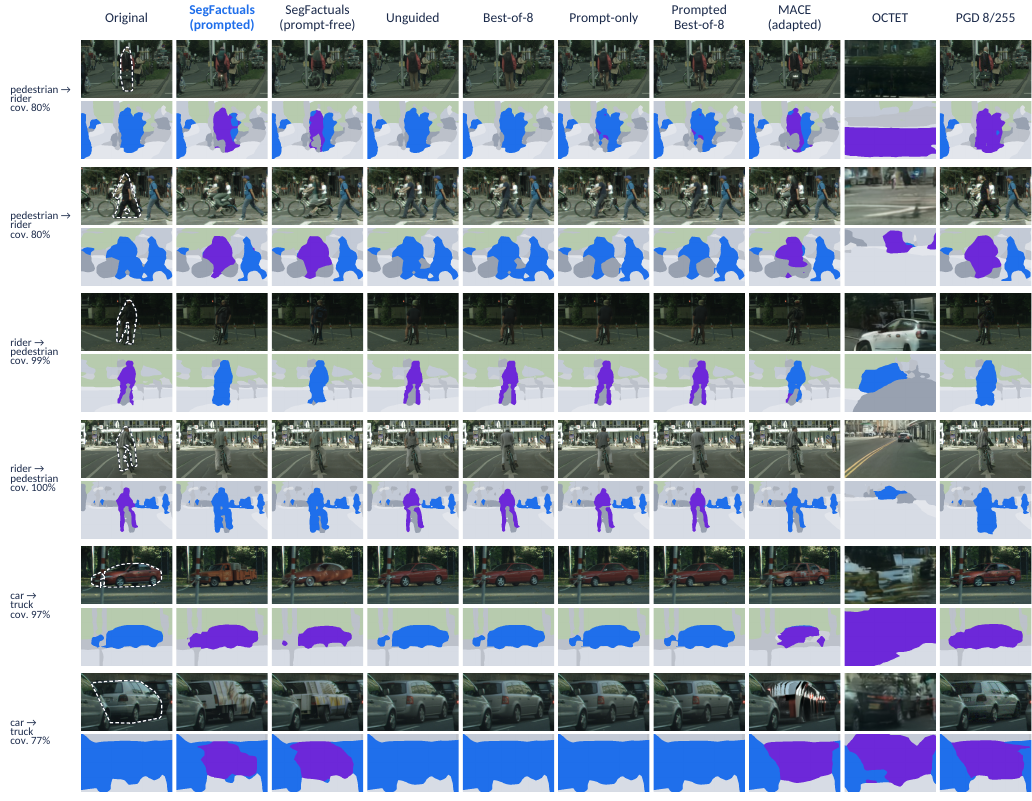}
  \caption{\textbf{Cityscapes examples}: two objects per direction. Only a crop around the queried object is shown; OCTET (without the hull) changes the full scene.}
  \label{fig:supp-city-random}
\end{figure*}

\begin{figure*}[p]
  \ContinuedFloat
  \centering
  \includegraphics[width=\textwidth]{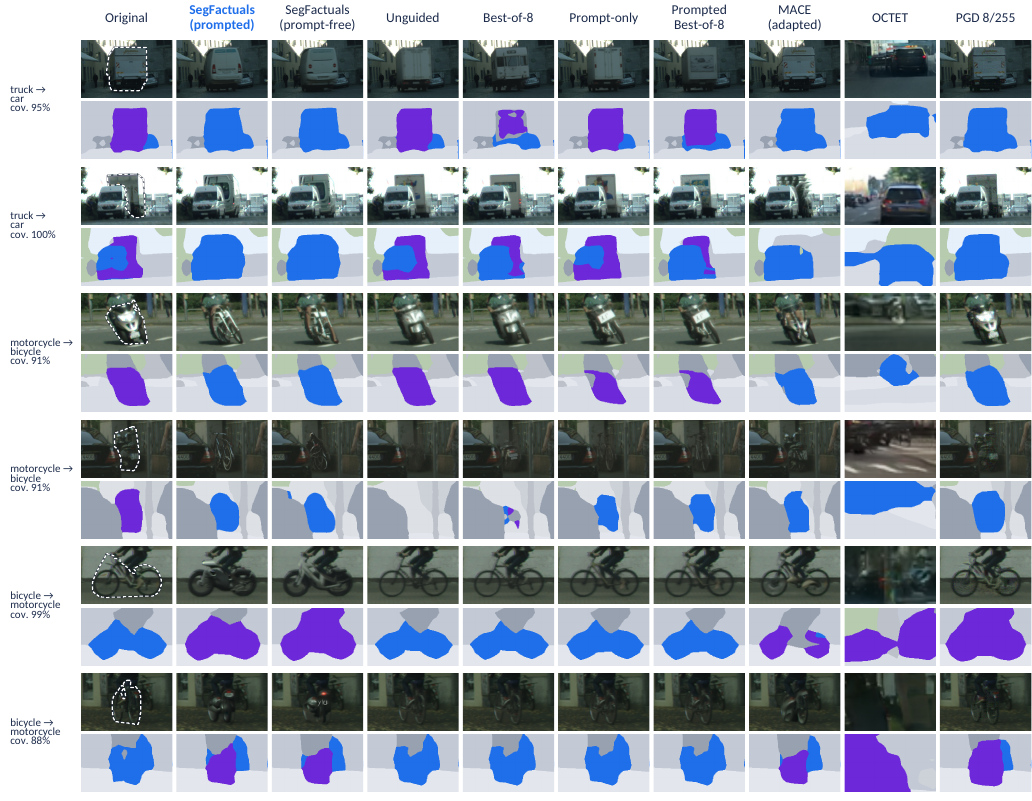}
  \caption{\textbf{Cityscapes examples} (continued).}
\end{figure*}

\begin{figure*}[p]
  \centering
  \includegraphics[width=\textwidth]{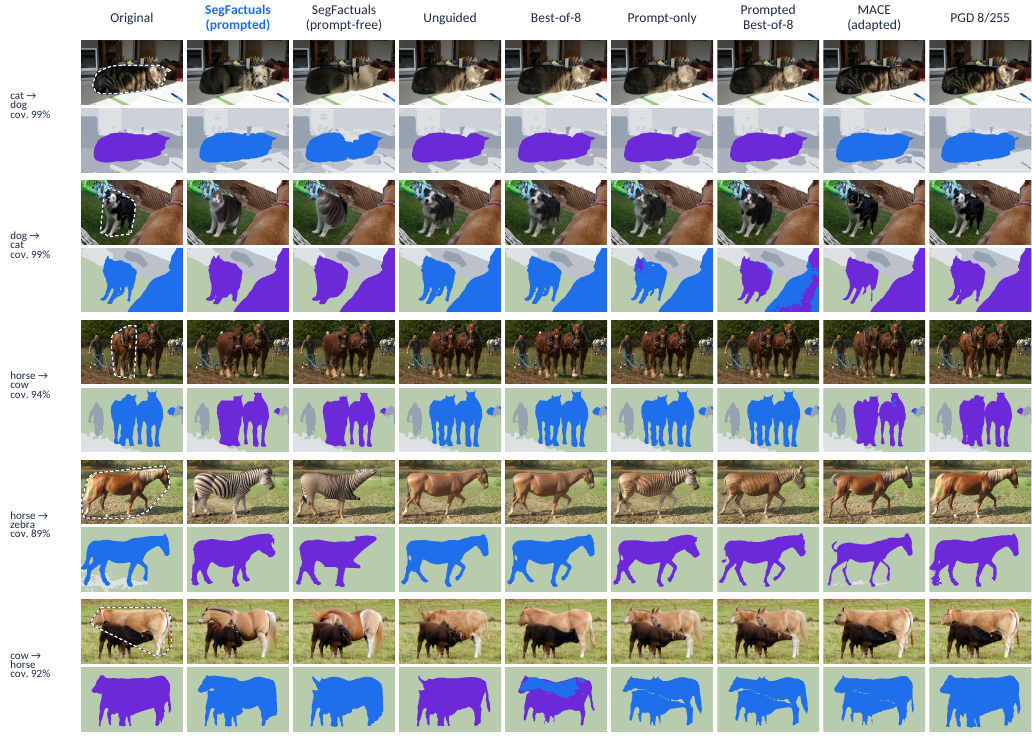}
  \caption{\textbf{COCO-Stuff examples}: one object per direction. Only a crop around the queried object is shown. OCTET was not run on COCO-Stuff.}
  \label{fig:supp-coco-random}
\end{figure*}

\begin{figure*}[p]
  \ContinuedFloat
  \centering
  \includegraphics[width=\textwidth]{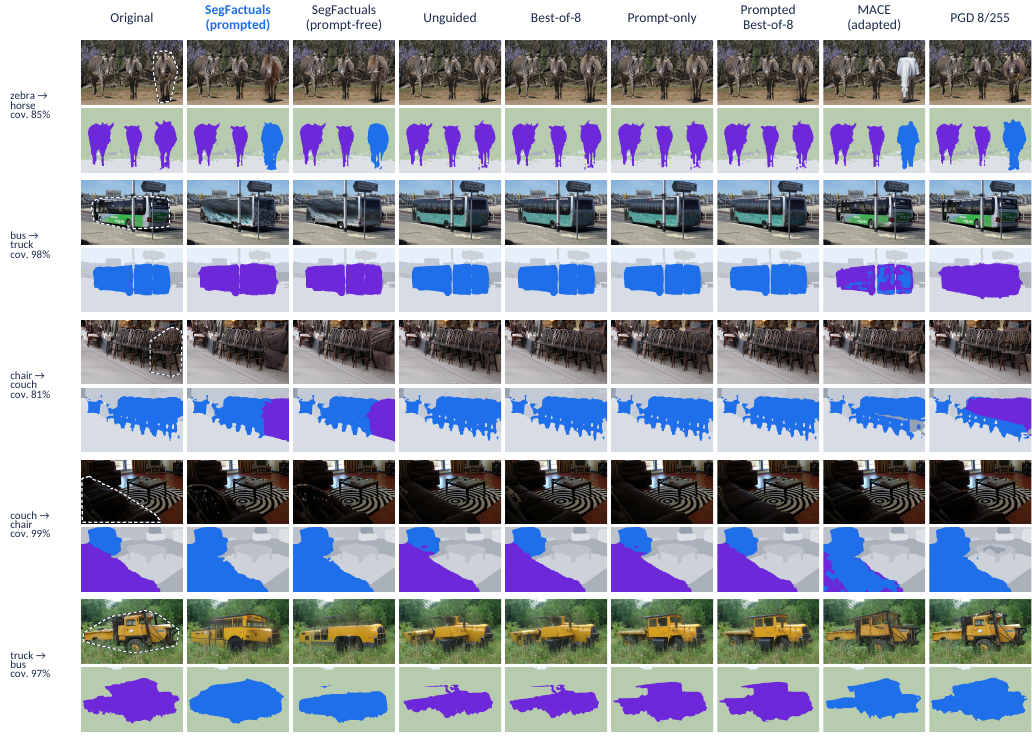}
  \caption{\textbf{COCO-Stuff examples} (continued).}
\end{figure*}

\begin{figure*}[p]
  \centering
  \includegraphics[width=\textwidth]{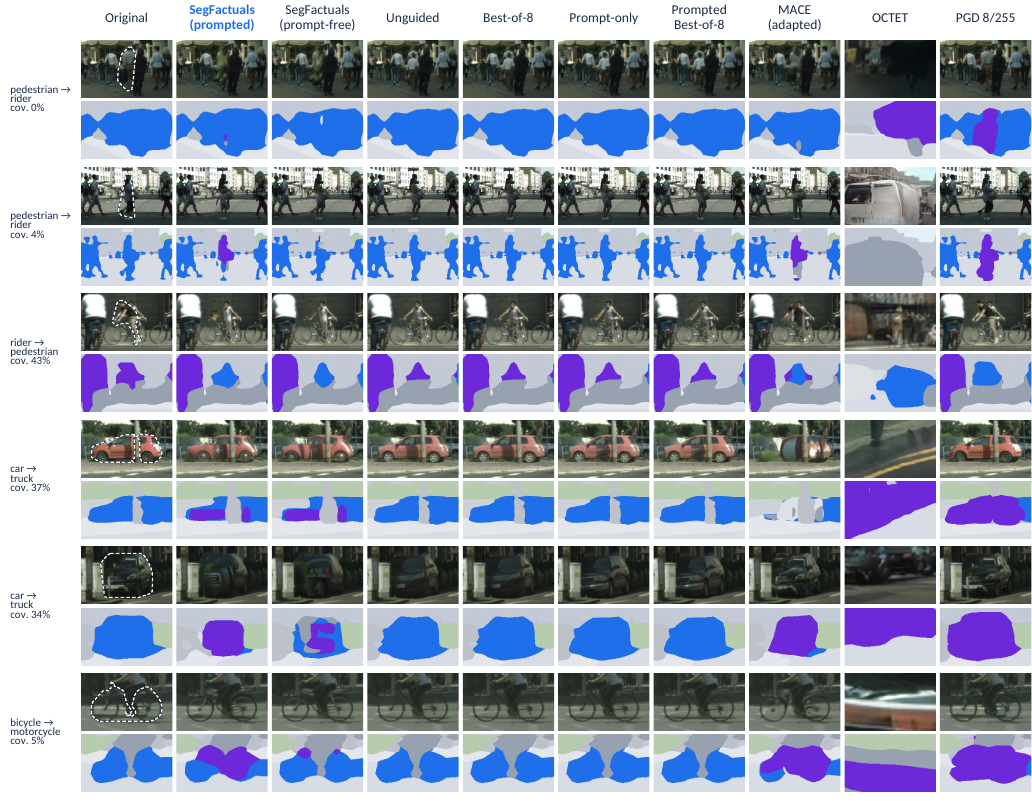}
  \caption{\textbf{Unsuccessful queries}: six queries per dataset on which SegFactuals (prompt-free) reach a Coverage below $0.5$, drawn with a fixed seed. This page: Cityscapes, next page: COCO-Stuff. Only a crop around the queried object is shown; OCTET (without the hull) changes the full scene.}
  \label{fig:supp-notflipped}
\end{figure*}

\begin{figure*}[p]
  \ContinuedFloat
  \centering
  \includegraphics[width=\textwidth]{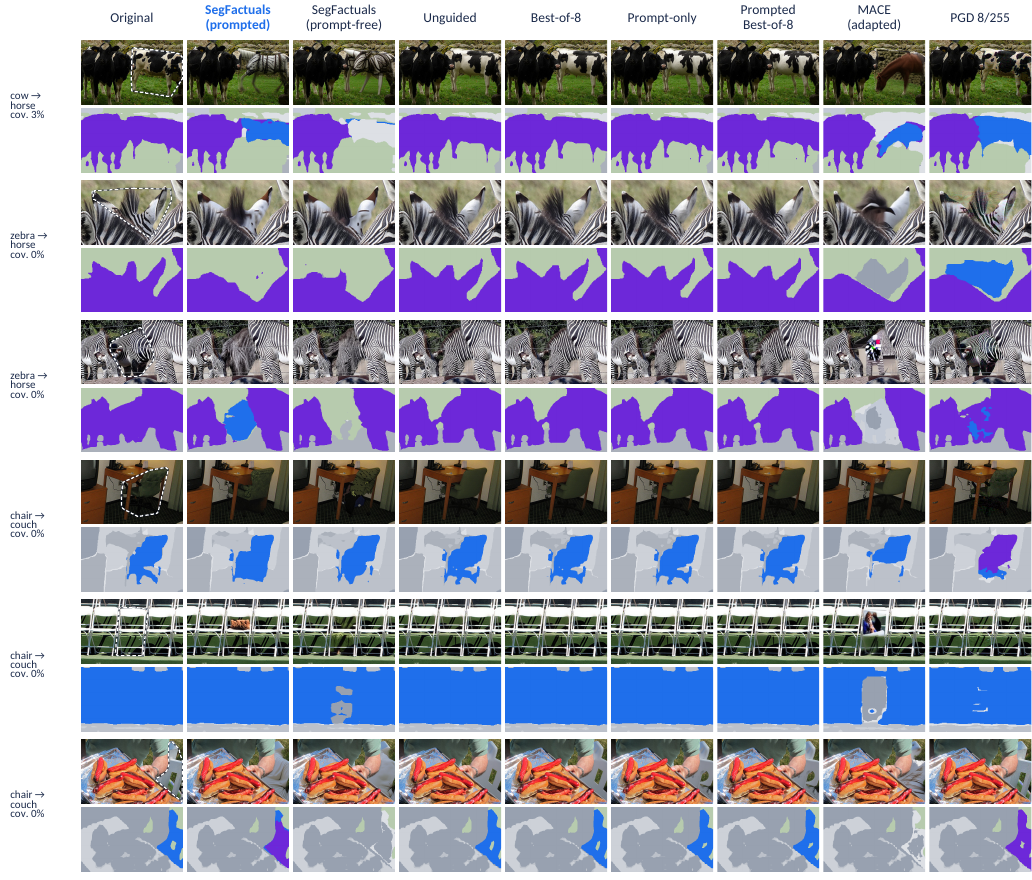}
  \caption{\textbf{Unsuccessful queries} (continued): COCO-Stuff.}
\end{figure*}

{\renewcommand{\arraystretch}{0.92}\supPerPairTables}
\supRobustTables

\clearpage
{
    \small
    \renewcommand*{\backref}[1]{}\renewcommand*{\backrefalt}[4]{} %

}

\end{document}